%% file: main.tex
\documentclass{article}
\usepackage[hidelinks,hypertexnames=false]{hyperref}
\usepackage[preprint]{icml2027}
\hypersetup{pdfsubject={Preprint}}
\usepackage{amsmath,amssymb,amsthm,booktabs,graphicx,tikz,longtable}
\icmltitlerunning{Learning a Distribution and Learning Its Score}
\newtheorem{theorem}{Theorem}
\newtheorem{lemma}[theorem]{Lemma}
\newtheorem{proposition}[theorem]{Proposition}
\newtheorem{corollary}[theorem]{Corollary}
\newcommand{\R}{\mathbb R}
\newcommand{\E}{\mathbb E}
\newcommand{\TV}{\operatorname{TV}}
\newcommand{\KL}{\operatorname{KL}}
\newcommand{\Var}{\operatorname{Var}}
\newcommand{\op}{\mathrm{op}}
\newcommand{\dd}{\,\mathrm d}
\newcommand{\eps}{\varepsilon}
\newcommand{\Pclass}{\mathcal P}
\newcommand{\Mclass}{\mathcal M}
\newcommand{\Tclass}{\mathcal T}
\newcommand{\Cov}{\operatorname{Cov}}
\providecommand{\tr}{\operatorname{tr}}
\providecommand{\Ent}{\operatorname{Ent}}
\begin{document}
\twocolumn[
\icmltitle{Learning a Distribution Can Be Exponentially Easier\\ Than Learning Its Score}
\begin{icmlauthorlist}
\icmlauthor{Kundan Baliga}{uiuc}
\end{icmlauthorlist}
\icmlaffiliation{uiuc}{University of Illinois Urbana-Champaign, Urbana, IL, USA}
\icmlcorrespondingauthor{Kundan Baliga}{kbaliga2@illinois.edu}
\icmlkeywords{density estimation, score matching, diffusion models, heat flow, minimax rates}
\vskip 0.3in
]
\printAffiliationsAndNotice{}

\begin{abstract}
Diffusion models learn a distribution through scores. We compare the samples needed to learn a law $p$ on $\R^d$ and its
score $\nabla\log p$, the gradient of the log-density of the data law itself. For laws whose log-density has bounded
curvature and whose posterior given a Gaussian-noised sample has bounded covariance, and for every large degree $m$, the score to total
squared error $d/m$,
the law to squared total variation (TV) $d/m^2$ below a small constant, and, for $m\le d$, the law to squared Wasserstein error $d/m^3$ each
cost $\binom{d+m}{m}^{\Theta(1)}$ samples. The score of a law in the class with squared error $\delta^2$ certifies a KL error $O(\delta^2)$; at
this matched accuracy and constant $\delta$, the score costs $e^{\Theta(d)}$ samples, the law in TV $d^{\Theta(\sqrt d)}$. Nearly Gaussian,
strongly log-concave laws attain the lower bounds. The exponential cost lies at small noise: the integrated score error that controls a
diffusion sampler costs $d^{\Theta(\sqrt d)}$ samples, as much as the law.
\end{abstract}

\section{Introduction}
A diffusion model learns a distribution by learning vector fields. For a
density $p$ the field is its \emph{score} $\nabla\log p$ or, after adding noise, the noisy score $\nabla\log p_t$; by the score we always
mean $\nabla\log p$. Theory reduces sampling to score estimation: if the
scores are accurate, so are the samples \citep{chensampling,benton,conforti}.
We study the converse. If the goal is only to learn the distribution, how
accurate must the scores be, and what does that accuracy cost in data?

\paragraph{The class.}
For $X\sim p$ and independent $Z\sim\gamma$, the standard Gaussian, let
$Y_t=X+\sqrt t\,Z$. For $K\ge1$ let $\Tclass_d(K)$ be the set of positive $C^2$ densities $p$ on $\R^d$ with
\begin{equation}\label{eq:class}
\begin{aligned}
 &\text{(i)}\ \ \|\nabla^2\log p(x)\|_{\op}\le K\quad\text{for all }x,\\
 &\text{(ii)}\ \Cov(X\mid Y_t=y)\preceq K\,I\quad\text{for all }t>0,\ y\in\R^d,
\end{aligned}
\end{equation}
where $A\preceq B$ means that $B-A$ is positive semidefinite.
In words, the log-density has bounded curvature, and after a sample is observed through Gaussian noise of any size, its posterior
variance in every direction is at most $K$. The posterior law of $X$ given $Y_t=y$ is $p$ tilted by $\exp(y\cdot x/t-\|x\|^2/(2t))$, so
(ii) says equivalently that every such Gaussian tilt of $p$ has covariance at most $KI$. In stochastic localization this posterior is
the measure reached at time $1/t$ \citep{eam,chenEldan}, and (ii) bounds its covariance at every time.

\emph{Example.} Let $\sigma$ be uniform on $\{-1,1\}^d$ and take $X=r\sigma+Z$. Its law is the product of $d$ copies of
$\frac12N(-r,1)+\frac12N(r,1)$. For $r>1$ it has $2^d$ modes, and it lies in $\Tclass_d(1+r^2)$ for every $d$.

The class also contains every law whose negative log-density has Hessian between $\frac12I$ and $2I$; we call this set $\Pclass_d$,
and $\Pclass_d\subseteq\Tclass_d(2)$. It contains Gaussian smoothings of laws on a fixed ball, noisy Ising models at high temperature and bounded
perturbations of strongly log-concave potentials (Proposition~\ref{prop:examples}). It excludes laws with two modes far apart along one direction, such as $\frac12N(-ae,I)+\frac12N(ae,I)$ for a unit vector $e$ and large $a$:
their variance along $e$, and hence $K$, is of order $a^2$; such mixtures are treated in Appendix~\ref{app:mixtures}.
All our lower bounds are attained by laws in $\Pclass_d$ close to $\gamma$. These are strongly log-concave and nearly Gaussian, and they
have one mode. Laws with many modes, such as the example, enter only through the upper bounds, which hold on all of $\Tclass_d(K)$.

\paragraph{Errors and their scale.}
We measure the error of an estimated distribution in total variation (TV) or in the quadratic Wasserstein distance $W_2$, and the error
of an estimated score $\widehat s$ by $\|\widehat s-\nabla\log p\|_{2,p}^2=\E_p\|\widehat s(X)-\nabla\log p(X)\|^2$, summed over the $d$
coordinates. On $\Pclass_d$, where all our lower bounds are attained, $\|\nabla\log p\|_{2,p}^2=\E_p\operatorname{tr}(-\nabla^2\log p)$ lies between
$d/2$ and $2d$, so a constant total squared error is a relative error of order $1/d$. We use this scale because it is the accuracy at which a score certifies a constant error for the law: for
$p,q\in\Tclass_d(K)$ (Lemma~\ref{lem:T-crude}),
\[
 \KL(p\|q)+W_2^2(p,q)\le C_K\,\E_p\|\nabla\log p-\nabla\log q\|^2,
\]
and $2\TV(p,q)^2\le\KL(p\|q)$.
So the score of a law in the class with total squared error $\delta^2$ gives that law to KL error $O(\delta^2)$ and TV error $O(\delta)$,
and the fair comparison is between the score at total squared error $\delta^2$ and the law at TV error $\delta$; Corollary~\ref{cor:matched}
makes it for every $\delta$ up to a constant $1/m_0$. At scales that certify nothing about the law the order can reverse: at a small constant relative error
the score costs only $d^{\Theta(1)}$ samples (Table~\ref{tab:compare}).

\paragraph{Main results.}

\begin{theorem}[Constant error]\label{thm:constant}
Fix $K\ge2$, $0<\eps<1$ and $h,\delta>0$. As $d\to\infty$, the least sample sizes with which some estimator achieves
$\E W_2^2(\widehat P,p)\le h^2$, $\E\TV(\widehat P,p)\le\eps$ or $\E\|\widehat s-\nabla\log p\|_{2,p}^2\le\delta^2$ for every
$p\in\Tclass_d(K)$ satisfy (Section~\ref{sec:results} defines these sizes)
\begin{align*}
 \log N_W(\Tclass_d(K),h)&=\Theta(d^{1/3}\log d),\\
 \log N_{\TV}(\Tclass_d(K),\eps)&=\Theta(d^{1/2}\log d),\\
 \log N_{\rm sc}(\Tclass_d(K),\delta)&=\Theta(d).
\end{align*}
The constants depend on $K$ and on $h,\eps,\delta$. The same holds on $\Pclass_d$.
\end{theorem}
The lower bounds hold already on $\Pclass_d$. Explicit algorithms, polynomial regression and a reverse diffusion, attain all three rates on $\Pclass_d$ and
the TV and score rates on $\Tclass_d(K)$, with operation counts of the same order as the sample sizes on the logarithmic scale: they are
explicit, not efficient (Section~\ref{sec:sampler}). \citet{wwy} found the minimax rate for Lipschitz scores in fixed dimension, whose
sample cost grows exponentially with $d$; Theorem~\ref{thm:constant} gives a lower bound exponential in $d$ at constant error, on a
subclass of their class.

At matched accuracy the score costs superpolynomially more than the law for every $\delta$ with $d^{-1/2-o(1)}\le\delta\le1/m_0$;
for $\delta\le d^{-1/2-a}$ the two costs are polynomially related.

\begin{corollary}[Matched accuracy]\label{cor:matched}
Fix $K\ge2$. There are $m_0,c,C>0$ depending only on $K$ such that for all large $d$, all $0<\delta\le1/m_0$ and
$\mathcal C\in\{\Pclass_d,\Tclass_d(K)\}$, with $u=\delta\sqrt d$, the ratio
$\rho=\log N_{\rm sc}(\mathcal C,\delta)/\log N_{\TV}(\mathcal C,\delta)$ satisfies $\rho\ge c$,
$\rho\ge c\max(\log d,d^a/\log d)$ if $u\ge d^a$ with $0\le a\le\frac12$, and $\rho\le C(1+1/a)$ if $u\le d^{-a}$ with $a>0$. So
$\rho\to\infty$ exactly when $\delta\ge d^{-1/2-o(1)}$, and $\rho\asymp\sqrt d/\log d$ at constant $\delta$.
\end{corollary}
\emph{Proof idea.} Apply Theorem~\ref{thm:accuracy} at the degrees $d/\delta^2$ and $\sqrt d/\delta$, where its score tolerance is $\delta^2$
and its TV tolerance is $\delta$, and divide; Appendix~\ref{app:matched} gives $\rho$ in closed form up to constant factors.

\begin{table}[t]
\caption{Samples needed to learn $p\in\Tclass_d(K)$. The second column is the largest error that a degree-$m$ perturbation of
$\gamma$ allowed by the curvature bound can cause (Section~\ref{sec:warm} gives an explicit family), measured by $W_2^2$, by KL (which bounds $2\TV^2$) and by the squared score error
summed over coordinates. The critical degree $m_*$ is where this
equals the tolerance. At every accuracy (for $W_2$, when $m_*\le d$) the sample size is $\binom{d+m_*}{m_*}^{\Theta(1)}$ (Theorem~\ref{thm:accuracy}), that is
$\exp(\Theta(m_*\log(1+d/m_*)))$ for $m_*\le d$ and $\exp(\Theta(d\log(1+m_*/d)))$ for $m_*\ge d$.}
\label{tab:compare}
\centering
\small
\setlength{\tabcolsep}{4.5pt}
\begin{tabular}{@{}lccl@{}}
\toprule
Target and tolerance & Error & $m_*$ & Samples\\
\midrule
Law, $W_2$, constant & $d/m^3$ & $d^{1/3}$ & $d^{\,\Theta(d^{1/3})}$\\
Law, TV, constant & $d/m^2$ & $d^{1/2}$ & $d^{\,\Theta(d^{1/2})}$\\
Law, TV, $\eps\le d^{-1/2}$ & $d/m^2$ & $\sqrt d/\eps$ & $(1+d^{-1/2}/\eps)^{\Theta(d)}$\\
Score, constant in total & $d/m$ & $d$ & $e^{\,\Theta(d)}$\\
Score, total $\delta^2\le1$ & $d/m$ & $d/\delta^2$ & $(1+\delta^{-2})^{\Theta(d)}$\\
Score, small relative error & $d/m$ & $O(1)$ & $d^{\,\Theta(1)}$\\
\bottomrule
\end{tabular}
\end{table}

\section{Warm-up: one family, three distances}
\label{sec:warm}
A family of product laws already shows the three scales. For $m\ge1$ put
\[
 p_m(x)\propto\gamma_1(x)\bigl(1+\lambda\cos(\sqrt m\,x)\bigr),
 \qquad \lambda=\frac1{2m+1},
\]
on the line, where $\gamma_1$ is the standard Gaussian density. Let
$P_m=p_m^{\otimes d}$.

\begin{proposition}\label{prop:warm}
$P_m\in\Pclass_d$ for every $m\ge1$, and up to absolute constant factors
\begin{align*}
 \E_{P_m}\|\nabla\log P_m(X)+X\|^2&\asymp d/m,\\
 \KL(P_m\|\gamma)&\asymp d/m^2,\\
 W_2^2(P_m,\gamma)&\asymp d/m^3.
\end{align*}
\end{proposition}

\begin{proof}[Proof of the orders]
All three quantities add over coordinates, so take $d=1$ and write $w=\sqrt m$,
$\xi(x)=\cos(wx)$.
\emph{Curvature.} The second derivative of $\log(1+\lambda\xi)$ is at most
$\lambda w^2/(1-\lambda)=1/2$ in absolute value, so $\frac12\le-(\log p_m)''\le\frac32$. This is what
limits $\lambda$ to order $1/m$.
\emph{Score.} The score changes by $-\lambda w\sin(wx)/(1+\lambda\xi)$. Its mean square has
order $\lambda^2w^2\asymp1/m$.
\emph{Entropy.} The density ratio $p_m/\gamma_1$ lies in $[1/2,2]$ and differs from one by a function
of $L^2(\gamma_1)$ norm of order $\lambda$, so the entropy has order $\lambda^2\asymp1/m^2$.

\emph{Transport.} Testing against the $1$-Lipschitz function $\xi/w$ gives
$W_2\ge W_1\gtrsim\lambda/w$. Conversely, $W_2(p_m,\gamma_1)$ is at most twice
the inverse Sobolev norm of $p_m/\gamma_1-1$ in $L^2(\gamma_1)$ \citep{peyre}, which divides the Hermite weight $e^{-m}m^j/j!$ of $\xi$ on
degree $j$ by $j$, so $W_2^2\le4\lambda^2\sum_{j\ge1}e^{-m}m^j/(j!\,j)\le8\lambda^2/m\lesssim m^{-3}$.
\end{proof}
Appendix~\ref{app:warm-proof} gives the details and plots exact values.

\paragraph{Where the three powers come from.}
A perturbation of $\gamma$ by Hermite polynomials of degree about $m$ oscillates at frequency about $\sqrt m$. Its effect on the score is
larger than on the density by a factor $m$ in squared error, because the score differentiates it, and its effect on $W_2^2$ is smaller by a
factor $m$, because mass moves only over distances of order $1/\sqrt m$. The curvature bound limits its size (Table~\ref{tab:compare}), and
identifying one of the $\binom{d+m}m$ independent perturbations takes $\binom{d+m}m^{\Theta(1)}$ samples. Proposition~\ref{prop:warm} verifies the three powers for one family.
Section~\ref{sec:why} shows that no law in $\Tclass_d(K)$ does worse, and Section~\ref{sec:lower} that no estimator does better.

\paragraph{Techniques.}
The upper bounds rest on one comparison along the heat flow (Section~\ref{sec:why}): for two laws in $\Tclass_d(K)$, $(1+t)$ times the
ratio of their relative Fisher information to their relative entropy after noise $t$ grows by at most a factor depending on $K$. Laws that
share $m$ moments are then close at the three scales of Table~\ref{tab:compare}. The explicit algorithms regress on polynomials, as
\citet{cks} and \citet{gkl} do for Gaussian mixtures, and average over noise levels (Section~\ref{sec:sampler}). The lower bounds use random
perturbations of $\gamma$ with Hessian between $\frac12I$ and $2I$ that match $\gamma$ on low-degree polynomials (Section~\ref{sec:lower}).
No proof depends on unpublished work. Appendix~\ref{app:guide} maps results to proofs.

\section{Setting and full results}
\label{sec:results}
An estimator of the distribution receives $n$ independent samples from $p$
and returns a probability law $\widehat P$, measurably in the data. We allow randomization and, for
lower bounds, unlimited computation. The output is a law from which one can
draw repeatedly without new data. An estimator of the score returns a measurable vector field
$\widehat s$. For a class $\mathcal C$, let
$N_{\TV}(\mathcal C,\eps)$, $N_W(\mathcal C,h)$ and $N_{\rm sc}(\mathcal C,\delta)$
be the least $n$ for which some estimator has, for every $p\in\mathcal C$,
respectively $\E\TV(\widehat P,p)\le\eps$,
$\E W_2^2(\widehat P,p)\le h^2$ and
$\E\|\widehat s(X)-\nabla\log p(X)\|^2\le\delta^2$. Here $X\sim p$ is a
fresh test point and $W_2$ is the least
root mean squared distance over couplings.\footnote{For explicit algorithms we count real arithmetic
operations, comparisons, square roots and Gaussian draws at unit cost.}

Our lower bounds hold on a much smaller class. Let $\Mclass_d(r)$ be the
$C^\infty$ members of $\Pclass_d$ that have the same integrals as $\gamma$
against every polynomial of total degree at most $r$.

\begin{theorem}[Dependence on the accuracy]\label{thm:accuracy}
Fix $K\ge2$. There are constants $b,c,C,m_0>0$, with $b$ and $c$ absolute, such that the following holds
for all large $d$. For $m\ge m_0$ consider the tolerances
\[
 \delta^2=d/m,\qquad \eps^2=d/m^2,\qquad h^2=d/m^3,
\]
where for TV we also assume $m\ge m_0\sqrt d$, that is, $\eps\le1/m_0$.
Let $N$ be the sample size for the score, for TV, or, if $m\le d$, for $W_2$, on any class $\mathcal C$ with
$\Mclass_d(\lfloor bm\rfloor)\subseteq\mathcal C\subseteq\Tclass_d(K)$. Then for every real $m\ge m_0$
\[
 c\,F_m\le\log N\le C\,F_m,
\]
where $F_m=m\log(1+d/m)$ for $m\le d$ and $F_m=d\log(1+m/d)$ for $m\ge d$; so $\log N=\Theta(\log\binom{d+m}m)$.
\end{theorem}
At every accuracy the sample size is thus a power of the number of polynomials of degree at most $m$ in $d$ variables. For $m\ge d$ the
lower bound uses a periodic random field (Section~\ref{sec:lower}, Appendix~\ref{app:fine-pack}). We do not treat $W_2$ when $m>d$. The TV upper bounds hold under the stronger
criterion $\E\KL(p\|\widehat P)\le\eps^2$.

\paragraph{A hidden score.}
At $\delta=1$, that is $m=d$, the laws in $\Mclass_d(\lfloor bd\rfloor)$ have $\KL(p\|\gamma)\le C/d$ (Proposition~\ref{prop:gauss-ref}), so
returning $\gamma$ without data learns them to TV error $O(d^{-1/2})$, yet learning their scores to squared error one takes $e^{cd}$
samples.

The lower bounds hold for laws that match $bm$ moments of $\gamma$. This is
optimal up to a constant factor, because matching a large constant multiple of $m$ moments determines a law in $\Tclass_d(K)$
to the accuracy of Theorem~\ref{thm:accuracy}.

\begin{theorem}[Moments determine the law, with three powers]\label{thm:moments}
For every $K\ge1$ there is $C$ such that for all $d\ge1$, $m\ge C$ and $p,q\in\Tclass_d(K)$ with equal moments of every
degree at most $m$,
\begin{gather*}
 \|\nabla\log p-\nabla\log q\|_{2,p}^2\le Cd/m,\\
 \KL(p\|q)\le Cd/m^2,\qquad W_2^2(p,q)\le Cd/m^3.
\end{gather*}
\end{theorem}
For $p\in\Pclass_d$ and $q=\gamma$, with moments through degree
$2m$, the bounds hold for every $m\ge1$ with $C$ replaced by $1$, $\frac12$ and $1$ (Proposition~\ref{prop:gauss-ref}). So if $p$ matches
enough moments of $\gamma$, returning $\gamma$ with no data is accurate, and by Theorem~\ref{thm:accuracy} the number of moments needed is
right up to a constant factor.
For Gaussian location mixtures, moment comparison theorems relate distances between mixtures, and between their mixing distributions,
to differences of moments of the mixing distributions \citep{wuyang,dwyz}. Theorem~\ref{thm:moments} needs no mixture structure, compares
the laws through their own moments, and bounds score, entropy and transport at three different rates in $m$. We are not aware of an
earlier score or transport analogue.

The upper bounds come from one estimator, a member of $\Tclass_d(K)$ whose moments through degree $m$ nearly fit the empirical ones;
for $m$ above a constant and with $\exp(O_K(m\log(2+d/m)))$ samples its score, KL and $W_2^2$ errors are $O(d/m)$, $O(d/m^2)$ and $O(d/m^3)$
(Theorem~\ref{thm:estimator}, Appendix~\ref{app:class}). It is a search, not an efficient algorithm. For $m\ge d$ the upper bounds of
Theorem~\ref{thm:accuracy} come instead from polynomial regression (Theorem~\ref{thm:explicit-T}).

\paragraph{The cost at each noise level.}
Samplers use the scores $s_t=\nabla\log p_t$ of the noisy laws $p_t$, where $p_t$ is the law of $Y_t$.
Noise smooths the score, and Theorem~\ref{thm:noise} gives the order of the cost at every noise level.

\begin{theorem}[Score at noise level $t$]\label{thm:noise}
Fix $K\ge2$. Let $N(t)$ be the least number of noiseless samples from $p$ with which $s_t$ can be
estimated to expected squared error one in $L^2(p_t)$ for every $p\in\Tclass_d(K)$. For all large
$d$, uniformly over $0\le t\le1$,
\[
 \log N(t)=\Theta\bigl(m_t\log(1+d/m_t)\bigr),\quad
 m_t=\frac{\log(1+dt)}t,
\]
where $m_t=d$ at $t=0$, and the constants depend on $K$. The same holds on $\Pclass_d$.
\end{theorem}
Theorem~\ref{thm:noise} also has a version for every squared error between $1$ and a small multiple of $d$ (Appendix~\ref{app:class-rates}).

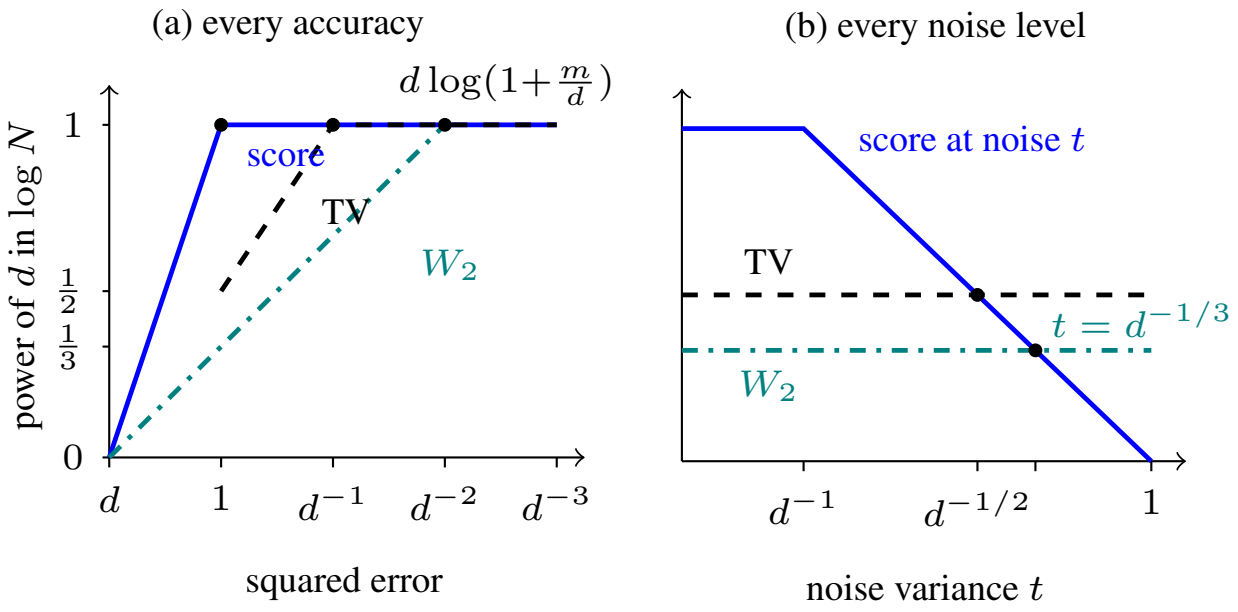
\begin{figure}[t]
\centering
\begin{tikzpicture}[x=0.74cm,y=2.2cm,font=\scriptsize,line width=0.9pt]
\draw[->,line width=0.4pt] (-1,0)--(3.25,0);
\draw[->,line width=0.4pt] (-1,0)--(-1,1.12);
\foreach \x/\l in {-1/d,0/1,1/d^{-1},2/d^{-2},3/d^{-3}} \draw[line width=0.4pt] (\x,0)--(\x,-0.03) node[below]{$\l$};
\foreach \y/\l in {0/0,0.3333/\frac13,0.5/\frac12,1/1} \draw[line width=0.4pt] (-1,\y)--(-1.06,\y) node[left]{$\l$};
\draw[blue] (-1,0)--(0,1)--(3,1);
\draw[black,dashed] (0,0.5)--(1,1)--(3,1);
\draw[teal,dash dot] (-1,0)--(2,1);
\fill (0,1) circle (1.3pt) (1,1) circle (1.3pt) (2,1) circle (1.3pt);
\node[blue,anchor=west] at (0.05,0.9) {score};
\node[anchor=west] at (0.72,0.74) {TV};
\node[teal,anchor=west] at (1.6,0.58) {$W_2$};
\node[anchor=south] at (2.55,1.0) {$d\log(1{+}\frac md)$};
\node at (1.1,-0.38) {squared error};
\node[rotate=90] at (-1.75,0.55) {power of $d$ in $\log N$};
\node at (0.6,1.3) {(a) every accuracy};
\end{tikzpicture}\hfill
\begin{tikzpicture}[x=2.3cm,y=2.2cm,font=\scriptsize,line width=0.9pt]
\draw[->,line width=0.4pt] (-1.35,0)--(0.1,0);
\draw[->,line width=0.4pt] (-1.35,0)--(-1.35,1.12);
\foreach \x/\l in {-1/d^{-1},-0.5/d^{-1/2},0/1} \draw[line width=0.4pt] (\x,0)--(\x,-0.03) node[below]{$\l$};
\draw[line width=0.4pt] (-0.3333,0)--(-0.3333,-0.03);
\draw[blue] (-1.35,1)--(-1,1)--(0,0);
\draw[black,dashed] (-1.35,0.5)--(0,0.5);
\draw[teal,dash dot] (-1.35,0.3333)--(0,0.3333);
\fill (-0.5,0.5) circle (1.3pt) (-0.3333,0.3333) circle (1.3pt);
\node[teal,anchor=south west,inner sep=1pt] at (-0.31,0.35) {$t=d^{-1/3}$};
\node[blue,anchor=west] at (-0.9,0.97) {score at noise $t$};
\node[anchor=south] at (-1.1,0.5) {TV};
\node[teal,anchor=north] at (-1.1,0.3333) {$W_2$};
\node at (-0.65,-0.38) {noise variance $t$};
\node at (-0.62,1.3) {(b) every noise level};
\end{tikzpicture}
\caption{The power of $d$ in $\log N$ for large $d$, with logarithmic factors suppressed. Errors are compared at equal values because the score of a law in the class with error $\delta^2$
certifies a KL error $O(\delta^2)$ (Lemma~\ref{lem:T-crude}). (a) At every accuracy (Theorem~\ref{thm:accuracy}),
for squared errors $d^{-x}$: the slopes $1$, $\frac12$ and $\frac13$ are the three powers of Table~\ref{tab:compare}, and dots mark degree
$m=d$, beyond which all costs are of order $d\log(1+m/d)$ ($W_2$ is not treated there). (b) The score at noise variance $t$
(Theorem~\ref{thm:noise}), against the constant-error costs of the distribution.}
\label{fig:noise}
\end{figure}

Figure~\ref{fig:noise}(b) shows the result: $\log N(t)$ has order $d$ for $t\le1/d$, order $d^\beta\log^2d$ at $t=d^{-\beta}$ with
$0<\beta<1$, and order $\log^2d$ at fixed noise. Scores below noise variance of order $(\log d)/\sqrt d$ cost more than the whole
distribution in TV, yet a sampler pays for score errors only through their integral over $t$, and that range is short.

\paragraph{What a sampler pays for.}
A reverse diffusion with step $\tau$ and horizon $T=S\tau$, such as the sampler of Figure~\ref{fig:train}, uses fields
$\widehat s_1,\ldots,\widehat s_S$ for the scores at the levels $j\tau$. Its KL error is bounded through
\[
 \mathcal I_\tau(\widehat s)=\tau\sum_{j=1}^S\|\widehat s_j-s_{j\tau}\|_{2,p_{j\tau}}^2 ,
\]
a Riemann sum for $\int_\tau^T\E\|\widehat s_t(Y_t)-s_t(Y_t)\|^2\dd t$ with unit weight and no accuracy asked at $t=0$
(Lemma~\ref{lem:reverse-kl}; compare \citealp{chensampling}). In this time scale it is the likelihood weighting; the noise-prediction
training loss weights level $t$ by $t$, and Corollary~\ref{cor:integrated} does not cover that loss (Appendix~\ref{app:integrated}). Let $N_{\rm int}(\mathcal C,\delta)$ be the least $n$ for which some estimator returns fields with
$\E\mathcal I_\tau(\widehat s)\le\delta^2$ for every $p\in\mathcal C$.

\begin{corollary}[Scores at the accuracy a sampler uses]\label{cor:integrated}
Fix $K\ge2$ and $\delta>0$. For all large $d$, uniformly over steps $\tau\le1/d$ and numbers of steps $S$ with $S\tau\ge d$ (so $S\ge d^2$) and
$\log\log S\le\sqrt d$ (the sum over the $S$ levels puts a factor $\log S$ into the sample size), the integrated error $\mathcal I_\tau$
(unit weight in $t$) has
\[
 \log N_{\rm int}(\Tclass_d(K),\delta)=\Theta(d^{1/2}\log d),
\]
with constants depending on $K$ and $\delta$. The lower bound holds on $\Pclass_d$, and polynomial regression at each level attains the
upper bound.
\end{corollary}
\emph{Proof idea.} Given such fields and one more sample $a$, run the chain of Figure~\ref{fig:train} from $N(a,TI)$ down to time $0$.
On $\Pclass_d$ its law $\widehat P$ has $\E\KL(p\|\widehat P)\le3+\delta^2/2$ (Lemma~\ref{lem:reverse-kl}), so by the Bretagnolle--Huber
inequality $\E\TV(\widehat P,p)\le(1-e^{-3-\delta^2/2})^{1/2}<1$, and the TV lower bound of Theorem~\ref{thm:constant} applies. Conversely,
polynomial fits of degree of order $\sqrt d/\delta$ have integrated error at most $\delta^2$ by Lemma~\ref{lem:gain} and its version
on $\Tclass_d(K)$ (Appendix~\ref{app:integrated}).

So scores accurate enough for a sampler cost $d^{\Theta(\sqrt d)}$ samples, as much as the law in TV up to constants in the exponent;
the cost $e^{\Theta(d)}$ of Theorem~\ref{thm:constant} comes from asking for the clean score. Asked for separately, each level
$t=o((\log d)/\sqrt d)$ costs more than the law, but in the integrated error the levels below $1/d$ carry total weight at most $1/d$. For practice this says that score accuracy at noise variance below $1/d$ is exponentially expensive in
the worst case over the class, and that a sampler does not need it.

Appendix~\ref{app:subspace} gives a superpolynomial form of the same gap for small-noise data near an unknown subspace of dimension
about $(\log d/\log\log d)^2$ (Theorem~\ref{thm:subspace}); given a factor-2 estimate of the noise level, it disappears under noise-prediction weighting.

\paragraph{The covariance condition cannot be dropped.}
Bounded curvature and Gaussian tails alone do not suffice, even for a crude error:

\begin{theorem}[Smooth subgaussian laws can be exponentially hard]\label{thm:necessary}
There are absolute constants $c,K_0>0$ and, for all large $d$, a family $\mathcal A_d$ of $C^2$ densities with
$\|\nabla^2\log p\|_{\op}\le K_0$ and $\E_pe^{h\cdot X}\le K_0e^{K_0\|h\|^2}$ for $h\in\R^d$, such that
\begin{enumerate}
\item any estimator with $\E W_2^2(\widehat P,p)\le c\,d$ for all $p\in\mathcal A_d$, or with
$\E\TV(\widehat P,p)\le\frac1{20}$ for all $p\in\mathcal A_d$, uses at least $e^{cd}$ samples;
\item one fixed vector field $s_*$ has $\|s_*-\nabla\log p\|_{2,p}^2\le e^{-cd}$ for every $p\in\mathcal A_d$.
\end{enumerate}
\end{theorem}
Each law in $\mathcal A_d$ is $\frac12\gamma$ plus bumps, one chosen from each of $2^{\lfloor d/2\rfloor-1}$ fixed pairs of far-apart centers.
A score with every possible bump is accurate for all choices, but learning the law means finding the chosen centers. Condition (ii) fails,
or Theorem~\ref{thm:estimator} would learn $\mathcal A_d$ from $d^{O(1)}$ samples (Appendix~\ref{app:necessary}). Here the
clean score is known without data and the law is out of reach.

\section{Why moments suffice: one comparison along the heat flow}
\label{sec:why}
Theorem~\ref{thm:moments} drives every upper bound. Its proof compares two laws $p,q\in\Tclass_d(K)$ after the same noise. Let
\begin{gather*}
 D(t)=\KL(p_t\|q_t),\\
 J(t)=\E_{p_t}\|\nabla\log p_t-\nabla\log q_t\|^2,
\end{gather*}
the relative entropy and the relative Fisher information, and put $\Xi(t)=(1+t)J(t)/D(t)$. By the heat equation $D'=-J/2$, so
$\Xi=-2\,\dd\log D/\dd\log(1+t)$ measures how fast noise erases the difference between $p$ and $q$. For two translates of $\gamma$, $\Xi\equiv2$.

\begin{proposition}[The quotient grows only by a bounded factor]\label{prop:quotient}
For $p\ne q$ in $\Tclass_d(K)$ and $0\le t\le u$, $\Xi(u)\le\Gamma\,\Xi(t)$, where $\Gamma=e^{7L}$ and $L=K(2K+1)^2$.
\end{proposition}

\paragraph{Why the class gives this.}
The proof needs one fact about the class. For every $t\ge0$ the Hessian of $-\log p_t$ is within $L/(1+t)^2$ of $I/(1+t)$ in operator
norm (Lemma~\ref{lem:T-hess}). This uses $-\nabla^2\log p_t=t^{-1}I-t^{-2}\Cov(X\mid Y_t)$. The upper bound follows from condition (i). The lower
bound follows from condition (ii) for $t\ge1/(2K)$ and from condition (i) for smaller $t$. So the noisy laws become Gaussian in shape at a rate $(1+t)^{-2}$ that is integrable over all times.

\paragraph{Proof idea.}
Let $f_t=\log(p_t/q_t)$ and $B=\E_{p_t}\|\nabla^2f_t\|_F^2$. Differentiating along the heat flow gives
$J'\le-B-2J/(1+t)+2LJ/(1+t)^2$. Pushing $p_t$ by the map $x\mapsto x-s\nabla f_t$ and using that relative entropy is nonnegative gives
$J^2\le2D\bigl(B+J/(1+t)+5LJ/(1+t)^2\bigr)$. In $(J/D)'=J'/D+J^2/(2D^2)$ the terms $B$ cancel exactly and the terms of order $1/(1+t)$
combine to $-J/((1+t)D)$, so $\Xi'\le7L(1+t)^{-2}\Xi$. Integrating proves the proposition (Appendix~\ref{app:class}).

\paragraph{From moments to the three powers.}
If $p$ and $q$ share their moments through degree $m$, then $D(t)$ is $O(t^{-m-1})$ for large $t$, because the first $m+1$ terms of an
expansion of $D(t)$ in powers of $1/t$ cancel. So $\Xi(t)$ is at least of order $m$ at late times, and by the proposition at all
earlier times, down to $t=0$. A large value of $\Xi$ forces three things. The inequality $J^2\le2D(B+\ldots)$ with $J/D\ge\Xi/(1+t)$ gives
$J\lesssim(1+t)B/\Xi$, and $B\le4K^2d$ at $t=0$, so $J(0)\lesssim d/m$ and $D(0)=J(0)/\Xi(0)\lesssim d/m^2$. The bound on $J'$ then gives
$J(t)\le C(d/m)(1+t)^{-cm}$, the decay of the noisy scores. Finally, the probability flow moves $q_t$ to $q$ and $p_t$ to $p$, and
the curvature bound of Lemma~\ref{lem:T-hess} keeps nearby paths together, so
$W_2(p,q)\lesssim\int_0^\infty\sqrt{J(t)/(1+t)}\dd t\lesssim\sqrt{d/m}/m$.

\section{Lower bounds}\label{sec:lower}
To rule out every estimator we need many laws in $\Pclass_d\subseteq\Tclass_d(2)$ that are separated from each other and close to $\gamma$.

Every lower bound comes from Fano's inequality applied to a packing (Proposition~\ref{prop:pack} in Appendix~\ref{app:packing}): for a
degree $k$ and an amplitude $a$ with $ak/\sqrt d$ below a small constant there are $e^{c/\rho}$ laws in $\Pclass_d$ that match $\gamma$
through degree of order $k$, are at TV distance at least $a/8$ from each other and have $\KL(p_i\|\gamma)=O(a^2)$, where
$\rho=(2k/d)^{k/2}$ for $k\le d/8$ and $\rho=(1+k/(2d))^{-d/2}$ for $k>d/8$. So $n\gtrsim a^{-2}/\rho$ samples are needed, and $1/\rho=\binom{d+k}k^{\Theta(1)}$ in both ranges. Curvature allows $a$ up to order
$\sqrt d/k$, as in the warm-up, and $a\asymp\eps$ with $k\asymp\sqrt d/\eps$ gives the TV lower bound.

\paragraph{A random field of degree $k$.}
Let $G$ be a standard Gaussian tensor of order $k$ and $h_G(x)=\langle G,(x/\|x\|)^{\otimes k}\rangle$. At each point $h_G(x)$ is a
standard Gaussian, and the covariance of two points is the $k$th power of the cosine of their angle, whose average absolute value over a
uniform direction is at most $(2k/d)^{k/2}=\rho$. So changing $G$ by a unit vector changes $h_G$ by at most $\sqrt\rho$ in $L^2(\gamma)$,
and Gaussian concentration leaves room for $e^{c/\rho}$ separated fields. To keep the Hessian of $\gamma e^{ah_G-a^2/2}$ within the
curvature bound everywhere, we keep the points where $h_G$ and its derivatives have typical size, which carry all but $e^{-cd}$ of the mass,
extend from there by a convex-envelope construction \citep{alm}, and correct the moments through degree $b_1k$ by an exponentially small
polynomial term (Appendices~\ref{app:field} and~\ref{app:repair}).

\paragraph{High accuracy: a periodic field.}
For $k>d/8$ we use a trigonometric field with $(2\ell)^d$ integer frequencies, each coordinate of size between $4\ell$ and $5\ell$ for
$\ell\asymp\sqrt{k/d}$. Fourier orthogonality bounds the squared norm of the map $G\mapsto h_G$ into $L^2(\gamma)$ by $(C/\ell)^d\le\rho$, and since every frequency has norm of order $\sqrt k$, all Hermite
moments through degree $k$ are exponentially small and can be removed by a tiny correction. Curvature is controlled on each of $\ell^d$
small cubes; these constraints are symmetric and convex in $G$, so the Gaussian correlation inequality \citep{gci} makes the cost of imposing
all of them negligible against $1/\rho$ (Appendix~\ref{app:fine-pack}).

\paragraph{Why the score stays hidden.}
For the score we take $k$ a small multiple of $d/\delta^2$, at most $d/8$, and the largest amplitude that curvature allows,
$a=\eta\sqrt d/k$ for a small constant $\eta$. At $\delta=1$ the perturbation has size $a\asymp d^{-1/2}$, nearly invisible in TV, but its
gradient is larger by $\sqrt k\asymp\sqrt d$ and changes the score by a constant. Ask for the score at one more draw $X_0$, and compare with an idealized experiment in which the points are samples from $\gamma$ and $G$
is drawn afterwards from a Gaussian with mean $a\sum_j(X_j/\|X_j\|)^{\otimes k}$; the likelihood ratio is negligible while $n\le\rho^{-c}$.
There the unknown part $a\nabla h_G(X_0)$ of the score has conditional variance about $a^2k=\eta^2d/k$, a large multiple of $\delta^2$
(Appendix~\ref{sec:clean-lower}). At noise level $t$ the gradient of the field is damped by a factor of about $e^{-kt/2}$, which gives the
lower bound of Theorem~\ref{thm:noise} (Appendix~\ref{app:noise-lower}). For $\delta<1$ the periodic laws have densities between
$\frac12\gamma$ and $\frac32\gamma$ and no Hermite components through degree $k$, so the Gaussian Poincar\'e inequality on those
components turns TV separation $a$ into score separation of order $a\sqrt k$, and Fano applies directly (Appendix~\ref{app:score-fine}).

\paragraph{From the score to Wasserstein distance.}
Two laws in $\Pclass_d$ that are close in $W_2$ have close scores: $J^{3/2}\le\frac92W_2(p,q)(J+\frac94d)$ for
$J=\E_p\|\nabla\log p-\nabla\log q\|^2$ (Lemma~\ref{lem:interpolate}, from the HWI inequality of \citet{ottovillani}). So a $W_2$
estimator, projected to $\Pclass_d$, yields a score with squared error $O((dh)^{2/3})=O(d/m)$ for $m=(d/h^2)^{1/3}$, and the score
lower bound gives the $W_2$ lower bound.

\section{Explicit algorithms}
\label{sec:sampler}
The estimator of Theorem~\ref{thm:estimator} is a search. For TV and for the score, polynomial regression does as well, up to the
constant in the exponent. Let $X\sim p$ and $Y_t=X+B_t$ for an independent standard Brownian motion $B$. At each $t>0$ samples
from $p$ give labeled data for $s_t$, since
\begin{equation}\label{eq:tweedie}
 \E[-Z/\sqrt t\mid X+\sqrt t\,Z=y]=s_t(y),\qquad Z\sim\gamma .
\end{equation}
We regress $-Z/\sqrt t$ on the polynomials of degree at most $m$ in $X+\sqrt t\,Z$ by least squares.

\paragraph{Averaging over noise gains a factor $m$.}
Let $E_m(t)$ be the distance in $L^2(p_t)$ from $s_t$ to vector polynomials of degree at most $m$.
\begin{lemma}\label{lem:gain}
For $p\in\Pclass_d$ and $m\ge1$,
\[
 E_m(0)^2\le\frac{32d}m,\qquad
 \int_0^\infty E_m(t)^2\dd t\le\frac{36d}{m^2}.
\]
The second bound also holds for the right-endpoint sum on a uniform grid of
step $\tau$, up to a factor $e^{(m-1)\tau/2}$. For $p\in\Tclass_d(K)$ and $m+1\ge4e^L$, bounds of the same form hold with constants
depending on $K$ (Lemma~\ref{lem:approx-T}).
\end{lemma}
The second bound is smaller by a factor $m$ because noise damps the part of the score above degree $m$ by a factor of about
$e^{-cmt}$. The proof pairs $f_t(y)=y+(1+t)s_t(y)$, whose total change along the heat flow is $O(d)$, with the decay $(1+t)^{-cm}$ of
test functions orthogonal to polynomials of degree $m$. That decay follows from the heat-flow analysis of \citet{kp} along the route suggested by \citet[footnote~7]{cgmv}
(Appendices~\ref{app:decay} and~\ref{app:heat-score}).

\begin{figure}[t]
\hrule
\smallskip
\textbf{Train once} on $X_1,\ldots,X_n$. Set $m=\lceil128\sqrt d/\eps\rceil$,
$T=128d/\eps^2$, $S=\lceil T^2\rceil$ and $\tau=T/S$.
The sample size is $n=\lceil C_0\mathsf Bd\ell^2/\eps^2\rceil$ with $\mathsf B=\binom{d+m}m$,
$\ell=\lceil\log_2(2d/\eps)\rceil$ and a large absolute $C_0$.
\begin{enumerate}
\item For $j=1,\ldots,S$ put $t=j\tau$ and draw independent $Z_i\sim\gamma$.
Regress $-Z_i/\sqrt t$ on all monomials through degree $m$ of
$X_i+\sqrt t\,Z_i$ by least squares.
\item Store the fit as $\widehat s_j$, with predictions projected to the ball
of radius $4\sqrt{(d+\lceil\log_2n\rceil)/t}$. Keep $x_0=X_1$.
\end{enumerate}
\textbf{Draw repeatedly.} Start at $W_S\sim N(x_0,TI)$. For $j=S,\ldots,1$ use
a fresh $Z'_j\sim\gamma$ and set
\[
 W_{j-1}=W_j+\tau\widehat s_j(W_j)+\sqrt\tau\,Z'_j .
\]
Return $W_0$.
\smallskip\hrule
\caption{The TV sampler for constant error on $\Pclass_d$. All regressions can reuse the same
observations. On $\Tclass_d(K)$ the constants $128$ become large constants depending on $K$. The explicit $W_2$ sampler
(Appendix~\ref{app:construct-warm}) differs.}
\label{fig:train}
\end{figure}

\paragraph{The sampler.}
Figure~\ref{fig:train} is a standard reverse diffusion with polynomial score
fits. Comparing the joint law of its steps with that of $(Y_{T},\ldots,Y_\tau,Y_0)$ gives
\[
 \KL(p\|\widehat P)\le\frac{\E\|X-x_0\|^2}{2T}+d\tau
 +\frac\tau2\sum_{j=1}^S\|\widehat s_j-s_{j\tau}\|_{2,p_{j\tau}}^2
\]
for $p\in\Pclass_d$, where $X\sim p$ is fresh (Appendix~\ref{app:reverse-chain}). Only the
\emph{integrated} score error enters, so Lemma~\ref{lem:gain} applies. With $\mathsf B=\binom{d+m}m$ features the fit at time $t$ has expected
squared error at most $E_m(t)^2+C(d+\log n)\mathsf B/(nt)$, and the factor $1/t$ contributes only a harmonic sum. Degree $m\asymp\sqrt d/\eps$
and $n=\mathsf B\operatorname{poly}(d/\eps)$ samples give $\E\KL(p\|\widehat P)\le\eps^2$ with $\mathsf B^3\operatorname{poly}(d/\eps)$
operations (Appendix~\ref{app:sample-sampler}).

\paragraph{Learning the score.}
For the clean score there is no integral to help, and labels exist only for $t>0$. We fit at the single level $t=1/m$ with $m$ a large
multiple of $d/\delta^2$, store one draw $Z\sim\gamma$, and return $x\mapsto\widehat s_t(x+\sqrt t\,Z)$. Since the clean score is
$K$-Lipschitz, the shift costs at most $K^2dt$ in expected squared error. The total is $O(d/m)$ with $\mathsf B\operatorname{poly}(d,m)$ samples
(Appendix~\ref{app:clean-score}). Both algorithms work on $\Tclass_d(K)$ (Theorem~\ref{thm:explicit-T}), but only once $m+1\ge4e^L$,
which is $4e^{50}$ for $K=2$. On $\Pclass_d$ a different explicit sampler attains the $W_2$ rate of Theorem~\ref{thm:accuracy} for every fixed $h$ and for every
$h\le1$ (Theorem~\ref{thm:filter-main}, Appendix~\ref{app:construct-warm}, and Theorem~\ref{thm:filter-accuracy},
Appendix~\ref{app:filter-accuracy}).

\section{Related work and limitations}
\paragraph{Sampling and score estimation.}
\citet{chensampling}, \citet{benton} and \citet{conforti} show that diffusion samplers are accurate when the score error is small on average
over noise levels, and \citet{gnzscore} treat $W_2$; our TV sampler uses such a bound. \citet{chewiddpm} relate score estimation to
parameter and density estimation and, in particular, turn guarantees for noisy DDPM scores into PAC density estimation;
Theorem~\ref{thm:necessary} shows that the clean score alone gives no such guarantee. Corollary~\ref{cor:integrated} combines known steps: its
lower bound turns scores into a sampler and the sampler into a TV learner, much as \citet{chewiddpm} turn scores into density
estimates, and in fixed $d$ this route gives minimax TV rates \citep{oko,zhangdiff,caili}. For fixed $d$, minimax rates are known for Lipschitz scores \citep{wwy}, for scores at all noise
levels on an interval \citep{doumatching}, and for distributions learned by diffusion models \citep{oko,zhangdiff,gaojiao}. In the analysis
of \citet{doumatching} the minimax score rate at low noise matches that for estimating a derivative of the density (their Section~4.2), while their sampler
attains the minimax density rate (their Section~3.3). For log-concave densities on the line the minimax score risk can be infinite while the
density is learnable \citep{lewisscore}; in our class both tasks are always possible, and the separation is in the growth with $d$.
\citet{koehler} relate the efficiency of score matching to isoperimetry, and \citet{songhard} shows that score estimation can be
computationally hard when it is statistically easy. Theorem~\ref{thm:necessary} is close to \citet{wwy}, whose score rate $n^{-2/(d+4)}$ on subgaussian laws with Lipschitz scores degrades
with $d$, and to \citet{koehler}; it adds an explicit $e^{cd}$ bound for learning the law itself.

\paragraph{Low-dimensional data.}
\citet{gupta} give an earlier statistical gap between learning the score in $L^2$ and learning the distribution: score accuracy
$\eps^2/\sigma^2$ in $L^2$ at noise level $\sigma$ needs $\operatorname{poly}(1/\sigma)$ samples, because of a rare component far away, while a
weaker quantile error that suffices for sampling needs a number independent of $\sigma$ at each level. Their gap is driven by the noise level and rare far
mass; that of Theorem~\ref{thm:subspace} is driven by dimension and holds for strongly log-concave shapes. Upper bounds in the subspace dimension are given by
\citet{chenlow}, who split the score into tangential and normal parts as we do, and, for data near a manifold, by \citet{yakovlev}.
\citet{wucai} learn laws on a union of unknown $k$-dimensional subspaces with sub-Gaussian shapes to $W_1$ error $\eps$ from
$\widetilde O(\eps^{-(k\vee2)})$ samples, with constants depending on $k$; Theorem~\ref{thm:subspace} fixes the error and lets $k$ grow. \citet{liuscore} finds sharp minimax rates for scores of Gaussian location mixtures in fixed dimension, \citet{wwy} the rate for Lipschitz scores, and
\citet{gkl} learn mixtures of identity-covariance Gaussians, including Gaussian smoothings of laws near low-dimensional sets, with diffusion
models. We are not aware of a lower bound that separates the score from the law in the intrinsic dimension.

\paragraph{Heat flow and moments.}
\citet{klord}, whose time parameter is the noise variance as here, prove that $D(t)$ is convex in $t$ when $q$ is log-concave, under their
Conjecture~4.2, and state that they could not prove convexity of $\log D$. Since $D'=-J/2$, that would say that $J/D$ is nonincreasing.
Proposition~\ref{prop:quotient} is a statement of the same kind, and neither implies the other. It loses a constant factor $\Gamma$, gains
the factor $(1+t)/(1+u)$, and needs both laws in $\Tclass_d(K)$, while \citet{klord} allow any $p$. It needs no log-concavity. \citet{biz26} announced the Gaussian rate of polynomial
approximation for strongly log-concave laws in a talk on joint work with Klartag, and \citet{cgmv}, who prove low-degree learning for
graphical models through localization schemes, point to Gaussian observations and the analysis of \citet{kp} as a route to such an approximation (their footnote~7). We prove
the bound we use (Appendix~\ref{app:decay}), and its integrated form, Lemma~\ref{lem:gain}, is ours. \citet{tuanhiep} bound the TV error of
recovering a Gaussian location mixture from its moments; for degrees much larger than $d$ it decays exponentially in the degree, far faster
than here.

\paragraph{Density estimation.}
\citet{mcdonald} gives minimax density rates when the dimension grows with the sample size, and \citet{nwbert}, \citet{gskl} and
\citet{ghjzflow} give Wasserstein rates in fixed dimension. For log-concave densities \citep{kim,dks,kur}, the exponential lower bound of
\citet{kur} uses convex supports, which bounded curvature excludes. Laws that match many Gaussian moments are a standard source of
statistical-query hardness \citep{dksq}, so the mechanism of our lower bounds is not new; what we add are upper bounds that match it on all
of $\Tclass_d(K)$, at three different rates and at every accuracy (for $W_2$, up to $m=d$). \citet{sck} and \citet{cks} learn Gaussian mixtures with score-based methods.

\paragraph{Concurrent work.}
The supplement also contains two related preprints; both use the random fields of Section~\ref{sec:lower} or rates proved here. \citet{anontest} tests whether a
law in $\Pclass_d$ is $\gamma$, in TV and in relative Fisher information, at every accuracy. Its lower bounds use the random fields of
Section~\ref{sec:lower}, and by the reduction from testing to learning they give lower bounds of the same order as ours, on $\Pclass_d$, for
learning the law in TV and for learning the score, at constant error and at every accuracy of Theorem~\ref{thm:accuracy}. Its own results
are testing upper bounds and stability estimates; it has no learning upper bound and no $W_2$ or noise-level result. So the lower bounds
of Theorems~\ref{thm:constant} and~\ref{thm:accuracy} for TV and the score coincide with those implied there, and the rest is new here: the
upper bounds, the $W_2$ results, Theorem~\ref{thm:noise}, Corollary~\ref{cor:integrated} and the algorithms. \citet{diffscore} gives a
sampler query access to approximate scores at every noise level and counts queries. Allowed samples as well, its clean TV lower bound
$\exp(\Omega(\sqrt d/\log d))$ is weaker than $d^{\Theta(\sqrt d)}$ but holds in a stronger information model; its sample rate
$\exp(\Theta(s^{-1}\log^2d))$ for the noised law at time $s=d^{-\beta}$, $0<\beta<\frac12$, in TV has the order of Theorem~\ref{thm:noise}
at that level, for a different target.

\paragraph{Limitations.}
These are worst-case results. On $\Tclass_d(K)$ every task of Theorem~\ref{thm:constant} is superpolynomial in $d$. The lower bounds, and hence the
separations, are attained by strongly log-concave laws close to $\gamma$ that are invisible to low-degree statistics; many modes enter only
through the class on which the upper bounds hold. We make no prediction for structured data or trained networks. Upper and lower bounds agree up to constant factors in $\log N$, so the
sample sizes themselves can differ by a power. On $\Tclass_d(K)$ those constants depend on $K$ through $e^{7L}$, with $L$ cubic in $K$, and
we do not know the right dependence. On $\Tclass_d(K)$ the upper bounds for $W_2$ and for noisy scores, and those for mixtures (at constant error only,
Theorem~\ref{thm:mixtures}), come from a search, not an efficient algorithm. The explicit algorithms for TV and the score on $\Tclass_d(K)$ need a degree above $4e^L$, so
their guarantees are asymptotic only; the explicit $W_2$ sampler is proved only on $\Pclass_d$; all of them return samplers, not
densities, and are analyzed in exact arithmetic. The explicit $W_2$ sampler is proved for $h\le1$ and for fixed $h$, not for $h$ growing with $d$.
Corollary~\ref{cor:matched} fixes the ratio of the exponents only up to constant factors, so for $\delta\le d^{-1/2-a}$ it does not say
which task is cheaper. For data near a subspace the gap needs small $\sigma$ and a narrow window of $k$, and the score upper bounds are statistical and use a factor-2
estimate of $\sigma$ (Appendix~\ref{app:subspace}).
Corollary~\ref{cor:integrated} uses unit weight in $t$, fixed $\delta$,
and steps $\tau\le1/d$; we do not treat other weightings. Mixtures of $k$ members of $\Tclass_d(K)$ with any weights and means add only $\log k$ to the exponent at constant error in TV
and for the score; $W_2$ needs the means in a ball of radius $R$, and for $2\le k\le2^d$ and $R\ge\sqrt d$ it pays $\log k+\log R$ (Theorem~\ref{thm:mixtures}). Explicit algorithms for
$W_2$ and for noisy scores at every accuracy remain open.

\label{mainend}
\clearpage
\section*{Impact Statement}
This work quantifies the information needed for density and score estimation
under shape constraints. It provides no empirical assessment or
deployment recommendation.

\section*{AI Disclosure Statement}
OpenAI's GPT-6 Astra models and Anthropic's Claude models contributed to the proofs, constructions, code, literature review, drafting and checking. The authors are responsible for all claims.

\clearpage
\appendix
\onecolumn
\raggedbottom
\input{notation}
\input{warmup-proof}

\input{class}
\input{mixtures}
\input{subspace}
\input{moments}
\input{necessary}
\input{decay}
\input{projection}
\input{sampler}

\input{global}
\input{score-upper}
\input{explicit-class}

\input{packing}
\input{fields}
\input{score-lower}
\input{noise-lower}
\input{transport-lower}
\input{warm}
\input{extrapolation}
\end{document}

%% file: notation.tex
\section{Guide to the appendices}\label{app:guide}

\paragraph{Where each result is proved.}
The table lists the inputs of each proof and the class on which it holds. An entry in the last column is used as a
black box, so each row can be checked on its own given the rows it cites.

\begin{center}
\small
\begin{tabular}{@{}p{0.30\textwidth}p{0.10\textwidth}p{0.22\textwidth}p{0.30\textwidth}@{}}
\toprule
Result & Class & Proof & Uses\\
\midrule
\multicolumn{4}{@{}l}{\emph{Warm-up}}\\
Proposition~\ref{prop:warm} & $\Pclass_d$ & Appendix~\ref{app:warm-proof} & self-contained\\
\midrule
\multicolumn{4}{@{}l}{\emph{Upper bounds by moment matching}}\\
Quotient, Proposition~\ref{prop:quotient} & $\Tclass_d(K)$ & Appendix~\ref{app:class} & Lemma~\ref{lem:T-hess}\\
Moments, Theorem~\ref{thm:moments} & $\Tclass_d(K)$ & Appendix~\ref{app:class} & Proposition~\ref{prop:quotient}, Lemmas~\ref{lem:T-conseq}--\ref{lem:T-chi}\\
Estimator, Theorem~\ref{thm:estimator} & $\Tclass_d(K)$ & Appendix~\ref{app:class} & Proposition~\ref{prop:T-stable}, Lemma~\ref{lem:T-crude}\\
Examples, Proposition~\ref{prop:examples} & & Appendix~\ref{app:class} & self-contained\\
Mixtures, Theorem~\ref{thm:mixtures} & mixtures & Appendix~\ref{app:mixtures} & Proposition~\ref{prop:T-stable}, Lemma~\ref{lem:T-hess}; lower bounds of Theorem~\ref{thm:constant}\\
Subspace, Theorem~\ref{thm:subspace} & subspace & Appendix~\ref{app:subspace} & in dimension $k$: Theorems~\ref{thm:explicit-T} and~\ref{thm:accuracy}, Corollary~\ref{cor:noise-angular}, Lemmas~\ref{lem:interpolate} and~\ref{lem:curvature}, Appendices~\ref{app:class}, \ref{sec:clean-lower} and~\ref{app:from-packing}\\
Explicit constants, Proposition~\ref{prop:gauss-ref} & $\Pclass_d$, $q=\gamma$ & Appendix~\ref{app:moments} & Theorem~\ref{thm:heat-jackson}\\
Counterexample, Theorem~\ref{thm:necessary} & beyond (ii) & Appendix~\ref{app:necessary} & self-contained; Theorem~\ref{thm:estimator} only for the remark on (ii)\\
\midrule
\multicolumn{4}{@{}l}{\emph{Explicit algorithms}}\\
Polynomial approximation, Theorem~\ref{thm:heat-jackson} & & Appendix~\ref{app:decay} & self-contained\\
Averaging over noise, Lemma~\ref{lem:gain} & $\Pclass_d$ & Appendix~\ref{app:heat-score} & Theorem~\ref{thm:heat-jackson}, Lemma~\ref{lem:curvature}\\
Sampler in TV and KL, Theorem~\ref{thm:arithmetic-sampler} & $\Pclass_d$ & Appendices~\ref{app:reverse-chain}--\ref{app:sample-sampler} & Lemmas~\ref{lem:gain}, \ref{lem:reverse-kl} and~\ref{lem:clipped-score}\\
Score, Theorem~\ref{thm:clean-upper} & $\Pclass_d$ & Appendix~\ref{app:clean-score} & Theorem~\ref{thm:heat-jackson}, Lemmas~\ref{lem:curvature} and~\ref{lem:clipped-score}\\
TV and score, Theorem~\ref{thm:explicit-T} & $\Tclass_d(K)$ & Appendix~\ref{app:explicit-T} & Lemmas~\ref{lem:approx-T}, \ref{lem:T-hess}, \ref{lem:reverse-kl} and~\ref{lem:clipped-score}\\
Integrated scores, Corollary~\ref{cor:integrated} & $\Tclass_d(K)$ & Appendix~\ref{app:integrated} & Theorem~\ref{thm:constant}, Lemmas~\ref{lem:reverse-kl}, \ref{lem:approx-T} and~\ref{lem:clipped-score}\\
Sampler in $W_2$, Theorems~\ref{thm:filter-main} and~\ref{thm:filter-accuracy} & $\Pclass_d$ & Appendices~\ref{app:construct-warm}, \ref{app:filter} and~\ref{app:filter-accuracy} & Theorem~\ref{thm:heat-jackson}, Lemmas~\ref{lem:reverse-kl} and~\ref{lem:clipped-score}\\
\midrule
\multicolumn{4}{@{}l}{\emph{Lower bounds (on subsets of $\Pclass_d\subseteq\Tclass_d(2)$)}}\\
Packing, Proposition~\ref{prop:pack}, and TV & $\Mclass_d(r)$ & Appendices~\ref{app:packing}--\ref{app:fine-pack} & self-contained; Gaussian correlation inequality for $k>d/8$\\
Score, Theorem~\ref{thm:clean-lower}; $m\ge d$ & $\Mclass_d(r)$ & Appendix~\ref{sec:clean-lower} & random fields of Appendices~\ref{app:field}--\ref{app:repair}; Proposition~\ref{prop:pack} for $m\ge d$\\
Noisy scores, Corollary~\ref{cor:noise-angular} & $\Mclass_d(r)$ & Appendix~\ref{app:noise-lower} & construction in the proof of Theorem~\ref{thm:clean-lower}\\
$W_2$, Theorem~\ref{thm:transport-lower} & $\Mclass_d(r)$ & Appendix~\ref{app:transport-lower} & Theorem~\ref{thm:clean-lower}, Lemma~\ref{lem:interpolate}\\
\bottomrule
\end{tabular}
\end{center}

\paragraph{Assembling the main theorems.}
Every lower bound is proved on a set $\Mclass_d(r)\subseteq\Pclass_d\subseteq\Tclass_d(2)$, so it holds on every larger class. On $\Tclass_d(K)$ the
upper bounds of Theorems~\ref{thm:constant} and~\ref{thm:noise} and of Theorem~\ref{thm:accuracy} for $m\le d$ come from Theorem~\ref{thm:estimator}, and those
for $m\ge d$ from Theorem~\ref{thm:explicit-T} (Appendix~\ref{app:class-rates}). On $\Pclass_d$ they also come from explicit algorithms:
Theorem~\ref{thm:clean-upper} for the score, Theorem~\ref{thm:arithmetic-sampler} for TV, and Theorems~\ref{thm:filter-main} and~\ref{thm:filter-accuracy} for $W_2$ at constant error and at every $h\le1$.
The TV lower bound for $\eps$ close to one is at the end of Appendix~\ref{app:from-packing}. When $m\ge d$, the lower bounds follow from the case
$m=d$ for $m\le C d$, because the sample size cannot decrease when the tolerance does, and from the periodic packing for larger $m$
(Appendices~\ref{app:from-packing} and~\ref{app:score-fine}). For fixed tolerances so large that Theorem~\ref{thm:accuracy} does not apply
directly nothing is lost, since $m$ tends to infinity with $d$ for the score and for $W_2$.

\paragraph{Notation.}
Norms without a subscript are Euclidean. In the appendices on $\Pclass_d$ the symbols $c,C$ denote positive absolute constants
that may change between lines. In Appendices~\ref{app:class}, \ref{app:necessary} and~\ref{app:explicit-T} they may depend on $K$.

{\small
\begin{longtable}{@{}ll@{}}
\toprule
Symbol & Meaning\\
\midrule
\endhead
$\Tclass_d(K)$ & densities with $\|\nabla^2\log p\|_{\op}\le K$ and $\Cov(X\mid Y_t=y)\preceq KI$ for all $t>0$, $y$\\
$\Pclass_d$ & densities on $\R^d$ with $\frac12I\preceq-\nabla^2\log p\preceq2I$; a subset of $\Tclass_d(2)$\\
$\Mclass_d(r)$ & smooth members of $\Pclass_d$ that match $\gamma$ on polynomials of degree at most $r$\\
$L$, $\Gamma$ & $K(2K+1)^2$ and $e^{7L}$\\
$D(t)$, $J(t)$, $\Xi(t)$ & $\KL(p_t\|q_t)$, relative Fisher information, and $(1+t)J/D$ (Section~\ref{sec:why})\\
$\gamma$, $\gamma_1$ & standard Gaussian law or density on $\R^d$ and on $\R$\\
$N_{\TV},N_W,N_{\rm sc}$ & least sample sizes for TV, $W_2$ and score error\\
$\eps$, $h$, $\delta$ & tolerances: $\E\TV\le\eps$, $\E W_2^2\le h^2$, expected squared score error $\le\delta^2$\\
$m$ & polynomial degree, linked to the tolerances by $\delta^2=d/m$, $\eps^2=d/m^2$, $h^2=d/m^3$\\
$\mathsf B$ & $\binom{d+m}{m}$, the number of monomials of degree at most $m$ in $d$ variables\\
$S$, $\tau$ & number of steps and step size of the reverse chain (Figure~\ref{fig:train}); $N$ and $h$ in Appendices~\ref{app:reverse-chain}--\ref{app:sample-sampler}\\
$Y_t$, $p_t$, $s_t$ & noisy observation $X+\sqrt tZ$, its density, and $\nabla\log p_t$\\
$b_t$ & $2+t$, so that $-\nabla^2\log p_t\succeq b_t^{-1}I$ on $\Pclass_d$\\
$E_m(t)$ & distance in $L^2(p_t)$ from $s_t$ to vector polynomials of degree at most $m$\\
$\Pi_m$ & $L^2$ projection onto polynomials of degree at most $m$\\
$H(p,q)$ & $\|\sqrt p-\sqrt q\|_2$, with $\TV\le H\le\sqrt{\KL}$\\
$k$, $a$ & degree and amplitude of a random field in the lower bounds\\
$k$ & number of components in Appendix~\ref{app:mixtures}; subspace dimension in Appendix~\ref{app:subspace}\\
$h_G$, $H_G$ & random field with coefficient vector $G$, and its smooth extension\\
$F(k)$ & $k\log(ed/k)$, the order of $\log\binom{d+k}{k}$ for $k\le d$\\
\bottomrule
\end{longtable}
}

%% file: warmup-proof.tex
\section{Proof of the warm-up}\label{app:warm-proof}

\begin{proof}[Proof of Proposition~\ref{prop:warm}]
Relative entropy, squared $W_2$ distance and squared score error all add over
the coordinates of a product, so we take $d=1$. Write $w=\sqrt m\ge1$,
$\lambda=1/(2w^2+1)\le1/3$ and $\xi(x)=\cos(wx)$. Then
$p_m=\gamma_1(1+\lambda\xi)/Z$ with $Z=1+\lambda\E_{\gamma_1}\xi\in[1,4/3]$,
since $\E_{\gamma_1}\xi=e^{-w^2/2}$.

\paragraph{Curvature.}
With $z=\cos(wx)$,
\[
 -\frac{\dd^2}{\dd x^2}\log(1+\lambda\cos(wx))
 =\lambda w^2\,\frac{z+\lambda}{(1+\lambda z)^2} .
\]
The derivative of the fraction in $z$ has the sign of $1-\lambda z-2\lambda^2$,
which is positive for $\lambda\le1/3$. Its extreme values are therefore at
$z=\pm1$ and lie in $[-1/(1-\lambda),1/(1+\lambda)]$. Since
$\lambda w^2/(1-\lambda)=1/2$, the curvature of $-\log p_m$ lies in
$[1/2,3/2]$.

\paragraph{Score.}
The score difference is $-\lambda w\sin(wx)/(1+\lambda\cos(wx))$. The density
$p_m$ is between $\gamma_1/2$ and $4\gamma_1/3$, and
$\E_{\gamma_1}\sin^2(wx)=(1-e^{-2w^2})/2$ is between $2/5$ and $1/2$. The squared
error is of order $\lambda^2w^2$, hence of order $1/m$.

\paragraph{Relative entropy.}
Put $\zeta=p_m/\gamma_1-1=(\lambda/Z)(\xi-\E_{\gamma_1}\xi)$. Relative entropy is at
most $\E_{\gamma_1}\zeta^2\le\lambda^2$ and at least
$2\TV(p_m,\gamma_1)^2=\frac12(\E_{\gamma_1}|\zeta|)^2$. Since $|\zeta|\le2\lambda$, this
is at least $(\E_{\gamma_1}\zeta^2)^2/(8\lambda^2)$. Finally
$\E_{\gamma_1}\zeta^2=(\lambda/Z)^2(1-e^{-w^2})^2/2$ has order $\lambda^2$, so the relative
entropy has order $1/m^2$.

\paragraph{Wasserstein distance.}
For the lower bound use the $1$-Lipschitz function $\xi/w$. It gives
\[
 W_2(p_m,\gamma_1)\ge W_1(p_m,\gamma_1)\ge\frac1w\E_{\gamma_1}[\zeta\xi]
 =\frac\lambda{wZ}\,\frac{(1-e^{-w^2})^2}2 ,
\]
which has order $m^{-3/2}$. For the upper bound, $W_2(p_m,\gamma_1)$ is at most twice the
norm of $\zeta$ in $\dot H^{-1}(\gamma_1)$ \citep{peyre}. If $\zeta$ has normalized Hermite
coefficients $\zeta_j$, the square of that norm is $\sum_{j\ge1}\zeta_j^2/j$. By the
generating function, $\xi$ has squared coefficient $e^{-m}m^j/j!$ at each even $j$ and
zero at odd $j$. Therefore
\[
 W_2^2(p_m,\gamma_1)\le\frac{4\lambda^2}{Z^2}\sum_{j\ge1}\frac{e^{-m}m^j}{j!\,j}
 \le\frac{8\lambda^2}{m}\sum_{j\ge1}\frac{e^{-m}m^{j+1}}{(j+1)!}
 \le\frac{8\lambda^2}m ,
\]
using $1/j\le2/(j+1)$. This has order $1/m^3$.
\end{proof}

\begin{figure}[h]
\centering
\includegraphics[width=0.6\textwidth]{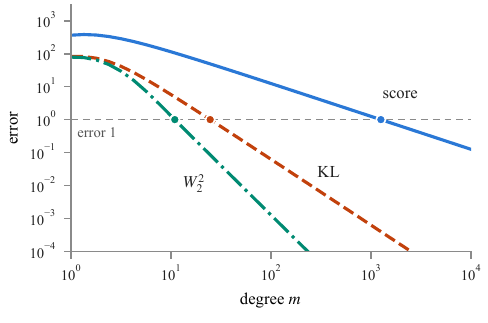}
\caption{Score error, KL and $W_2^2$ between the single law $P_m$, a perturbation of frequency $\sqrt m$, and
$\gamma$, computed by quadrature for $d=10^4$. No sampling is involved. The slopes approach $-1$, $-2$ and $-3$. Dots
mark where each error equals one, close to $m=d/8$, $\sqrt d/4$ and $d^{1/3}/2$.}
\label{fig:three}
\end{figure}

\paragraph{Exact values.}
Figure~\ref{fig:three} shows the three quantities of Proposition~\ref{prop:warm} for one value of $d$.

%% file: class.tex
\section{Moment matching and the single estimator on $\Tclass_d(K)$}\label{app:class}
This appendix proves Theorems~\ref{thm:moments} and~\ref{thm:estimator}, the upper bounds of Section~\ref{sec:results} on $\Tclass_d(K)$, and
Proposition~\ref{prop:examples}. Throughout, $p_t$ is the law of $Y_t=X+\sqrt t\,Z$ with $X\sim p$ and
independent $Z\sim\gamma$, and $s_t=\nabla\log p_t$. Every constant depends only on $K$. Put
\[
 L=K(2K+1)^2,\qquad \Gamma=e^{7L}.
\]
Condition (ii) of the class says that every tilt of $p$ by $\exp(h\cdot x-\lambda\|x\|^2/2)$ with $h\in\R^d$ and
$\lambda>0$ has covariance at most $K I$, since the law of $X$ given $Y_t=y$ is the tilt with $h=y/t$ and
$\lambda=1/t$. For linear tilts alone, the limit $\lambda\to0$, it says that the log-Laplace transform of $p$ is
$K$-smooth.

The main text uses the following theorem only through its consequences.

\begin{theorem}[One estimator for all losses]\label{thm:estimator}
For every $K\ge1$ there are $c,C>0$ such that for all $d\ge1$ and real $m\ge C$ some estimator
$\widehat p$ with values in $\Tclass_d(K)$ uses $n\le\exp(Cm\log(2+d/m))$
samples and has, for every $p\in\Tclass_d(K)$ at once,
\begin{gather*}
 \E\|\nabla\log\widehat p-\nabla\log p\|_{2,p}^2\le Cd/m,\\
 \E\KL(p\|\widehat p)\le Cd/m^2,\qquad \E W_2^2(\widehat p,p)\le Cd/m^3,\\
 \E\|\nabla\log\widehat p_t-\nabla\log p_t\|_{2,p_t}^2\le C(d/m)e^{-cmt}\quad(t\le1).
\end{gather*}
\end{theorem}
The estimator returns a member of $\Tclass_d(K)$ whose moments through degree $m$ nearly best fit the empirical ones, after centering. It is a search over the class and is not computationally efficient. With $m$ chosen for each target it gives the upper bounds of Theorems~\ref{thm:constant} and~\ref{thm:noise} and those of
Theorem~\ref{thm:accuracy} for $m\le d$; for $m\ge d$, polynomial regression gives them (Theorem~\ref{thm:explicit-T}).
The constants depend on $K$, very badly. Our proof gives a threshold on $m$ of order $e^{7L}L$ with $L=K(2K+1)^2$.

\subsection{The class along the heat flow}
\begin{lemma}\label{lem:T-hess}
Let $p\in\Tclass_d(K)$, $\mu=\E_pX$ and $H_t=-\nabla^2\log p_t$.
\begin{enumerate}
\item $\E e^{h\cdot(X-\mu)}\le e^{K\|h\|^2/2}$ for $h\in\R^d$, $\E\|X-\mu\|^2\le Kd$, and $\E e^{\theta\|X-\mu\|^2}\le(1-2K\theta)^{-d/2}\le
e^{2K\theta d}$ for $0\le\theta\le1/(4K)$.
\item For all $t\ge0$ and $y$, $\bigl\|H_t(y)-\frac1{1+t}I\bigr\|_{\op}\le\frac L{(1+t)^2}$.
\end{enumerate}
\end{lemma}
\begin{proof}
1. For $t>0$ let $\psi_t(h)=\log\int p(x)e^{h\cdot x-\|x\|^2/(2t)}\dd x$, which is finite. Its Hessian is the covariance of $X$ given
$Y_t=th$, so $\psi_t(h)\le\psi_t(0)+h\cdot\nabla\psi_t(0)+K\|h\|^2/2$. As $t\to\infty$, $\psi_t(0)\to0$ and the tilted laws at
$h=0$ converge to $p$ in total variation. Their covariances are at most $K I$, so by Chebyshev's inequality and tightness their
means $\nabla\psi_t(0)$ stay bounded. Along a sequence they converge to some $b$, and monotone convergence gives $\log\E e^{h\cdot X}\le
h\cdot b+K\|h\|^2/2$. Expanding at $h=0$ shows $b=\mu$. The second moment in each direction is then at most $K$.
Averaging the first bound over $h\sim N(0,2\theta I)$ gives the last one, since
$-\frac12\log(1-x)\le x$ for $0\le x\le\frac12$.

2. At $t=0$ the left side is at most $K+1\le L$. Let $t>0$ and let $\Sigma=\Cov(X\mid Y_t=y)$. Differentiating the Gaussian convolution
gives $H_t(y)=t^{-1}I-t^{-2}\Sigma$. The posterior has a $C^2$ potential $U$ with $\nabla^2U\preceq(K+1/t)I$. For a unit vector $e$,
integration by parts gives $\Cov(e\cdot X,e\cdot\nabla U)=1$ and $\Var(e\cdot\nabla U)=\E[e^\top\nabla^2U e]\le K+1/t$, so
$\Sigma\succeq(K+1/t)^{-1}I$ by Cauchy--Schwarz and
\[
 H_t\preceq\frac K{1+Kt}I,\qquad \frac K{1+Kt}-\frac1{1+t}=\frac{K-1}{(1+Kt)(1+t)}\le\frac L{(1+t)^2}.
\]
For the lower bound suppose first $t\ge1/(2K)$. By (ii), $H_t-\frac1{1+t}I\succeq\bigl(\frac1{t(1+t)}-\frac K{t^2}\bigr)I\succeq
-\frac K{t^2}I$, and $(1+t)/t\le2K+1$. If $t<1/(2K)$, the posterior potential satisfies $\nabla^2U\succeq(1/t-K)I\succ0$, so the Poincar\'e
inequality gives $\Sigma\preceq\frac t{1-Kt}I$ and $H_t\succeq-\frac K{1-Kt}I\succeq-2K I$. Then
$H_t-\frac1{1+t}I\succeq-(2K+1)I$ and $(1+t)^2\le(2K+1)^2/(4K^2)$, while $(2K+1)^3/(4K^2)\le L$ because $2K+1\le4K^3$.
\end{proof}

\paragraph{Regularity.} We use these facts freely. (a) For $t\ge t_0>0$ all derivatives of $\log p_t$ of order two and more
are bounded, since they are polynomials in $1/t$ and the posterior cumulants, and the posterior is subgaussian with
constant $K$ by the argument of Lemma~\ref{lem:T-hess}(1) applied to its linear tilts. (b) Every $s_t$ grows at most linearly, uniformly for $t\le t_1$. (c)
$p_t$ has subgaussian tails, and $p_t\le(t_1/t_0)^{d/2}p_{t_1}$ for $t_0\le t\le t_1$. So expectations of functions of polynomial growth may be
differentiated in $t>0$ and integrated by parts in space. (d) As $t\downarrow0$, $s_t(y)\to s_0(y)$ and $\log p_t(y)\to\log p(y)$ locally uniformly. Indeed integration by
parts gives $s_t(y)=\E[s_0(X)\mid Y_t=y]$, so $\|s_t(y)-s_0(y)\|\le K\,\E[\|X-y\|\mid Y_t=y]$, and
$\E[\|X-y\|^2\mid Y_t=y]=\operatorname{tr}\Sigma+t^2\|s_t(y)\|^2\le2td+t^2\|s_t(y)\|^2$ for $t\le1/(2K)$.
(e) The quantities $D$, $J$ and $\Xi$ defined below are continuous on $[0,\infty)$. On $(0,\infty)$ this follows from (a)--(c). At $t=0$,
write each expectation under $p_t$ as an expectation over the coupling $(X,Z)$, with integrand evaluated at $X+\sqrt tZ$. The laws
$p_t$ with $t\le1$ are subgaussian with one constant by Lemma~\ref{lem:T-hess}(1). By Lemma~\ref{lem:T-hess}(2), $\log p_t$ and
$\log q_t$ have Hessians bounded uniformly in $t\le1$. Their values and gradients at the origin are bounded for $t\le1$, by (d) near $t=0$
and by continuity in $t$ on $[t_0,1]$, so they and their gradients grow at most quadratically and linearly, with constants uniform in $t\le1$. The integrands, namely $\log p_t-\log q_t$ and products of two scores, are therefore dominated by
$C(1+\|X\|^2+\|Z\|^2)$, which is integrable, and they converge pointwise by (d). Dominated convergence gives continuity of $D$ and $J$
at $0$, and $D(0)>0$ gives continuity of $\Xi$.

\subsection{The quotient of Fisher information and entropy}
Let $p,q\in\Tclass_d(K)$ be distinct. Write $f_t=\log(p_t/q_t)$ and
\[
 D(t)=\KL(p_t\|q_t),\quad J(t)=\E_{p_t}\|\nabla f_t\|^2,\quad B(t)=\E_{p_t}\|\nabla^2f_t\|_F^2,\quad
 \Xi(t)=(1+t)\frac{J(t)}{D(t)} .
\]
$D(t)>0$ for all $t$, because Gaussian convolution is injective.

\begin{proof}[Proof of Proposition~\ref{prop:quotient}]
We prove three statements.
\begin{enumerate}
\item For $t>0$, $D'=-J/2$ and $J'\le-B-\dfrac{2J}{1+t}+\dfrac{2LJ}{(1+t)^2}$.
\item For $t\ge0$, $J^2\le2D\Bigl(B+\dfrac J{1+t}+\dfrac{5LJ}{(1+t)^2}\Bigr)$.
\item $\Xi(u)\le\Gamma \Xi(t)$ for $0\le t\le u$.
\end{enumerate}
The third is the proposition.

1. Drop the subscript $t$ and write $u=p_t$, $v=q_t$. By the heat equation and integration by parts,
\[
 D'=\tfrac12\int f\Delta u-\tfrac12\int\frac uv\Delta v
 =-\tfrac12\int\nabla u\cdot\nabla f+\tfrac12\int u\,\nabla f\cdot\nabla\log v=-\tfrac12J,
\]
and $\partial_tf=\frac12\Delta f+\nabla\log v\cdot\nabla f+\frac12\|\nabla f\|^2$. Hence
\begin{align*}
 J'&=\int u\bigl[\tfrac12\Delta\|\nabla f\|^2+2\nabla f\cdot\nabla\partial_tf\bigr]\\
 &=\int u\bigl[\|\nabla^2f\|_F^2+2\nabla f\cdot\nabla\Delta f+2\nabla f^\top\nabla^2\log v\,\nabla f
   +\nabla\log u\cdot\nabla\|\nabla f\|^2\bigr],
\end{align*}
where we used $\nabla\log v+\nabla f=\nabla\log u$. The last term integrates to
$-\int u\Delta\|\nabla f\|^2=-2\int u[\|\nabla^2f\|_F^2+\nabla f\cdot\nabla\Delta f]$. Therefore
$J'=-B+2\E_{p_t}[\nabla f^\top\nabla^2\log q_t\nabla f]$. Insert the lower bound of Lemma~\ref{lem:T-hess}(2) for $q$.

2. Let $V=-\log q_t$, $\Lambda=\frac1{1+t}+\frac L{(1+t)^2}$ and $\theta=\frac{2L}{(1+t)^2}$, so that $\nabla^2V\preceq\Lambda I$ and
$\|\nabla^2f\|_{\op}\le\theta$ by Lemma~\ref{lem:T-hess}(2) for both laws. Assume $J>0$ and put
\[
 Q=B+\frac J{1+t}+\frac{5LJ}{(1+t)^2},\qquad h=\frac JQ .
\]
Then $h\theta\le2/5$ and $hB\le J$. The map $S=\mathrm{Id}-h\nabla f$ is the gradient of $\frac12\|x\|^2-hf$, whose Hessian is at least
$(1-h\theta)I\succeq\frac35I$. So $S$ is the gradient of a strongly convex function, hence a global diffeomorphism, and
$\log\det(I-h\nabla^2f)$ is well defined. The entropy of $S_\#p_t$ relative to
$q_t$ is nonnegative, so by the change of variables formula
\[
 0\le D+\E_{p_t}\bigl[V\circ S-V-\log\det(I-h\nabla^2f)\bigr].
\]
Taylor's formula gives $V\circ S-V\le-h\nabla V\cdot\nabla f+\frac12h^2\Lambda\|\nabla f\|^2$. Since $-\log(1-x)\le
x+\frac12x^2+|x|^3$ for $|x|\le\frac12$, the determinant term is at most $h\Delta f+\frac12h^2\|\nabla^2f\|_F^2+h^3\theta\|\nabla^2f\|_F^2$.
Integration by parts gives $\E_{p_t}[\Delta f-\nabla V\cdot\nabla f]=-J$. Altogether
\[
 0\le D-hJ+\tfrac12h^2(B+\Lambda J)+h^2\theta\,(hB)\le D-hJ+\tfrac12h^2\bigl(B+\Lambda J+2\theta J\bigr)=D-hJ+\tfrac12h^2Q=D-\frac{J^2}{2Q}.
\]

3. For $t>0$, parts 1 and 2 give
\[
 \Bigl(\frac JD\Bigr)'=\frac{J'}D+\frac{J^2}{2D^2}
 \le\frac1D\Bigl(-B-\frac{2J}{1+t}+\frac{2LJ}{(1+t)^2}+B+\frac J{1+t}+\frac{5LJ}{(1+t)^2}\Bigr)
 =\frac JD\Bigl(-\frac1{1+t}+\frac{7L}{(1+t)^2}\Bigr).
\]
So $\Xi'\le7L(1+t)^{-2}\Xi$, and $\int_0^\infty(1+t)^{-2}\dd t=1$. Continuity, item (e) above, covers $t=0$.
\end{proof}
The terms $B$ cancel exactly and the terms of order $1/(1+t)$ combine to $-1/(1+t)$. Only the integrable error
$(1+t)^{-2}$ remains, so the comparison holds over an infinite time range. For two translates of $\gamma$ one has $\Xi\equiv2$.

\begin{lemma}[Consequences of a large quotient]\label{lem:T-conseq}
Let $\nu\ge24L$, $0<\tau\le\infty$, and suppose $\Xi(t)\ge\nu$ for $0\le t<\tau$. Let $b^2=\E_p\|\nabla^2\log(p/q)\|_F^2$, so $b^2\le4K^2d$. Then
\[
 J(0)\le\frac{4b^2}\nu,\qquad D(0)\le\frac{4b^2}{\nu^2},\qquad
 J(t)\le e^{2L}J(0)(1+t)^{-\nu/4}\quad(0\le t<\tau).
\]
\end{lemma}
\begin{proof}
By part 2 of the proof above and $J/D=\Xi/(1+t)\ge\nu/(1+t)$,
\[
 \frac{\nu J}{1+t}\le\frac{J^2}D\le2B+\frac{2J}{1+t}+\frac{10LJ}{(1+t)^2}.
\]
As $L\ge9$, $\nu-2-10L\ge\nu/2$, so $J\le4(1+t)B/\nu$. At $t=0$ this is the first claim, and $D(0)=J(0)/\Xi(0)$ gives the second. For
$0<t<\tau$ insert $B\ge\nu J/(4(1+t))$ in part 1 to get $J'/J\le-\frac\nu{4(1+t)}+\frac{2L}{(1+t)^2}$ and
integrate.
\end{proof}

\begin{lemma}[Transport along the probability flow]\label{lem:T-flow}
For $p,q\in\Tclass_d(K)$ and $T>0$,
\[
 W_2(p,q)\le e^{L/2}\Bigl(\frac{W_2(p_T,q_T)}{\sqrt{1+T}}+\frac12\int_0^T\sqrt{\frac{J(t)}{1+t}}\dd t\Bigr).
\]
\end{lemma}
\begin{proof}
The laws $p_t$ solve the continuity equation with velocity $w^p_t=-\frac12\nabla\log p_t$, which is Lipschitz in space
uniformly in $t\in[0,T]$, continuous in $t$ and of linear growth. Take an optimal coupling $(Y_T,Z_T)$ of $p_T,q_T$ and solve $\dot Y=w^p_t(Y)$, $\dot
Z=w^q_t(Z)$ backwards. Then $Y_t\sim p_t$ and $Z_t\sim q_t$ for $0\le t\le T$. Let $R(t)^2=\E\|Y_t-Z_t\|^2$ and
$\kappa_t=\frac1{1+t}-\frac L{(1+t)^2}$. Since $\nabla w^q_t\succeq\frac12\kappa_tI$,
\[
 \tfrac12(R^2)'=\E(Y_t-Z_t)\cdot\bigl(w^q_t(Y_t)-w^q_t(Z_t)\bigr)+\E(Y_t-Z_t)\cdot(w^p_t-w^q_t)(Y_t)
 \ge\tfrac12\kappa_tR^2-\tfrac12R\sqrt{J(t)} .
\]
With $a(t)=\exp\int_0^t\kappa$ this gives $(R/\sqrt a)'\ge-\frac12\sqrt{J/a}$ where $R>0$, hence
$R(0)\le R(T)/\sqrt{a(T)}+\frac12\int_0^T\sqrt{J/a}$. (If $R$ vanishes, start from the first zero instead of $T$.) Finally $a(t)\ge e^{-L}(1+t)$.
\end{proof}

\begin{lemma}[Crude bounds]\label{lem:T-crude}
For $p,q\in\Tclass_d(K)$ with means $\mu_p,\mu_q$,
\begin{gather*}
 J(t)\le e^{2L}J(0)\ (t\ge0),\qquad D(0)\le\tfrac12e^{2L}J(0),\qquad W_2^2(p,q)\le e^{3L}J(0),\\
 W_2^2(p,q)\le2Kd+\|\mu_p-\mu_q\|^2,\qquad J(0)\le C_K(d+\|\mu_p-\mu_q\|^2).
\end{gather*}
\end{lemma}
\begin{proof}
Part 1 of the proof of Proposition~\ref{prop:quotient} gives $J(t)\le e^{2L}J(0)(1+t)^{-2}$. By joint convexity of entropy, $D(t)\le W_2^2(p,q)/(2t)\to0$, so
$D(0)=\frac12\int_0^\infty J\le\frac12e^{2L}J(0)$. For the third bound let $T\to\infty$ in Lemma~\ref{lem:T-flow}. The first term
vanishes because $W_2(p_T,q_T)\le W_2(p,q)$. By the bound $J(t)\le e^{2L}J(0)(1+t)^{-2}$, the second term is at most $\frac12e^{L}\sqrt{J(0)}\int_0^\infty(1+t)^{-3/2}\dd t=e^L\sqrt{J(0)}$.
An independent coupling gives the fourth bound. For the last,
$\E_p\|\nabla\log p\|^2=-\E_p\Delta\log p\le Kd$, likewise for $q$, and, as $\nabla\log q$ is $K$-Lipschitz,
$\E_p\|\nabla\log q\|^2\le2\E_q\|\nabla\log q\|^2+2K^2W_2^2(p,q)$.
\end{proof}

\subsection{From approximate moments to the three bounds}
Fix $m\ge1$ and put
\[
 x=\max(1,d/m),\quad \mathsf R=\sqrt{20K},\quad T=(Ax)^2,\quad
 A=\max\bigl(e^{12},\,4K+8\mathsf R^2,\,2L\bigr),\quad \nu=\frac m{6\Gamma}.
\]
Here $A$ depends only on $K$. Note $d/(Ax)\le m/A$. For laws $p,q$ let
\[
 \rho(p,q)^2=\sum_{k=0}^{\lfloor m\rfloor}\frac1{T^kk!}\bigl\|\E_pX^{\otimes k}-\E_qX^{\otimes k}\bigr\|_F^2 .
\]
This is the Euclidean distance of weighted moment vectors. It depends on the choice of origin.

\begin{lemma}\label{lem:T-chi}
Let $m\ge2$ and $p,q\in\Tclass_d(K)$ with $\|\mu_p\|,\|\mu_q\|\le\mathsf R\sqrt d$. If $\rho(p,q)^2\le(Ax)^{-m}$, then
$D(T)\le(Ax)^{-m/2}$.
\end{lemma}
\begin{proof}
Let $\phi_T$ be the $N(0,TI)$ density and $\sigma=p-q$ as a signed measure. Take $\mu_q$ as the origin for the moment. By Jensen's inequality,
\[
 \frac{q_T(y)}{\phi_T(y)}=\E_q\exp\Bigl(\frac{y\cdot X}T-\frac{\|X\|^2}{2T}\Bigr)\ge\exp\Bigl(-\frac{\E_q\|X\|^2}{2T}\Bigr)\ge e^{-Kd/(2T)} .
\]
Integrating products of exponentials against $\phi_T$, and expanding, gives in general coordinates
\begin{equation}\label{eq:T-chi}
 D(T)\le\int\frac{(p_T-q_T)^2}{q_T}\le e^{Kd/(2T)}\iint e^{(x-\mu_q)\cdot(x'-\mu_q)/T}\dd\sigma(x)\dd\sigma(x')
 =e^{Kd/(2T)}\sum_{k\ge0}\frac{\|M_k\|_F^2}{T^kk!},
\end{equation}
with $M_k=\int(x-\mu_q)^{\otimes k}\dd\sigma$. As $d/T\le m/A^2$, the prefactor is at most $e^m$.

\emph{Degrees $k>m$.} We have $\|M_k\|_F^2\le2\|\E_p(X-\mu_q)^{\otimes k}\|_F^2+2\|\E_q(X-\mu_q)^{\otimes k}\|_F^2$. Let $\xi=X-\mu_q$ under
either law, and let $\xi'$ be an independent copy, so $\|\E\xi^{\otimes k}\|_F^2=\E(\xi\cdot\xi')^k\ge0$. Put $s=1/(Ax)$. Since $sT=Ax\ge1$,
\[
 \sum_{k>m}\frac{\E(\xi\cdot\xi')^k}{T^kk!}\le(Ax)^{-m}\sum_{k\ge0}\frac{s^k\E(\xi\cdot\xi')^k}{k!}
 =(Ax)^{-m}\,\E e^{s\xi\cdot\xi'}\le(Ax)^{-m}\,\E e^{s\|\xi\|^2}.
\]
Here $\|\xi\|^2\le2\|X-\mu\|^2+8\mathsf R^2d$ with $\mu$ the mean of $X$, so Lemma~\ref{lem:T-hess}(1) with $2s\le1/(4K)$ bounds the last expectation by
$e^{(4K+8\mathsf R^2)sd}\le e^m$. The degrees above $m$ contribute at most $4e^m(Ax)^{-m}$ to the sum in \eqref{eq:T-chi}.

\emph{Degrees $k\le m$.} Let $\Delta_j=\int x^{\otimes j}\dd\sigma$. Expanding the tensor power, $\|M_k\|_F\le\sum_j\binom
kj\|\mu_q\|^{k-j}\|\Delta_j\|_F$. With $\|\Delta_j\|_F\le\rho\sqrt{T^jj!}$ and $z=\|\mu_q\|/\sqrt T$,
\[
 \frac{\|M_k\|_F}{\sqrt{T^kk!}}\le\rho\sum_{i=0}^k\sqrt{\binom ki}\,\frac{z^i}{\sqrt{i!}}
 \le\rho\,2^{k/2}\Bigl(\sum_i2^{-i}\Bigr)^{1/2}\Bigl(\sum_i\frac{(2z^2)^i}{i!}\Bigr)^{1/2}\le\rho\,2^{(k+1)/2}e^{z^2}.
\]
Since $z^2\le\mathsf R^2d/T\le m/8$, these degrees contribute at most $(m+1)2^{m+1}e^{m/4}\rho^2\le e^{3m}\rho^2$.

In total $D(T)\le e^m(4e^m+e^{3m})(Ax)^{-m}\le e^{6m}(Ax)^{-m}\le(Ax)^{-m/2}$, because $Ax\ge e^{12}$.
\end{proof}

\begin{proposition}[Deterministic stability]\label{prop:T-stable}
There are $c,C>0$ depending only on $K$ such that if $m\ge C$ and $p,q\in\Tclass_d(K)$ satisfy the hypotheses of Lemma~\ref{lem:T-chi}, then
\[
 J(0)\le C\frac dm,\quad D(0)\le C\frac d{m^2},\quad W_2^2(p,q)\le C\frac d{m^3},\quad
 J(t)\le C\frac dm\,e^{-cmt}\ (0\le t\le1).
\]
\end{proposition}
\begin{proof}
Take $m\ge16$ large enough that $\nu\ge24L$. Assume $p\ne q$. Let $\tau$ be the infimum of the $t\in[0,T]$ with $\Xi(t)\le\nu$, and $\tau=T$ if there is none. Put
$\eta=(Ax)^{-m/4}\le e^{-3m}x^{-m/4}$. We show first
\begin{equation}\label{eq:T-after}
 D(t)\le\eta,\qquad J(t)\le\frac{\Gamma\nu\,\eta}{1+t}\qquad\text{for }\tau\le t\le T,\text{ if some }t\in[0,T]\text{ has }\Xi(t)\le\nu .
\end{equation}
In that case $\Xi(\tau)\le\nu$ by continuity and $\Xi\le\Gamma\nu$ on $[\tau,T]$ by Proposition~\ref{prop:quotient}. Since
$D'/D=-\frac{\Xi}{2(1+t)}$ and $1+T\le2(Ax)^2\le(Ax)^3$,
\[
 D(\tau)\le D(T)(1+T)^{\Gamma\nu/2}\le(Ax)^{-m/2}(Ax)^{3m/12}=\eta .
\]
$D$ is nonincreasing and $J=\Xi D/(1+t)$, which proves \eqref{eq:T-after}.

On $[0,\tau)$ we have $\Xi>\nu$ and Lemma~\ref{lem:T-conseq} applies. Therefore, for $0\le t\le T$,
\begin{equation}\label{eq:T-J}
 J(t)\le\frac{16K^2e^{2L}d}\nu(1+t)^{-\nu/4}+\frac{\Gamma\nu\eta}{1+t}.
\end{equation}
Here $\Gamma\nu\eta\le me^{-3m}\le e^{-m}/m$. For $t\le1$, $\log(1+t)\ge t/2$, and $T\ge1$, so the first and last claims follow. If $\tau>0$ then $\Xi(0)>\nu$ and
$D(0)\le16K^2d/\nu^2$. If $\tau=0$ then $D(0)\le\eta\le1/m^2$.

For the transport bound use Lemma~\ref{lem:T-flow}. The first part of \eqref{eq:T-J} contributes at most
\[
 C_K\sqrt{\frac dm}\int_0^\infty(1+t)^{-\nu/8-1/2}\dd t\le C_K'\sqrt{\frac dm}\,\frac1m .
\]
The second part contributes at most $C_K\sqrt{m\eta}\int_0^T\frac{\dd t}{1+t}\le3C_K\sqrt m\,(Ax)^{-m/8}\log(Ax)$. Since $m\ge16$ and $(Ax)^{-1}\log(Ax)\le1$, this is
at most $3C_K\sqrt m\,(Ax)^{-m/16}\le3C_K\sqrt m\,e^{-3m/4}\le C_K'm^{-3/2}$. Finally, $1+T\ge2L$ implies $-\nabla^2\log q_T\succeq\frac1{2(1+T)}I$ by Lemma~\ref{lem:T-hess}, so
Talagrand's inequality for strongly log-concave laws gives $W_2^2(p_T,q_T)\le4(1+T)D(T)$. After division by $1+T$ this is at most $4(Ax)^{-m/2}\le4m^{-3}$. All three
contributions to $W_2(p,q)$ are $O_K(\sqrt{d/m^3})$.
\end{proof}

\begin{proof}[Proof of Theorem~\ref{thm:moments}]
Translate both laws so that their common mean is zero. Equality of moments through degree $m$ gives $\rho(p,q)=0$ (for real $m$
only $\lfloor m\rfloor$ matters). Apply Proposition~\ref{prop:T-stable}.
\end{proof}

\subsection{The estimator}
\begin{proof}[Proof of Theorem~\ref{thm:estimator}]
Let $n_0=\lceil m/d\rceil+1$ and $n_1=\lceil16e^{5m}(Ax)^m\rceil$.
\begin{enumerate}
\item Let $a$ be the mean of $n_0$ samples. Subtract $a$ from the other $n_1$ samples to get $X_1,\ldots,X_{n_1}$.
\item Compute the empirical moments $\widehat M_k=\frac1{n_1}\sum_iX_i^{\otimes k}$ for $k\le m$.
\item Let $\Tclass^0=\{q\in\Tclass_d(K):\|\mu_q\|\le\mathsf R\sqrt d\}$. Its moment vectors lie in a finite-dimensional space, so there is a countable
$\mathcal D\subseteq\Tclass^0$ whose moment vectors are dense among them. Let $\widehat q$ be the first member of $\mathcal D$ whose $\rho$-distance to the vector
$(\widehat M_k)$ is within $\frac12(Ax)^{-m/2}$ of the infimum. Return $\widehat p$, the translate of $\widehat q$ by $a$.
\end{enumerate}
The output is measurable in the data and lies in $\Tclass_d(K)$, which is invariant under translation.

\emph{The good event.} Condition on $a$ and let $p^a$ be the law of $X_1$. Let $F$ be the event that $\|a-\mu_p\|\le\mathsf R\sqrt d$ and
$\rho(\widehat M,p^a)\le\frac14(Ax)^{-m/2}$. By Lemma~\ref{lem:T-hess}(1), $a-\mu_p$ is subgaussian with constant $K/n_0$, so
$\E e^{n_0\|a-\mu_p\|^2/(4K)}\le2^{d/2}$ and
\[
 \Pr\{\|a-\mu_p\|>\mathsf R\sqrt d\}\le2^{d/2}e^{-5n_0d}\le e^{-4n_0d}\le e^{-4m}.
\]
Given $a$ with $\|a-\mu_p\|\le\mathsf R\sqrt d$,
\[
 \E\rho(\widehat M,p^a)^2\le\frac1{n_1}\sum_{k\le m}\frac{\E\|X_1\|^{2k}}{T^kk!}\le\frac{\E e^{\|X_1\|^2/T}}{n_1}\le\frac{e^m}{n_1},
\]
because $\|X_1\|^2\le2\|X_1-\E X_1\|^2+2\mathsf R^2d$ and $(4K+2\mathsf R^2)d/T\le m$. Markov's inequality bounds the probability that the second condition fails by
$16e^m(Ax)^m/n_1\le e^{-4m}$. So $\Pr(F^c)\le2e^{-4m}$.

On $F$ the law $p^a$ itself belongs to $\Tclass^0$, so the infimum is at most $\frac14(Ax)^{-m/2}$, and the triangle inequality gives
$\rho(\widehat q,p^a)\le(Ax)^{-m/2}$. All four losses are invariant under a common translation, so Proposition~\ref{prop:T-stable}, applied to $p^a$ and
$\widehat q$, bounds them as claimed.

\emph{The bad event.} On $F^c$ use Lemma~\ref{lem:T-crude}. The means of $\widehat p$ and $p$ are at distance at most $\mathsf R\sqrt d+\|a-\mu_p\|$, so every loss is at
most $C_K(d+\|a-\mu_p\|^2)$. Each coordinate of $a-\mu_p$ is subgaussian with constant $K$ and so has fourth moment at most $16K^2$, which gives $\E\|a-\mu_p\|^4\le16K^2d^2$. By Cauchy--Schwarz the
contribution of $F^c$ is at most $C_Kd\sqrt{\Pr(F^c)}\le C_K'd\,e^{-2m}$. This is at most $C_K''(d/m^3)e^{-m}$, which is within all four bounds (take $c\le1$).

\emph{Sample size.} $\log(n_0+n_1)\le C_K\,m\log(2+d/m)$, since $Ax\le A(1+d/m)$ and $n_0\le m+2$.
\end{proof}

\subsection{The rates over $\Tclass_d(K)$}\label{app:class-rates}
We prove the upper bounds of Theorems~\ref{thm:constant}, \ref{thm:accuracy} and~\ref{thm:noise}, and explain why their lower bounds hold on $\Tclass_d(K)$.
\begin{proof}
\emph{Lower bounds.} An estimator that succeeds on $\Tclass_d(K)$ succeeds on the subset $\Pclass_d$, and on $\Mclass_d(\lfloor bm\rfloor)$. The lower
bounds of Theorems~\ref{thm:constant}, \ref{thm:accuracy} and~\ref{thm:noise} on these sets (Appendices~\ref{app:packing}--\ref{app:transport-lower}) therefore hold on
$\Tclass_d(K)$.

\emph{Upper bounds.} Use Theorem~\ref{thm:estimator} with $C_1m$ in place of $m$, for a large $C_1=C_1(K)$, to turn the constants $C$ into one, and
$2\TV^2\le\KL$. For $m\le d$ the sample size is $\exp(CC_1m\log(2+d/(C_1m)))$, and $\log(2+d/(C_1m))\le\log(2+d/m)\le\frac{\log3}{\log2}\log(1+d/m)$
because $d/m\ge1$. This gives the upper bounds of Theorem~\ref{thm:accuracy} for $m\le d$, for all three losses. For Theorem~\ref{thm:constant} take $m$ a large multiple of
$d^{1/3}$, $\sqrt d$ and $d$, with the multiple depending on the tolerance.

For the score at noise level $t$ we prove more: for $0\le t\le1$ and $0<v\le c_*d$, let $m_v=\log(1+td/v)/t$, with $m_v=d/v$ at $t=0$. If $m_v\le d$ then
$\exp(Cm_v\log(1+d/m_v))$ samples suffice for expected squared error $v$, and by Corollary~\ref{cor:noise-angular}, proved on $\Mclass_d(\lfloor bm_v\rfloor)$, this is optimal up to the constant in the exponent.
Theorem~\ref{thm:noise} is the case $v=1$, where $m_v=m_t\le d$ because $\log(1+dt)\le dt$. Take $m=C_1m_v$ and write $y=td/v$. If $y\le1$ then
$\log(1+y)\ge y\log2$, so $d/m\le v/(C_1\log2)$ and the error is at most $Cv/(C_1\log 2)\le v$. If $y\ge1$ the error is at most
\[
 \frac{Cd}{C_1m_v}e^{-cC_1m_vt}=\frac{Cv}{C_1}\cdot\frac{y}{\log(1+y)}(1+y)^{-cC_1}\le\frac{Cv}{C_1\log2}\le v
\]
once $cC_1\ge1$. Since $m_v$ is nonincreasing in $t$, $m_v\ge\log(1+1/c_*)$, so $m=C_1m_v$ exceeds the threshold of Theorem~\ref{thm:estimator} once $C_1$ is
large. The sample size is bounded as in the case $t=0$.

For $m\ge d$ the upper bounds of Theorem~\ref{thm:accuracy} for the score and TV are those of Theorem~\ref{thm:explicit-T}: with degree
$M=\lceil Cm\rceil\ge d$ the number of samples there is $\binom{d+M}{M}\operatorname{poly}(d,m)$. Its logarithm is at most
$d\log(e(1+M/d))+C\log(dm)\le C'd\log(1+m/d)$, because $m/d\ge1$ and $\log m\le d\log2+d\log(1+m/d)$ for large $d$.
\end{proof}

\subsection{Matched accuracy}\label{app:matched}
This subsection proves Corollary~\ref{cor:matched} in the following more general form. Let $b,c_4,C_4,m_0$ be the constants of
Theorem~\ref{thm:accuracy} ($c_4,C_4$ are its $c,C$), where $b,c_4$ are absolute and $C_4,m_0$ depend only on $K$; we may take $m_0\ge1$.

\begin{proposition}\label{prop:matched-full}
Fix $K\ge2$. For all large $d$, all $0<\delta\le1/m_0$ and every class $\mathcal C$ with
$\Mclass_d(\lfloor b\sqrt d/\delta\rfloor)\subseteq\mathcal C\subseteq\Tclass_d(K)$, put $u=\delta\sqrt d$ and
$\rho=\log N_{\rm sc}(\mathcal C,\delta)/\log N_{\TV}(\mathcal C,\delta)$. Then $(c_4/C_4)R\le\rho\le(C_4/c_4)R$, where
\[
 R=\frac{u\log(1+\delta^{-2})}{\log(1+u)}\quad(u\ge1),\qquad R=\frac{\log(1+\delta^{-2})}{\log(1+1/u)}\quad(u\le1).
\]
Moreover, for $d\ge d_0$ with $d_0$ absolute:
\begin{enumerate}
\item $R\ge\log d/(2\log2)$ if $u\ge1$, and $R\ge(\log2)\,d^a/\log d$ if $u\ge d^a$ with $0<a\le\frac12$;
\item $R\ge\log(1+d)/\log(1+1/u)$ and $R\ge1$ if $u\le1$, and $R\le2+2/a$ if $u\le d^{-a}$ with $a>0$;
\item at a fixed $\delta\in(0,1]$, $R\asymp\sqrt d/\log d$ with constants depending only on $\delta$;
\item along any sequence $\delta=\delta_d\le1/m_0$, $R\to\infty$ if and only if $\log\max(1,1/u)=o(\log d)$, that is, $\delta\ge d^{-1/2-o(1)}$.
\end{enumerate}
\end{proposition}
The inclusion cannot be weakened to $\Mclass_d(\lfloor bd/\delta^2\rfloor)\subseteq\mathcal C$: on that smaller set returning $\gamma$
already has TV error below $\delta$ (Proposition~\ref{prop:gauss-ref}), so $N_{\TV}=0$. Corollary~\ref{cor:matched} follows with
$\mathcal C\in\{\Pclass_d,\Tclass_d(K)\}$, both of which contain $\Mclass_d(r)$ for every $r$, and with
$c=(c_4/C_4)\min(\log2,1/(2\log2))$ and $C=2C_4/c_4$, which depend only on $K$. Its bound $\rho\ge c$ holds because $R\ge1$ in every case
(parts~1 and~2), and $\max(\log d,d^a/\log d)$ combines the two bounds of part~1 (for $a=0$ the first bound alone).

\begin{proof}
\emph{The ratio.} Put $m_{\rm sc}=d/\delta^2$ and $m_{\TV}=\sqrt d/\delta$, the degrees at which Theorem~\ref{thm:accuracy} has score
tolerance $d/m_{\rm sc}=\delta^2$ and TV tolerance $\sqrt d/m_{\TV}=\delta$. As $\delta\le1/m_0\le1$, we have $m_{\rm sc}\ge d\ge m_0$ for large
$d$, $m_{\TV}\ge m_0\sqrt d$, and $m_{\rm sc}\ge m_{\TV}$. Since $\Mclass_d(r)$ decreases in $r$ and
$\mathcal C$ contains $\Mclass_d(\lfloor bm_{\TV}\rfloor)$, we have
$\Mclass_d(\lfloor bm_{\rm sc}\rfloor)\subseteq\Mclass_d(\lfloor bm_{\TV}\rfloor)\subseteq\mathcal C$, so Theorem~\ref{thm:accuracy} applies to
both tasks on $\mathcal C$: $c_4F_{m_{\rm sc}}\le\log N_{\rm sc}\le C_4F_{m_{\rm sc}}$ and $c_4F_{m_{\TV}}\le\log N_{\TV}\le C_4F_{m_{\TV}}$.
Dividing gives $(c_4/C_4)R\le\rho\le(C_4/c_4)R$ with $R=F_{m_{\rm sc}}/F_{m_{\TV}}$. As $m_{\rm sc}\ge d$, $F_{m_{\rm sc}}=d\log(1+\delta^{-2})$. If
$u\ge1$ then $m_{\TV}\le d$ and $F_{m_{\TV}}=(\sqrt d/\delta)\log(1+u)$; if $u\le1$ then $m_{\TV}\ge d$ and $F_{m_{\TV}}=d\log(1+1/u)$. Since
$d=u\sqrt d/\delta$, the quotient is the stated $R$.

\emph{Part 1.} The map $u\mapsto u/\log(1+u)$ is increasing. If $1\le u\le d^{1/4}$, then $u/\log(1+u)\ge1/\log2$ and
$\delta^{-2}=d/u^2\ge\sqrt d$, so $R\ge\frac12\log d/\log2$. If $u\ge d^a$, then $\log(1+\delta^{-2})\ge\log2$ because $\delta\le1$, and
$u/\log(1+u)\ge d^a/\log(1+d^a)\ge d^a/\log d$ for $d\ge4$, since $\log(1+d^a)\le\log(2\sqrt d)\le\log d$; so $R\ge(\log2)\,d^a/\log d$. With
$a=\frac14$ this is at least $\log d/(2\log2)$ for $d\ge d_0$, which covers $u\ge d^{1/4}$.

\emph{Part 2.} If $u\le1$ then $\delta^{-2}=d/u^2\ge d$, which gives the first lower bound; and with $w=1/u\ge1$,
$\log(1+\delta^{-2})=\log(1+dw^2)\ge\log(1+w^2)\ge\log(1+w)$, so $R\ge1$. For the upper bound put $w=1/u\ge d^a\ge1$. Then
$dw^2\ge1$, so $\log(1+dw^2)\le\log2+\log d+2\log w$, while $\log(1+w)\ge\log w\ge a\log d$. Hence
$R\le2+(\log d+\log2)/(a\log d)\le2+2/a$ for $d\ge2$.

\emph{Part 3.} At fixed $\delta$, $u=\delta\sqrt d\ge1$ for large $d$, $\log(1+\delta^{-2})$ is a positive constant and
$\log(1+u)=\frac12\log d+O_\delta(1)$, so $R\asymp\sqrt d/\log d$.

\emph{Part 4.} If $u\ge1$, part~1 gives $R\ge\log d/(2\log2)\to\infty$, and $\log\max(1,1/u)=0$. If $u\le1$ and $\log(1/u)=o(\log d)$, then
$\log(1+1/u)\le\log2+\log(1/u)=o(\log d)$, and part~2 gives $R\to\infty$. Conversely, if $\log\max(1,1/u)\ge a\log d$ for some fixed $a>0$
along a subsequence, then $u\le d^{-a}$ there and part~2 gives $R\le2+2/a$. Finally $\log\max(1,1/u)=o(\log d)$ says $u\ge d^{-o(1)}$, that is,
$\delta\ge d^{-1/2-o(1)}$.
\end{proof}
The closed form and parts 1 and 2 are checked against exact log-binomials in \texttt{checks/calibration\_checks.py}.

\subsection{Which laws are covered}
\begin{proposition}\label{prop:examples}
\begin{enumerate}
\item If $\alpha I\preceq-\nabla^2\log p\preceq\beta I$ with $\alpha>0$, then $p\in\Tclass_d(\max(\beta,1/\alpha,1))$.
\item Products of laws in $\Tclass_{d_1}(K)$ and $\Tclass_{d_2}(K)$ lie in $\Tclass_{d_1+d_2}(K)$.
\item Let $p\propto e^{-V-W}$ with $\nabla^2V\succeq\alpha I$, $\|\nabla W\|\le\ell$ and $\|\nabla^2(V+W)\|_{\op}\le\beta$. Then
$p\in\Tclass_d(\max(\beta,(\alpha^{-1/2}+\ell/\alpha)^2,1))$. If instead $\sup W-\inf W\le\omega$, the middle term becomes
$e^\omega/\alpha$.
\item If $\nu$ is supported in a ball of radius $R$, then $\nu*\gamma\in\Tclass_d(1+R^2)$.
\item Let $\sigma\in\{-1,1\}^d$ have the Ising law $\propto\exp(\frac12\sigma^\top A\sigma+b\cdot\sigma)$ with
$0\preceq A\preceq(1-\delta)I$, $0<\delta\le 1$, and $b\in\R^d$. For $r>0$ the law of $r\sigma+Z$ is in $\Tclass_d(1+r^2/\delta)$.
\end{enumerate}
\end{proposition}
The example in Section~1 is item~5 with $A=0$ and $b=0$. For linear tilts alone, condition (ii) says that the log-Laplace transform of $p$ is
$K$-smooth. For Ising laws, \citet{ekz} prove a Poincar\'e inequality under the condition $0\preceq A\prec I$ of item~5, uniformly over the
external field.

\begin{proof}[Proof of Proposition~\ref{prop:examples}]

1. A posterior potential has Hessian at least $\alpha I$, so its covariance is at most $\alpha^{-1}I$ by the Poincar\'e inequality.
Condition (i) holds with constant $\beta$.

2. The posterior of a product law is a product, and covariances and Hessians are block diagonal.

3. A posterior has the form $\pi\propto e^{-V'-W}$ with $\nabla^2V'\succeq\alpha I$. Let $\pi_0\propto e^{-V'}$. It satisfies the logarithmic Sobolev and
Talagrand inequalities with constant $\alpha$, so $W_2(\pi,\pi_0)\le\alpha^{-1}(\E_\pi\|\nabla W\|^2)^{1/2}\le\ell/\alpha$. For a unit vector $e$, the standard deviation of $e\cdot X$ is the $L^2$ distance to the constants, so it
changes by at most $W_2(\pi,\pi_0)$ between the two laws. It is at most $\alpha^{-1/2}$ under $\pi_0$. In the second case, $\Var_\pi(e\cdot X)=\inf_c\E_\pi(e\cdot X-c)^2\le e^\omega\inf_c\E_{\pi_0}(e\cdot X-c)^2\le e^\omega/\alpha$.

4. Write $X=U+Z$ with $U\sim\nu$. A tilt of the law of $X$ by $e^{h\cdot x-\lambda\|x\|^2/2}$ is again a mixture: the weight of $u$ becomes proportional to
$\nu(\dd u)\exp(\frac{\|u+h\|^2}{2(1+\lambda)}-\frac{\|u\|^2}2)$, and given $u$ the law is $N(\frac{u+h}{1+\lambda},\frac1{1+\lambda}I)$. So its covariance is
\begin{equation}\label{eq:T-mixcov}
 \frac1{1+\lambda}I+\frac1{(1+\lambda)^2}\Cov(U'),
\end{equation}
where $U'$ has the new weights and lies in the same ball. This is at most $(1+R^2)I$. Also $-\nabla^2\log p(x)=I-\Cov(U\mid X=x)$ lies between
$(1-R^2)I$ and $I$.

5. Here $\|u\|^2=r^2d$ is constant, so the new weights in \eqref{eq:T-mixcov} are an Ising law with the same $A$ and another field, scaled by $r$. The same is true of $U$ given $X=x$. It
suffices to show $\Cov(\sigma)\preceq\delta^{-1}I$ for every field $b$. By continuity we may take $A\succ0$. Writing $\exp(\frac12\sigma^\top A\sigma)=\E e^{g\cdot\sigma}$ with $g\sim N(0,A)$
gives a joint law of $(\sigma,g)$ in which, given $g$, the $\sigma_i$ are independent with means $\tanh(g_i+b_i)$, and $g$ has density proportional to
$e^{-g^\top A^{-1}g/2}\prod_i\cosh(g_i+b_i)$. The negative log Hessian of this density is at least $A^{-1}-I\succeq\frac\delta{1-\delta}I$ (for $\delta=1$, $A=0$ and the $\sigma_i$ are
independent). By the Poincar\'e inequality, for a unit vector $e$,
$\Var(\sum_ie_i\tanh(g_i+b_i))\le\frac{1-\delta}\delta\E\sum_ie_i^2\operatorname{sech}^4(g_i+b_i)\le\frac{1-\delta}\delta$. Adding $\E\Var(e\cdot\sigma\mid g)\le1$
gives $1/\delta$. Condition (i) follows from $-\nabla^2\log p(x)=I-r^2\Cov(\sigma\mid X=x)$, which lies between $(1-r^2/\delta)I$ and $I$.
\end{proof}

\paragraph{Constants.} The constants above grow very fast with $K$: $\Gamma=e^{7L}$ with $L$ cubic in $K$, and the
threshold on $m$ in Theorem~\ref{thm:estimator} is of order $L\Gamma$. We did not optimize them.

%% file: mixtures.tex
\section{Mixtures with components at any distance}\label{app:mixtures}
This appendix proves Theorem~\ref{thm:mixtures} and its version for noisy scores (Proposition~\ref{prop:mix-noise}). Constants $c,C>0$ depend only on $K$ and on the
tolerances, and may change between lines. $H(p,q)=\|\sqrt p-\sqrt q\|_2$, so $\TV\le H$ and $H^2\le\KL$. We write $p=\sum_{i\le k}w_ip_i$ with $p_i\in\Tclass_d(K)$ and
$\mu_i$ for the mean of $p_i$. The estimators know $K$, $k$, the tolerances and, for $W_2$, the radius $R$. They are searches over finite lists and are not computationally efficient.

For $k\ge1$ let $\Tclass_{d,k}(K)$ be the set of all mixtures $\sum_{i\le k}w_ip_i$ with $p_i\in\Tclass_d(K)$, with arbitrary
weights and means.

\begin{theorem}[Mixtures]\label{thm:mixtures}
Fix $K\ge2$, $0<\eps<1$ and $h,\delta>0$. For all large $d$ and all $k\ge1$, the sample sizes for $\Tclass_{d,k}(K)$ satisfy
\begin{align*}
 \log N_{\TV}&=\Theta(d^{1/2}\log d+\log k),\\
 \log N_{\rm sc}&=\Theta(d+\log k).
\end{align*}
For $2\le k\le2^d$ and $R\ge\sqrt d$, on the laws in $\Tclass_{d,k}(K)$ whose component means lie in some ball of radius $R$,
\[
 \log N_W=\Theta(d^{1/3}\log d+\log k+\log R).
\]
The constants depend only on $K,\eps,h,\delta$. For $k\ge2$ and no bound on the means, no finite sample size suffices for $W_2$.
\end{theorem}
So the number and position of the clusters cost little: with up to $d^{O(\sqrt d)}$ clusters at any distance, the law still costs
$d^{\Theta(\sqrt d)}$ samples in TV and its score $e^{\Theta(d)}$. The hard part is the unknown shape of each component. If the components
are Gaussians with covariance between $\frac12I$ and $2I$, the same proof needs only $k\log(2k)\,d^{O(1)}$ samples for the score
(Section~\ref{app:mix-remarks}). $W_2$ also pays for distance: moving a fraction $\eta$ of the mass over a distance $R$ costs $\eta R^2$ in
$W_2^2$, so the weights must be known to accuracy $h^2/R^2$, which takes order $R^4/h^4$ samples even for two known clusters. The TV upper
bound is essentially known, since the argument of \citet{abm} reduces learning a mixture to learning one component. For mixtures of $k$
Gaussians, \citet{abhlmp} show that $\widetilde\Theta(kd^2/\eps^2)$ samples are necessary and sufficient in TV, through compression schemes that
pass from a class to its mixtures; here the cost $d^{\Theta(\sqrt d)}$ comes from the components, not from mixing. We are not aware of an
earlier version of the other two rates.

Several modes are known to make score-based methods harder. The statistical efficiency of score matching is tied to isoperimetry \citep{koehler}, and
the log-Sobolev constant of a mixture is controlled when its components are close in $\chi^2$ \citep{ccnw,schlichting}, while even for
two such components it can blow up as one weight tends to $0$ \citep{schlichting}. \citet{kv} and \citet{klv} show that Langevin dynamics
run on an estimated score and started from the data samples mixtures of strongly log-concave laws, and more generally of laws with Poincar\'e
or log-Sobolev inequalities, with a number of samples linear in $k$ in the second paper; they take the accuracy of the score as given.
Theorem~\ref{thm:mixtures} says what that accuracy costs when the components lie in $\Tclass_d(K)$: its estimators are searches, and the
proof uses no functional inequality for the mixture itself, so the bound holds for all weights and all distances.

\subsection{Tools}
\begin{lemma}[Tails]\label{lem:mix-tails}
Let $q\in\Tclass_d(K)$ have mean $\mu$, and let $X\sim q$. Then $\Pr\{\|X-\mu\|^2\le2Kd\}\ge\frac12$, and with $\mathsf b=5K^{3/2}\sqrt d$,
\[
 \E\bigl(\|X-\mu\|-\sqrt{8Kd}\bigr)_+^2\le Ce^{-d},\qquad \E\bigl(\|\nabla\log q(X)\|-\mathsf b\bigr)_+^2\le Ce^{-d}.
\]
\end{lemma}
\begin{proof}
By Lemma~\ref{lem:T-hess}(1), $\E\|X-\mu\|^2\le Kd$, which gives the first claim, and $\Pr\{\|X-\mu\|^2\ge u\}\le e^{d/2-u/(4K)}$. Integrating this tail,
$\E\|X-\mu\|^2\mathbf 1\{\|X-\mu\|^2\ge8Kd\}\le(8Kd+4K)e^{-3d/2}\le Ce^{-d}$. Let $s=\nabla\log q$. It is $K$-Lipschitz and $\E\|s(X)\|^2=-\E\Delta\log q(X)\le Kd$. Hence
$\|s(\mu)\|\le\E\|s(X)\|+K\E\|X-\mu\|\le2K^{3/2}\sqrt d$ and $\|s(x)\|\le2K^{3/2}\sqrt d+K\|x-\mu\|$. Since $2K^{3/2}+K\sqrt{8K}\le5K^{3/2}$, we get
$(\|s(X)\|-\mathsf b)_+\le K(\|X-\mu\|-\sqrt{8Kd})_+$.
\end{proof}

\begin{lemma}[Gluing]\label{lem:mix-glue}
Let $P=\sum_{i\le k}w_iP_i$, where the $P_i$ are positive $C^1$ densities with $\E_{P_i}\|\nabla\log P_i\|^2<\infty$. Let $Q_i$ be positive densities, let $v_i\ge0$ be not all zero, and let $b_i$ be
vector fields with $\|b_i\|\le\mathsf b$. Put
\[
 F=\sum_i\beta_ib_i,\qquad\beta_i=\frac{v_iQ_i}{\sum_jv_jQ_j}.
\]
Then
\[
 \E_P\|F-\nabla\log P\|^2\le2\sum_iw_i\E_{P_i}\|b_i-\nabla\log P_i\|^2+64\,\mathsf b^2\Bigl(\sum_iw_iH^2(P_i,Q_i)+\sum_i|w_i-v_i|\Bigr).
\]
\end{lemma}
\begin{proof}
Let $\alpha_i=w_iP_i/P$, the posterior weight of component $i$. Then $\nabla\log P=\sum_i\alpha_i\nabla\log P_i$ and
\[
 F-\nabla\log P=\sum_i\alpha_i(b_i-\nabla\log P_i)+\sum_i(\beta_i-\alpha_i)b_i .
\]
By convexity the first sum has squared norm at most $\sum_i\alpha_i\|b_i-\nabla\log P_i\|^2$, whose $P$-integral is $\sum_iw_i\E_{P_i}\|b_i-\nabla\log P_i\|^2$. The second
has norm at most $\mathsf b\sum_i|\alpha_i-\beta_i|$, and by Cauchy--Schwarz
\[
 \Bigl(\sum_i|\alpha_i-\beta_i|\Bigr)^2\le\sum_i\bigl(\sqrt{\alpha_i}+\sqrt{\beta_i}\bigr)^2\sum_i\bigl(\sqrt{\alpha_i}-\sqrt{\beta_i}\bigr)^2
 \le4\sum_i\bigl(\sqrt{\alpha_i}-\sqrt{\beta_i}\bigr)^2 .
\]
Fix a point $x$ and consider the vectors $g=(\sqrt{w_iP_i})_i$ and $g'=(\sqrt{v_iQ_i})_i$. Here $\|g\|=\sqrt P$ and
\[
 \sqrt P\,\Bigl\|\frac g{\|g\|}-\frac{g'}{\|g'\|}\Bigr\|\le\|g-g'\|+\bigl|\|g'\|-\|g\|\bigr|\le2\|g-g'\| .
\]
So $P\sum_i(\sqrt{\alpha_i}-\sqrt{\beta_i})^2\le4\sum_i(\sqrt{w_iP_i}-\sqrt{v_iQ_i})^2$. Integrate over $x$ and use
\[
 \int\bigl(\sqrt{w_iP_i}-\sqrt{v_iQ_i}\bigr)^2\le2w_iH^2(P_i,Q_i)+2(\sqrt{w_i}-\sqrt{v_i})^2\le2w_iH^2(P_i,Q_i)+2|w_i-v_i| .
\]
The second sum thus contributes at most $2\mathsf b^2\cdot4\cdot4\cdot2=64\mathsf b^2$ times the last bracket of the claim.
\end{proof}
The bound does not see where the components are, how many there are, or how small the weights are.

\begin{lemma}[A finite net]\label{lem:mix-net}
There is $C_0$ such that for every $m\ge C_0$ there is a finite set $\mathcal N_m\subset\Tclass_d(K)$ with
$\log\log(3|\mathcal N_m|)\le C\,m\log(2+d/m)$ and the following property. Every $p\in\Tclass_d(K)$ with mean of norm at most $\sqrt{20Kd}$ has some $q\in\mathcal N_m$ with
\begin{equation}\label{eq:mix-net}
 \E_p\|\nabla\log p-\nabla\log q\|^2\le\frac{Cd}m,\qquad\KL(p\|q)\le\frac{Cd}{m^2},\qquad W_2^2(p,q)\le\frac{Cd}{m^3}.
\end{equation}
\end{lemma}
\begin{proof}
Use the notation $x,T,A,\rho$ introduced before Lemma~\ref{lem:T-chi}. Let $\mathcal N_m$ be a maximal set of laws in $\Tclass_d(K)$ with means of norm at most $\sqrt{20Kd}$ and pairwise
$\rho$-distances larger than $(Ax)^{-m/2}$. By maximality every $p$ as in the claim has some $q\in\mathcal N_m$ with $\rho(p,q)\le(Ax)^{-m/2}$, and
Proposition~\ref{prop:T-stable} gives \eqref{eq:mix-net}. For the size, the weighted moment vectors lie in a Euclidean space of dimension $n=\binom{d+\lfloor m\rfloor}d$. Their squared norms are
at most $\sum_k\E\|X\|^{2k}/(T^kk!)=\E e^{\|X\|^2/T}\le e^m$, as in the proof of Theorem~\ref{thm:estimator}. Comparing volumes of disjoint balls,
$|\mathcal N_m|\le(3e^{m/2}(Ax)^{m/2})^n$. So $\mathcal N_m$ is finite, $\log(3|\mathcal N_m|)\le Cn\,m\log(2+d/m)$, and $\log n\le Cm\log(2+d/m)$.
\end{proof}

\paragraph{The list.} Let $m\ge C_0$ and let $\ell\ge1$ be an integer. Draw $\ell$ pilot samples and round each to a nearest point of the lattice $2\mathbb Z^d$, which is at distance at most
$\sqrt d$. Call the results pilot points. Let $\mathcal L$ be the set of all families $(v_i,Q_i)_{i\le k}$ in which $Q_i$ is the translate of a member of $\mathcal N_m$ by a pilot point, $v_i\in\{0,\frac1\ell,\frac2\ell,\ldots,1\}$,
and $0<\sum_iv_i\le1$. Then $|\mathcal L|\le(\ell(\ell+1)|\mathcal N_m|)^k$, so
\begin{equation}\label{eq:mix-size}
 \log\log(3|\mathcal L|)\le C\bigl(m\log(2+d/m)+\log k+\log\log(3\ell)\bigr).
\end{equation}

\begin{lemma}[A good member]\label{lem:mix-list}
There are numbers $v_i$, $i\le k$, depending on the pilot samples, such that $\omega=\sum_i|w_i-v_i|$ satisfies $\E\omega\le2k/\ell$, and either all $v_i$ vanish and $\omega=1$, or
some $(v_i,Q_i)_i\in\mathcal L$ has the property that \eqref{eq:mix-net} holds for the pair $(p_i,Q_i)$ whenever $v_i>0$.
\end{lemma}
\begin{proof}
Call $i$ covered if some pilot sample lies within $\sqrt{2Kd}$ of $\mu_i$. Then a pilot point $z$ lies within $(\sqrt{2K}+1)\sqrt d\le\sqrt{20Kd}$ of $\mu_i$, and Lemma~\ref{lem:mix-net}, applied to
$p_i(\cdot+z)$, provides $Q_i$. Put $v_i=\lfloor\ell w_i\rfloor/\ell$ if $i$ is covered and $v_i=0$ otherwise. The rounding contributes at most $k/\ell$ to $\omega$. By
Lemma~\ref{lem:mix-tails} a sample comes from $p_i$ and lies within $\sqrt{2Kd}$ of $\mu_i$ with probability at least $w_i/2$. So the expected weight of the components that are not covered is at most
$\sum_iw_i(1-w_i/2)^\ell\le\sum_iw_ie^{-\ell w_i/2}\le2k/(e\ell)\le k/\ell$.
\end{proof}
Components of tiny weight are simply lost, at a cost equal to their total weight. Nothing is clustered, and no component is identified.

\paragraph{Measurability.} All families that can occur in $\mathcal L$, over all values of the data, form a countable set. We fix an enumeration of it in advance, together with every test used below for a family or a pair of families. Each estimator
returns the first minimizer in this enumeration, so it is measurable in the data.

\paragraph{The case $\omega=1$.} If all $v_i$ vanish, the bounds $\TV\le1$, $\|x-y\|\le2\varrho$ on a ball of radius $\varrho$, and
$\E_p\|F-\nabla\log p\|^2\le2\mathsf b^2+2Kd\le64\mathsf b^2$ for $\|F\|\le\mathsf b$ show that every member of the list satisfies the error bounds \eqref{eq:mix-tv}, \eqref{eq:mix-w} and \eqref{eq:mix-fstar} below. So we need not mention this case again.

\subsection{Upper bounds}
\begin{proof}[Total variation]
Let $m=C_1\sqrt d$ and $\ell=\lceil C_1k\rceil$. For a family in $\mathcal L$ consider the law $U=\sum_iv_iQ_i/\sum_iv_i$. For the good member, with $v_i'=v_i/\sum_jv_j$,
we have $\sum_i|w_i-v'_i|\le\omega+(1-\sum_iv_i)\le2\omega$. Hence
\begin{equation}\label{eq:mix-tv}
 \TV(p,U)\le\sum_{v_i>0}w_i\TV(p_i,Q_i)+\tfrac12\sum_i|w_i-v'_i|\le C\sqrt d/m+\omega .
\end{equation}
Its expectation is at most $\eps/6$ if $C_1$ is large. Let $\mathcal A$ be the collection of the sets $\{U>V\}$ for $U,V$ from the list, and let $\widehat p$ be the empirical measure of $n$ fresh samples. Return the law
$\widehat U$ from the list with the smallest $\Delta(U)=\max_{S\in\mathcal A}|U(S)-\widehat p(S)|$. If $U_*$ is the good member and $\xi=\max_{\mathcal A}|\widehat p(S)-p(S)|$, then
$\TV(\widehat U,U_*)\le\Delta(\widehat U)+\Delta(U_*)\le2\Delta(U_*)\le2\TV(p,U_*)+2\xi$, so $\TV(\widehat U,p)\le3\TV(p,U_*)+2\xi$. By Hoeffding's inequality $\E\xi\le C\sqrt{\log(3|\mathcal L|)/n}$. With
$n=\lceil C\log(3|\mathcal L|)\rceil$ the expected error is at most $\eps$, and \eqref{eq:mix-size} gives $\log(\ell+n)\le C(\sqrt d\log d+\log k)$.
\end{proof}
This selection rule is standard, and the bound is essentially known: it also follows from the reduction of \citet{abm} (the argument behind their Theorem~5 and Corollary~6, with every component learned at one fixed accuracy) and Theorem~\ref{thm:constant}. The output is itself in $\Tclass_{d,k}(K)$.

\begin{proof}[Score]
Let $m=C_1d$, $\ell=\lceil C_1kd\rceil$ and $\tau=d^{-4}$. Let $\operatorname{clip}$ be the projection of $\R^d$ onto the ball of radius $\mathsf b$ around $0$, a $1$-Lipschitz map. To a family $(v_i,Q_i)_i$ in $\mathcal L$ assign the field
\[
 F=\sum_i\beta_i\operatorname{clip}(\nabla\log Q_i),\qquad\beta_i=\frac{v_iQ_i}{\sum_jv_jQ_j}.
\]
Let $p_\tau$ be the law of $Y=X+\sqrt\tau Z$, let $p_{i,\tau}$ be the corresponding laws for $p_i$, and let $\mathcal R(F)=\E\|F(Y)-\nabla\log p_\tau(Y)\|^2$.

\emph{Short noise.} Since $\log p_i(y+z)\ge\log p_i(y)+\nabla\log p_i(y)\cdot z-\frac K2\|z\|^2$, Jensen's inequality gives $p_{i,\tau}(y)=\E p_i(y+\sqrt\tau Z)\ge p_i(y)e^{-K\tau d/2}$. Hence
\begin{equation}\label{eq:mix-short}
 H^2(p_i,p_{i,\tau})\le\KL(p_i\|p_{i,\tau})\le\tfrac12K\tau d,\qquad\TV(p,p_\tau)\le\sum_iw_i\TV(p_i,p_{i,\tau})\le\tfrac12\sqrt{K\tau d}.
\end{equation}

\emph{The good field.} Let $F_*$ belong to the good member. We claim
\begin{equation}\label{eq:mix-fstar}
 \E_p\|F_*-\nabla\log p\|^2+\mathcal R(F_*)\le C\bigl(d/m+d^2/m^2+d\,\omega+d^2\tau+e^{-d}\bigr).
\end{equation}
Apply Lemma~\ref{lem:mix-glue} with $P_i=p_i$. If $v_i>0$ let $b_i=\operatorname{clip}(\nabla\log Q_i)$. If $v_i=0$ the choice of $Q_i$ and $b_i$ does not affect $F_*$, and we take $Q_i=p_i$ and
$b_i=\operatorname{clip}(\nabla\log p_i)$. Since $\operatorname{clip}$ is $1$-Lipschitz, \eqref{eq:mix-net} and Lemma~\ref{lem:mix-tails} give in both cases
\[
 \E_{p_i}\|b_i-\nabla\log p_i\|^2\le2\E_{p_i}\|\nabla\log Q_i-\nabla\log p_i\|^2+2\E_{p_i}\bigl(\|\nabla\log p_i\|-\mathsf b\bigr)_+^2\le Cd/m+Ce^{-d},
\]
and $H^2(p_i,Q_i)\le Cd/m^2$. This bounds the first term of \eqref{eq:mix-fstar}. For $\mathcal R(F_*)$ apply the lemma with $P_i=p_{i,\tau}$ and the same $Q_i,b_i$. Here $\nabla\log p_{i,\tau}(Y)=\E[\nabla\log p_i(X)\mid Y]$ for $X\sim p_i$, and $b_i$ is $K$-Lipschitz, so
\[
 \E_{p_{i,\tau}}\|b_i-\nabla\log p_{i,\tau}\|^2\le\E\|b_i(X+\sqrt\tau Z)-\nabla\log p_i(X)\|^2\le2K^2\tau d+2\E_{p_i}\|b_i-\nabla\log p_i\|^2 .
\]
By \eqref{eq:mix-short}, $H^2(p_{i,\tau},Q_i)\le2H^2(p_i,Q_i)+K\tau d$. This proves \eqref{eq:mix-fstar}.

\emph{Selection.} By \eqref{eq:tweedie}, $\zeta_F=\|F(Y)\|^2+\frac2{\sqrt\tau}F(Y)\cdot Z$ has mean $\mathcal R(F)-\E\|\nabla\log p_\tau(Y)\|^2$. We can simulate it from a sample of $p$. As $|\zeta_F|\le\mathsf b^2+2\mathsf b\|Z\|/\sqrt\tau$, it is
subgaussian with constant at most $Cd/\sqrt\tau$. Let $\widehat F$ minimize the empirical mean of $\zeta_F$ over the list on $n$ fresh samples, and let $\xi$ be the largest deviation of an empirical mean from its expectation. Then $\mathcal R(\widehat F)\le \mathcal R(F_*)+2\xi$, and
$\E\xi\le C\frac d{\sqrt\tau}\sqrt{\log(3|\mathcal L|)/n}\le1/C_1$ for $n=\lceil C\,C_1^2d^6\log(3|\mathcal L|)\rceil$.

\emph{Back to $p$.} All fields are bounded by $\mathsf b$, so \eqref{eq:mix-short} gives
\[
 \E_p\|\widehat F-F_*\|^2\le\E_{p_\tau}\|\widehat F-F_*\|^2+4\mathsf b^2\TV(p,p_\tau)\le4\mathcal R(F_*)+4\xi+Cd\sqrt{\tau d}.
\]
Therefore $\E_p\|\widehat F-\nabla\log p\|^2\le2\E_p\|F_*-\nabla\log p\|^2+8\mathcal R(F_*)+8\xi+Cd^{-1/2}$. By \eqref{eq:mix-fstar} and $\E\omega\le2/(C_1d)$ its expectation is at most $C/C_1+Cd^{-1/2}$, with $C$ independent of $C_1$. This is at most $\delta^2$
once $C_1$ and then $d$ are large. By \eqref{eq:mix-size}, $\log(\ell+n)\le C(d+\log k)$.
\end{proof}
The output $\widehat F$ is a bounded field. In general it is not the score of a law.

\begin{proof}[Wasserstein distance]
We first construct the tests. Let $\mathsf S$ be a closed ball of radius $\varrho$. \emph{For any two laws $U,V$ on $\mathsf S$ there is a function $f_{UV}$ on $\mathsf S$ with $|f_{UV}|\le6\varrho^2$ such that every law $P$ on $\mathsf S$ satisfies}
\begin{equation}\label{eq:mix-test}
 \tfrac12W_2^2(U,V)-2W_2^2(P,U)\le\E_Pf_{UV}\le-\tfrac12W_2^2(U,V)+2W_2^2(P,V).
\end{equation}
By Kantorovich duality \citep{agsbook} there are functions $\varphi,\psi$ on $\mathsf S$ with $\varphi(u)+\psi(v)\le\|u-v\|^2$, each the $\|\cdot\|^2$-transform of the other, and
$\int\varphi\dd U+\int\psi\dd V=W_2^2(U,V)\le4\varrho^2$. Adding a constant to $\varphi$ and subtracting it from $\psi$ we may assume that both integrals equal $\frac12W_2^2(U,V)$. As transforms, $\varphi$ and $\psi$ vary by at most $4\varrho^2$ on $\mathsf S$,
so their values lie in $[-4\varrho^2,6\varrho^2]$. Put
\[
 f_{UV}(x)=\sup_{u\in\mathsf S}\{\varphi(u)-2\|x-u\|^2\},\qquad g(x)=\sup_{v\in\mathsf S}\{\psi(v)-2\|x-v\|^2\}.
\]
Then $\varphi\le f_{UV}\le\sup\varphi$, which gives the bound on $f_{UV}$. Since $\|u-v\|^2\le2\|x-u\|^2+2\|x-v\|^2$, we have $f_{UV}+g\le0$. Integrating $f_{UV}(x)\ge\varphi(u)-2\|x-u\|^2$ over an optimal coupling of $P$ and $U$ gives the left inequality of
\eqref{eq:mix-test}. In the same way $\E_Pg\ge\frac12W_2^2(U,V)-2W_2^2(P,V)$, and $f_{UV}\le-g$ gives the right one.

\emph{The estimator.} Let $m=C_1d^{1/3}$, $\varrho=2R+\sqrt d+2\sqrt{8Kd}$ and $\ell=\lceil C_1k\varrho^2\rceil$. Round one further sample to a nearest point $a$ of $2\mathbb Z^d$, and let $\pi$ be the projection onto the ball $\mathsf S$ of radius $\varrho$ around $a$. Let $P=\pi_\#p$. If
$X\sim p$ comes from component $i$ and the sample behind $a$ from component $j$, then $\|X-a\|$ is at most $2R+\sqrt d$ plus the distances of the two samples to $\mu_i$ and $\mu_j$. So Lemma~\ref{lem:mix-tails} gives
$\E W_2^2(p,P)\le\E(\|X-a\|-\varrho)_+^2\le Ce^{-d}$.

To a family in $\mathcal L$ assign $U=\pi_\#(\sum_iv_i'Q_i)$ with $v'_i=v_i/\sum_jv_j$. For the good member couple mass $\min(w_i,v_i')$ of $p_i$ and $Q_i$ optimally, for each $i$, and the remaining mass $\frac12\sum_i|w_i-v'_i|\le\omega$ arbitrarily. Since $\pi$ is $1$-Lipschitz with values in $\mathsf S$,
\begin{equation}\label{eq:mix-w}
 r_0^2:=W_2^2(P,U_*)\le Cd/m^3+4\varrho^2\omega,\qquad\E r_0^2\le C/C_1 .
\end{equation}

Let $\widehat\E$ be the empirical mean over $n$ fresh samples projected by $\pi$, and let $\xi$ be the largest value of $|\widehat\E f_{UV}-\E_Pf_{UV}|$ over pairs from the list. Say that $V$ beats $U$ if $\widehat\E f_{UV}\le0$. Let $\widehat U$ minimize
$\sigma(U)=\max\{W_2^2(U,V):V\text{ beats }U\}$, with $\sigma(U)=0$ if nothing beats $U$. If $V$ beats $U_*$ then the left side of \eqref{eq:mix-test} with $U=U_*$ is at most $\xi$, so $W_2^2(U_*,V)\le4r_0^2+2\xi$. Hence $\sigma(\widehat U)\le\sigma(U_*)\le4r_0^2+2\xi$. Now compare $\widehat U$ with
$U_*$. If $U_*$ beats $\widehat U$, then $W_2^2(\widehat U,U_*)\le\sigma(\widehat U)$. If not, $\E_Pf_{\widehat UU_*}>-\xi$, and the right side of \eqref{eq:mix-test} gives $W_2^2(\widehat U,U_*)\le4r_0^2+2\xi$. In both cases
\[
 W_2^2(\widehat U,P)\le2r_0^2+2(4r_0^2+2\xi)=10r_0^2+4\xi .
\]
By Hoeffding's inequality $\E\xi\le C\varrho^2\sqrt{\log(3|\mathcal L|)/n}\le1/C_1$ for $n=\lceil CC_1^2\varrho^4\log(3|\mathcal L|)\rceil$. So $\E W_2^2(\widehat U,p)\le2\E W_2^2(\widehat U,P)+2\E W_2^2(P,p)\le C/C_1+Ce^{-d}\le h^2$ for large $C_1$ and $d$. As
$\varrho\le CR$, \eqref{eq:mix-size} gives $\log(1+\ell+n)\le C(d^{1/3}\log d+\log k+\log R)$. This holds for every $k\ge1$.
\end{proof}
The output is a mixture of at most $k$ members of $\Tclass_d(K)$, projected onto a ball.

\subsection{Lower bounds}
For $k=1$ and fixed tolerances, the bounds are those of Theorem~\ref{thm:constant}, and $\Tclass_d(K)\subseteq\Tclass_{d,k}(K)$. So it remains to prove the terms $\log k$ and $\log R$. Recall $\Pclass_d\subseteq\Tclass_d(K)$.

\begin{lemma}[Hidden choices]\label{lem:mix-choices}
Let $G_1,\ldots,G_M\in\Pclass_d$ and let $S_1,\ldots,S_M$ be Borel sets with $G_i(S_i)\ge1-\zeta$ whose neighbourhoods $S_i^+$ of some radius $\varrho\ge0$ are pairwise disjoint. Let $b,r\ge1$ be integers with $r\le k$ and $rb\le M$. With $n$ samples every estimator has, for some mixture
of $r$ of the laws $G_i$,
\[
 \E\TV(\widehat P,p)\ge1-\tfrac nr-\tfrac1b-\zeta,\qquad\E W_2^2(\widehat P,p)\ge\varrho^2\bigl(1-\tfrac nr-\tfrac1b-\zeta\bigr).
\]
\end{lemma}
\begin{proof}
Arrange $rb$ of the laws in $r$ blocks of $b$. Choose one law in each block, uniformly and independently, and let $p$ be the uniform mixture of the $r$ chosen laws. Tell the estimator the block of every sample. At least $r-n$ blocks contain no sample. Let $E$ be the union of the
sets $S_i$, and $E^+$ the union of the sets $S_i^+$, over the laws chosen in these blocks. Then $p(E)\ge1-\frac nr-\zeta$. Given the data, the choices in the blocks without samples are still uniform and independent of $\widehat P$. By disjointness $\E\widehat P(E^+)\le\frac1b$. This gives the first bound, as
$\TV\ge p(E)-\widehat P(E)$. In any coupling of $p$ and $\widehat P$, mass at least $p(E)-\widehat P(E^+)$ starts in $E$, ends outside $E^+$ and moves by at least $\varrho$. Average over the choices.
\end{proof}

\begin{proof}[The term $\log k$ in TV]
Let $b=\lceil4/(1-\eps)\rceil$ and take unit-covariance Gaussians centered at $kb$ points with pairwise distances so large that the balls around them of mass $1-\zeta$ are disjoint, with $\zeta=\frac{1-\eps}4$. Use the lemma with $r=k$ and radius $0$. If $n\le\frac{1-\eps}8k$ the risk is at least
$1-\frac58(1-\eps)>\eps$. So $N_{\TV}\ge\frac{1-\eps}8k$.
\end{proof}

\begin{proof}[The term $\log k$ in $W_2$]
Let $M=\lfloor e^{d/64}\rfloor$. By Hoeffding's inequality two independent uniform points of $\{-1,1\}^d$ differ in fewer than $d/4$ coordinates with probability at most $e^{-d/8}$, so there are $u_1,\ldots,u_M\in\{-1,1\}^d$ that pairwise differ in at least $d/4$ coordinates. Then $\|u_i-u_j\|\ge\sqrt d$ and
$\|u_i\|=\sqrt d\le R$. Let $G_i=N(u_i,I)$, let $e_{ij}$ be the unit vector in the direction of $u_i-u_j$, and
\[
 S_i=\bigl\{x:\ e_{ij}\cdot\bigl(x-\tfrac12(u_i+u_j)\bigr)>\tfrac14\sqrt d\ \text{ for all }j\ne i\bigr\}.
\]
Under $G_i$ the left side is a unit-variance Gaussian with mean at least $\frac12\sqrt d$, so $G_i(S_i)\ge1-Me^{-d/32}\ge1-e^{-d/64}$. With $\varrho=\frac18\sqrt d$ the neighbourhoods are disjoint, because $e_{ij}=-e_{ji}$. Use the lemma with $b=4$ and $r=\min(k,\lfloor M/4\rfloor)$. If $n\le r/2$, the risk is at least
$\frac d{64}(\frac14-e^{-d/64})>h^2$ for large $d$. So $N_W\ge r/2$, and $\log r\ge c\log k-C$ for $k\le2^d$. The constant $C$ is absorbed by the term $d^{1/3}\log d$.
\end{proof}

\begin{proof}[The term $\log R$ in $W_2$]
Let $R\ge8h$, $\eta=16h^2/R^2\le\frac14$ and, for a unit vector $e$,
\[
 p_\pm=(\tfrac12\pm\eta)N(Re,I)+(\tfrac12\mp\eta)N(-Re,I).
\]
The mass that $p_+$ gives to $\{e\cdot x\ge R/2\}$ exceeds the mass that $p_-$ gives to $\{e\cdot x>-R/2\}$ by at least $2\eta-2e^{-R^2/8}$. This is at least $\eta$ for $R\ge C_h$, and that much mass must move by at least $R$. So $W_2^2(p_+,p_-)\ge\eta R^2=16h^2$. The entropy
$\KL(p_+\|p_-)$ is at most that of the two weight vectors, $2\eta\log\frac{1+2\eta}{1-2\eta}\le16\eta^2$. If $n\le1/(32\eta^2)$, Pinsker's inequality gives $\TV(p_+^{\otimes n},p_-^{\otimes n})\le\frac12$. Since $W_2^2(\widehat P,p_+)+W_2^2(\widehat P,p_-)\ge\frac12W_2^2(p_+,p_-)\ge8h^2$ for every output,
the two risks add up to at least $4h^2$, and one of them exceeds $h^2$. Hence $N_W\ge R^4/(2^{13}h^4)$ for $R\ge C_h$, and $R\ge\sqrt d\ge C_h$ for large $d$. Letting $R\to\infty$ shows that no finite sample size suffices when the means are unrestricted.
\end{proof}

\begin{proof}[The term $\log k$ for the score]
If the possible components were known, a test point would reveal its component and hence its score. So the components must stay partly unknown after the test point is seen. Let $z_1,\ldots,z_k\in\R^d$ have pairwise distances at least $\Lambda$. Draw independent uniform
$\theta_1,\ldots,\theta_k\in\{-1,1\}^d$ and let $p=\frac1k\sum_jN(z_j+\theta_j,I)$. Let $X\sim p$ be the test point, $J$ its component and $V=z_J+\theta_J-X$ the score of that component at $X$. Given $(\theta_j)_j$, $\nabla\log p(X)=\E[V\mid X]$.

\emph{The mixture score is almost $V$.} If $\|V\|\le\Lambda/4$ and $\Lambda>8\sqrt d$, then $z_J+\theta_J$ is the only center within $\Lambda/4$ of $X$. So some function $g$ of $X$ (and of the $\theta_j$) with $\|g\|\le\Lambda/4$ equals $V$ on this event. As $\E[V\mid X]$ is the best prediction of $V$,
\[
 \E\|V-\nabla\log p(X)\|^2\le\E\|V-g(X)\|^2\le4\E\|V\|^2\mathbf 1\{\|V\|>\Lambda/4\},
\]
which tends to $0$ as $\Lambda\to\infty$, since $V$ is a standard Gaussian vector.

\emph{$V$ is not known.} Tell the estimator the component of every sample and of $X$. With probability at least $1-n/k$ no sample has component $J$. Then the coordinates of $\theta_J$ are independent given all this information, and each is a uniform sign observed once in unit Gaussian noise. The posterior variance of such a sign
has mean $v_0=\E[1-\tanh^2(1+Z_1)]>0$, where $Z_1\sim N(0,1)$. So every estimator has $\E\|\widehat s(X)-V\|^2\ge(1-\frac nk)v_0d$. This bound holds in particular for every estimator that sees only $X$ and the samples. For such an estimator, given $(\theta_j)_j$ and the samples, $V-\nabla\log p(X)$ has mean zero conditionally on $X$, and therefore
\[
 \E\|\widehat s(X)-\nabla\log p(X)\|^2=\E\|\widehat s(X)-V\|^2-\E\|V-\nabla\log p(X)\|^2 .
\]
For $n\le k/2$ and large $\Lambda$ the right side is at least $\frac13v_0d$, which exceeds $\delta^2$ for large $d$. Hence $N_{\rm sc}\ge k/2$.
\end{proof}
This completes the proof of Theorem~\ref{thm:mixtures}.\qed

\paragraph{Restricted means.} For $2\le k\le2^d$ and $R\ge\sqrt d$ all three rates hold on the same class, the laws in $\Tclass_{d,k}(K)$ with component means in a ball of radius $R$. The upper bounds are inherited. For TV the term $\log k$ follows from the Gaussians $N(u_i,I)$ above, with $b=\lceil4/(1-\eps)\rceil$
in Lemma~\ref{lem:mix-choices}, and for the score $\log k\le d$. We make no claim about larger $k$ with restricted means.

\subsection{Two remarks}\label{app:mix-remarks}
\paragraph{Gaussian components.} Suppose the components are Gaussians $N(u_i,\Sigma_i)$ with $\frac12I\preceq\Sigma_i\preceq2I$. For two such laws $p=N(u,\Sigma)$ and $q=N(u',\Sigma')$,
\[
 \KL(p\|q)\le\E_p\|\nabla\log p-\nabla\log q\|^2\le32\|\Sigma-\Sigma'\|_F^2+4\|u-u'\|^2,
\]
where the first step is the logarithmic Sobolev inequality for $q$. So there is a net with $\log|\mathcal N|\le Cd^2\log(2+d)$ for which the left side of the first two bounds in \eqref{eq:mix-net} is at most $1/(C_1d)$. The proof for the score uses nothing else about the net. It shows that
$k\log(2k)\,d^{C}$ samples suffice for the score at constant error, for all weights and all means. With weights bounded below and means in a ball, \citet{gkl} learn mixtures of identity-covariance Gaussians in TV, and \citet{chewiddpm} give a PAC density estimator for them, both with quasi-polynomial sample size and running time.
With a continuum of components the cost can be exponential: for the Gaussian smoothing of an unknown law supported in a cube,
\citet{ggpw} show that estimating the differential entropy takes a number of samples exponential in $d$, even from samples of the
unsmoothed law.

\paragraph{Every noise level.} Theorem~\ref{thm:noise} extends in the same way.
\begin{proposition}\label{prop:mix-noise}
Fix $K\ge2$, and let $N_{\rm sc}(t)$ be the least number of samples from $p$ with which $\nabla\log p_t$ can be estimated to expected squared error one in $L^2(p_t)$ for every $p\in\Tclass_{d,k}(K)$. For all large $d$, uniformly over $0\le t\le1$ and $k\ge1$,
$\log N_{\rm sc}(t)=\Theta(m_t\log(1+d/m_t)+\log k)$ with $m_t$ as in Theorem~\ref{thm:noise}.
\end{proposition}
\begin{proof}
\emph{Upper bound.} If $q\in\Tclass_d(K)$ then $q_t\in\Tclass_d(L+1)$. Condition (i) is Lemma~\ref{lem:T-hess}(2). For (ii) let $X\sim q$, let $Z,Z'\sim\gamma$ be independent, $X_t=X+\sqrt tZ$ and $W=X_t+\sqrt sZ'$. Given $X$ and $W$, $X_t$ is Gaussian with mean $\frac{sX+tW}{s+t}$ and covariance $\frac{st}{s+t}I$, so
$\Cov(X_t\mid W)=\frac{st}{s+t}I+\frac{s^2}{(s+t)^2}\Cov(X\mid W)\preceq(1+K)I$.

Take $m=C_1m_t$ and $\ell=\lceil C_1kd\rceil$, and build $\mathcal L$ from the samples of $p$ as before. Then run the proof for the score with $p$, $p_i$, $Q_i$ replaced by $p_t$, $p_{i,t}$, $Q_{i,t}$ and $K$ by $L+1$. Samples of $p_t$ are obtained by adding noise. That proof used two facts about $(p_i,Q_i)$ in addition to membership in the class. They
are now $J_i(t)\le C/C_1$ and $d\,D_i(t)\le C/C_1$, where $D_i(t)=\KL(p_{i,t}\|Q_{i,t})$ and $J_i(t)$ is the relative Fisher information. By Proposition~\ref{prop:T-stable}, $J_i(t)\le C\frac dme^{-cmt}$. In the notation of its proof, write $\tau_i$ for its time $\tau$ and $\Xi_i$ for its quotient, applied to $(p_i,Q_i)$. If $t<\tau_i$ then $\Xi_i(t)>\nu$ and $D_i(t)=(1+t)J_i(t)/\Xi_i(t)\le C\frac d{m^2}e^{-cmt}$, since $\nu=m/(6\Gamma)$.
Otherwise $D_i(t)\le(Ax)^{-m/4}\le e^{-3m}x^{-m/4}$ with $x=\max(1,d/m)$, and since $d\le mx$ this gives $d\,D_i(t)\le me^{-3m}$. Now let $y=dt$. If $y\le1$ then $m_t\ge d\log2$, so $d/m\le C/C_1$. If $y\ge1$ then
\[
 \frac dm\,e^{-cmt/2}=\frac{y}{C_1\log(1+y)}(1+y)^{-cC_1/2}\le\frac C{C_1}
\]
once $cC_1\ge2$, and squaring bounds $\frac{d^2}{m^2}e^{-cmt}$. Both facts follow. Since $m_t\log(1+d/m_t)\ge c\log d$, the powers of $d$ in the sample size are absorbed.

\emph{Lower bound.} The first term is Theorem~\ref{thm:noise}. For $\log k$ use the proof above with $p_t=\frac1k\sum_jN(z_j+\theta_j,(1+t)I)$ and $V=(z_J+\theta_J-X)/(1+t)$. The sign is now observed in noise of variance $1+t\ge1$, which can only increase its mean posterior variance, so the bound holds with $v_0$ replaced by $v_0/4$.
\end{proof}

%% file: subspace.tex
\section{Data near an unknown subspace}\label{app:subspace}

This appendix proves Theorem~\ref{thm:subspace}. It first states the full rates in $k$, $d$ and $\sigma$, then proves them. Most of the work
is in two places: showing that an estimated subspace is good enough for any learner in $k$ dimensions (Sections~\ref{app:sub-pca}
and~\ref{app:sub-reduction}), and learning from noisy rather than clean samples inside the subspace (Section~\ref{app:sub-noisy}). Everything
else is the rest of the paper used in dimension $k$.

\paragraph{The model.} Let $\gamma_k$ be the standard Gaussian law on $\R^k$, and let $\Tclass_k(K)$ and $\Pclass_k$ be the classes of the
paper in dimension $k$. For $1\le k<d$ and $0<\sigma\le1$ let $\mathcal S_{d,k}(K,\sigma)$ be the set of laws of
\begin{equation}\label{eq:sub-model}
 X=b+VW+\sigma Z,\qquad W\sim q\in\Tclass_k(K),\quad Z\sim\gamma_d\text{ independent of }W,
\end{equation}
over all $b\in\R^d$, all $V\in\R^{d\times k}$ with orthonormal columns and all $q$. We write $p$ for the law of $X$ and $q_t$ for the law of
$W+\sqrt t\,Z'$ with $Z'\sim\gamma_k$. Sample sizes $N_{\TV}(\eps)$, $N_W(h)$ and $N_{\rm sc}(\delta)$ are defined as in
Section~\ref{sec:results}, for the class $\mathcal S_{d,k}(K,\sigma)$ and samples of $X$; the score error is summed over all $d$ coordinates.
For $j=1,2,3$ put
\begin{equation}\label{eq:sub-mj}
 m_j=\frac{\log(1+k^{1/j}\sigma^2)}{\sigma^2},\qquad F_j=m_j\log(1+k/m_j).
\end{equation}
Then $m_j\le k^{1/j}$, and $m_j\ge(\log2)k^{1/j}$ when $\sigma^2\le k^{-1/j}$. The index $j=1$ belongs to the score, $j=2$ to TV and $j=3$ to
$W_2$; at $\sigma^2=t$ and with $d$ in place of $k$, $m_1$ is the $m_t$ of Theorem~\ref{thm:noise}.

\paragraph{The headline.} Data near an unknown low-dimensional subspace are a standard model of the data diffusion models are trained
on. For $k$ of order $(\log d/\log\log d)^2$ the main text quotes the following consequence of the full rates.

\begin{theorem}[Data near an unknown subspace]\label{thm:subspace}
Fix $K\ge2$ and let $k=\lfloor(\log d/\log\log d)^2\rfloor$. There are $c,C>0$ depending only on $K$ such that for all large $d$:
\begin{enumerate}
\item For each $d^{-1}\le\eps<1$ an algorithm that is not told $b$, $V$ or $\sigma$ uses $d^{C/\eps}$ samples, and $d^{C/\eps}$ real arithmetic operations
and Gaussian draws for training and for each draw, and returns a sampler whose law $\widehat P$ has $\E\TV(\widehat P,p)\le\eps$, for every
$\sigma\in(0,1]$.
\item If $\sigma^2\log d/(\log\log d)^2\to0$, learning $\nabla\log p$ to expected squared error one takes $d^{\omega(1)}$ samples, even if $b$, $V$ and
$\sigma$ are known, $q\in\Pclass_k$, and only the tangential error $\E\|V^\top(\widehat s-\nabla\log p)(X)\|^2$ is counted. For
$d^{-1}\le\sigma^2\le1/k$ the number is $d^{\Theta(\log d/(\log\log d)^2)}$. If $\sigma^2\log d/(\log\log d)^2\ge s_0>0$,
$d^{C(K,s_0)}$ samples suffice, for an estimator given a factor-2 estimate of $\sigma$.
\end{enumerate}
\end{theorem}
Principal components of $d^{O(1)}$ samples find the subspace to an angle proportional to $\sigma$, and inside it $q$ observed through noise stays
in $\Tclass_k(K')$ with $K'$ depending only on $K$ (Lemma~\ref{lem:sub-class}). So Theorem~\ref{thm:subspace} is Theorem~\ref{thm:constant} in
dimension $k$, and the new step is that finding the subspace adds only $O(\log d)$ to the exponent. Theorem~\ref{thm:sub-rates} below gives the rates
for all large $k$, $d\ge2k$ and $\sigma\in(0,1]$, and the same gap at squared error one for every $k$ with $k/\log d\to\infty$ and $k=O((\log d/\log\log d)^2)$
when $\sigma^2\le1/k$; at $k=\lfloor(\log d/\log\log d)^2\rfloor$ it persists up to squared error $o(\sqrt k)$ (Corollary~\ref{cor:sub-window}). The gap disappears under noise-prediction weighting:
$-\sigma\widehat s$ predicts the standardized noise with excess error $\sigma^2\E\|\widehat s-\nabla\log p\|^2$, and fixed accuracy in this loss
takes $d^{O(1)}+O(\log(1/\sigma))$ samples, given a factor-2 estimate of $\sigma$ (Proposition~\ref{prop:sub-scale}). As for all our results, the constants are astronomically large
in $K$, and this separation is superpolynomial, not exponential.

\subsection{Full statements}
\begin{theorem}[Three rates near a subspace]\label{thm:sub-rates}
Fix $K\ge2$, $0<\eps<1$ and $h,\delta>0$. There are $c,C,k_0>0$ depending only on these numbers such that for all $k\ge k_0$, $d\ge2k$ and
$0<\sigma\le1$,
\begin{align*}
 c\,(F_1+\log(d/\sigma))&\le\log N_{\rm sc}(\delta)\le C\,(F_1+\log(d/\sigma)),\\
 c\,(F_2+\log d)&\le\log N_{\TV}(\eps)\le C\,(F_2+\log d),\\
 c\,F_3&\le\log N_W(h)\le C\,(F_3+\log d).
\end{align*}
The lower bounds $cF_j$ hold for estimators that are told $b$, $V$ and $\sigma$ and see the clean samples $W_i$, they hold when $q$ is restricted
to $\Pclass_k$, and for the score they hold when only the tangential error $\E\|V^\top(\widehat s-\nabla\log p)(X)\|^2$ is counted. The estimators
of the upper bounds are not told $b$, $V$ or $\sigma$, except that the one for the score is given a number $\sigma_0\in[\sigma/2,\sigma]$.
\end{theorem}
So finding the subspace adds $O(\log d)$ to the exponent for TV and $W_2$, with no dependence on $\sigma$. For the score the extra term is
$\log(d/\sigma)$, and it is needed. The upper bounds are statistical: they use the estimator of Theorem~\ref{thm:estimator}, which is a search.

The law of $X$ is a Gaussian location mixture. For such mixtures in fixed dimension, with identity noise covariance and sub-Gaussian
mixing laws, the minimax squared Hellinger rate for the density is $(\log n)^d/n$ \citep{kimgunt,wangli}, \citet{jpw} characterize the
rates in Hellinger, TV and KL by metric entropy, and \citet{liuscore} gives sharp rates for the score. These results fix $d$ and let $n$
grow; Theorem~\ref{thm:sub-rates} fixes the tolerances and tracks $k$, $d$ and $\sigma$.

\begin{theorem}[Explicit sampler]\label{thm:sub-degree}
For every $K\ge1$ there is $C$ such that for $2\le k<d$ and $0<\eps<1$ there is an algorithm with the following property for every
$\sigma\in(0,1]$ at once. It is not told $b$, $V$ or $\sigma$. From
\[
 n\le\Bigl(\frac d\eps\Bigr)^{C(1+\Lambda/\eps)},\qquad \Lambda=\frac{\sqrt k\,\log k}{\log d},
\]
samples it returns a sampler: a procedure that turns independent standard Gaussian draws into one draw from a law $\widehat P$ on $\R^d$. The
law satisfies $\E\TV(\widehat P,p)\le\eps$ on $\mathcal S_{d,k}(K,\sigma)$, with the expectation over the samples and the internal
randomness. Training and each draw take at most the same number of real arithmetic operations, comparisons, square roots and Gaussian draws,
each at unit cost. The dependence on $1/\eps$ in the exponent is needed: there are absolute $c,\eps_1,k_1>0$ such that if $K\ge2$, $k\ge k_1$,
$k^{-1/4}\le\eps\le\eps_1$ and $\sigma^2\le\eps^2/k$, then $N_{\TV}(\eps)\ge d^{\,c\Lambda/\eps}$.
\end{theorem}
The sampler does not return a density or a score with any guarantee, and the bound on $\TV$ is in expectation; by Markov's inequality
$\Pr(\TV(\widehat P,p)>\eps')\le\eps/\eps'$.

\begin{corollary}[The window]\label{cor:sub-window}
Fix $K\ge2$ and let $k=\lfloor(\log d/\log\log d)^2\rfloor$. Then $\Lambda\to2$, and for all large $d$:
\begin{enumerate}
\item For each $d^{-1}\le\eps<1$ the sampler of Theorem~\ref{thm:sub-degree} uses $d^{C/\eps}$ samples and operations, uniformly in $\sigma\in(0,1]$.
\item $N_{\rm sc}(1)=d^{\omega(1)}$ along a sequence with $\log(1/\sigma)=O(\log d)$ if and only if $\sigma^2\log d/(\log\log d)^2\to0$. If
$d^{-1}\le\sigma^2\le1/k$ then $\log N_{\rm sc}(1)=\Theta(k)$, that is, $N_{\rm sc}(1)=d^{\Theta(\log d/(\log\log d)^2)}$.
\item The hardness is not tied to error one. If $1\le v=o(\sqrt k)$ and $\sigma^2\le v/k$, estimating the tangential part of the score to squared
error $v$ takes $d^{\omega(1)}$ samples.
\end{enumerate}
\end{corollary}
Theorem~\ref{thm:subspace} is parts~1 and~2 together with Theorem~\ref{thm:sub-rates}. Its upper bound in the case
$\sigma^2\log d/(\log\log d)^2\ge c$ is the score upper bound of Theorem~\ref{thm:sub-rates}, and is statistical.

\begin{proposition}[What the error scale does]\label{prop:sub-scale}
Let $K\ge1$ and let $c,C$ depend only on $K$.
\begin{enumerate}
\item If $p,p'\in\mathcal S_{d,k}(K,\sigma)$ share $b$, $V$ and $\sigma$, then $\KL(p\|p')\le C\,\E_p\|\nabla\log p-\nabla\log p'\|^2$.
\item $\E_p\|V^\top\nabla\log p\|^2\le Ck$, while $\E_p\|(I-VV^\top)\nabla\log p\|^2=(d-k)/\sigma^2$.
\item For fixed $\delta$, an estimator given $\sigma_0\in[\sigma/2,\sigma]$ has $\sigma^2\,\E\|\widehat s-\nabla\log p\|^2\le\delta^2$ on
$\mathcal S_{d,k}(K,\sigma)$ from $\exp\{C_\delta(\sqrt k\log(k+1)+\log d)\}+C\log(1/\sigma)$ samples, for every $\sigma\in(0,1]$. It is a search.
\end{enumerate}
\end{proposition}
By \eqref{eq:tweedie}, $\nabla\log p(x)=-\E[Z\mid X=x]/\sigma$. So for any field $\widehat s$, the predictor $-\sigma\widehat s(X)$ of the standardized
noise $Z$ has mean squared error $\E\|Z-\E[Z\mid X]\|^2+\sigma^2\E\|\widehat s-\nabla\log p\|^2$. Part~3 is therefore the
statement that noise prediction, the loss used to train diffusion models, is learned to any fixed excess error from $d^{O(1)}$ samples in the
window of Corollary~\ref{cor:sub-window}, at every $\sigma$. The gap of Theorem~\ref{thm:subspace} lies entirely in the factor $\sigma^2$.

\subsection{What is used from the paper, in dimension \texorpdfstring{$k$}{k}}\label{app:sub-imports}
Write $L=K(2K+1)^2$ and $K'=1+L$. The following results are used with $k$ in place of $d$. Their hypotheses are conditions on single laws in
$\Tclass_k(\cdot)$ or $\Pclass_k$ and on degrees and tolerances, with constants that depend only on the curvature parameter, so they hold in
dimension $k$ as stated. Where they are applied to a noised law $q_t$ we use Lemma~\ref{lem:sub-class} below, which puts $q_t$ in $\Tclass_k(K')$
for $t\le1$; this changes $K$ to $K'$ and nothing else. Where they are applied to $q_t$ with $q\in\Pclass_k$, Lemma~\ref{lem:curvature} gives
$\frac13I\preceq-\nabla^2\log q_t\preceq2I$ for $t\le1$.
\begin{itemize}
\item Lemma~\ref{lem:T-hess}: subgaussian moments and the curvature of $q_t$.
\item Proposition~\ref{prop:quotient} and Lemmas~\ref{lem:T-conseq}, \ref{lem:T-flow}, \ref{lem:T-crude} and~\ref{lem:T-chi}, with the constants of
Appendix~\ref{app:class} for $K'$, in Proposition~\ref{prop:sub-noisy}.
\item Theorem~\ref{thm:explicit-T}, part~1, for $\Tclass_k(K')$, in Theorem~\ref{thm:sub-degree}.
\item The TV lower bound of Theorem~\ref{thm:accuracy}, for the necessity of $1/\eps$; Corollary~\ref{cor:noise-angular} for the score and $W_2$
lower bounds; the construction and comparison experiment of Appendix~\ref{sec:clean-lower}, equations
\eqref{eq:clean-mass}--\eqref{eq:clean-tilt}, for the TV lower bound; the list bound of Appendix~\ref{app:from-packing} outside the subspace.
\end{itemize}
Also used: concentration of sample covariance matrices of subgaussian vectors, Edelman's bound on the least singular value of a square
Gaussian matrix, and the HWI and Talagrand inequalities. In Sections~\ref{app:sub-pca}--\ref{app:sub-noisy}, $c,C>0$ depend only on $K$ and may change
from line to line.

\begin{lemma}[The class under noise]\label{lem:sub-class}
If $q\in\Tclass_k(K)$ and $0\le t\le1$ then $q_t\in\Tclass_k(K')$ and $\Cov(q_t)\succeq(t+\frac1K)I$.
\end{lemma}
\begin{proof}
Lemma~\ref{lem:T-hess} gives $\|\nabla^2\log q_t\|_\op\le1+L$. For condition~(ii) let $Y_t=W+B_t$ with $B$ a Brownian motion and $v=t+u$, $u>0$.
Given $W$ and $Y_v$, $Y_t$ is Gaussian with mean $\frac uvW+\frac tvY_v$ and covariance $\frac{tu}vI$, so
$\Cov(Y_t\mid Y_v)=\frac{u^2}{v^2}\Cov(W\mid Y_v)+\frac{tu}vI\preceq(K+t)I\preceq K'I$. For a unit vector $e$, integration by parts gives
$\Cov(e\cdot W,-e\cdot\nabla\log q(W))=1$ and $\Var(e\cdot\nabla\log q(W))=-\E e^\top\nabla^2\log q(W)e\le K$, so $\Var(e\cdot W)\ge1/K$.
\end{proof}
So the law of \eqref{eq:sub-model} is also that of
\begin{equation}\label{eq:sub-wide}
 X=b+VY+\sigma V_\perp\zeta,\qquad Y\sim r=q_{\sigma^2}\in\Tclass_k(K'),\quad\Cov(r)\succeq(\sigma^2+\tfrac1{K'})I,\quad\zeta\sim\gamma_{d-k},
\end{equation}
where $(V,V_\perp)$ is orthogonal and $Y,\zeta$ are independent. The upper bounds are proved for \eqref{eq:sub-wide}, with $K'$ renamed $K$. A translation
of $r$ can be moved into $b$, so we assume $\E Y=0$ and $b=\E X$.

\subsection{Learning the subspace}\label{app:sub-pca}
Take $n_1$ samples, let $\widehat b$ be their mean and $\widehat\Sigma$ their sample covariance. Let the columns of $\widehat V$ be orthonormal
eigenvectors for the $k$ largest eigenvalues of $\widehat\Sigma$, $\widehat P=\widehat V\widehat V^\top$, $\widehat P_\perp=I-\widehat P$, and let
$\widehat V_\perp$ complete $\widehat V$ to an orthogonal matrix. Put
\[
 \widehat\sigma^2=\frac{\tr(\widehat\Sigma\widehat P_\perp)}{d-k},\qquad\varrho=\frac{\widehat\sigma^2}{\sigma^2},\qquad
 \tau=\|V^\top\widehat V_\perp\|_F^2,\qquad g=\widehat P_\perp(\widehat b-b).
\]
Here $\tau$ is the squared angle between the two subspaces. In the basis $(V,V_\perp)$ the blocks of $\widehat\Sigma$ are $S_Y$, $\sigma G$ and
$\sigma^2S_\zeta$, where $S_Y,S_\zeta$ are the sample covariances of $Y$ and $\zeta$ and $G$ is their sample cross-covariance. The factor $\sigma$ in front of
$G$ is why a small $\sigma$ does no harm. Let $\mathcal G$ be the event that $\|S_Y-\Cov Y\|_\op\le\frac1{8K}$, $\|S_\zeta-I\|_\op\le\frac1{8K}$,
$\|G\|_F\le\frac1{16K}$ and $\|\widehat b-b\|^2\le Kk$.

\begin{lemma}[The angle is proportional to $\sigma$]\label{lem:sub-pca}
If $n_1\ge Ckd$ then $\Pr(\mathcal G^c)\le Ce^{-cn_1}$. On $\mathcal G$, $\tau\le4K^2\sigma^2\|G\|_F^2\le\sigma^2/64$ and $|\varrho-1|\le\frac14$, and
\[
 \E[\tau\mathbf 1_{\mathcal G}]\le C\sigma^2\frac{kd}{n_1},\qquad\E[\|g\|^2\mathbf 1_{\mathcal G}]\le C\sigma^2\frac{kd}{n_1},\qquad
 (d-k)\,\E[(\varrho-1)^2\mathbf 1_{\mathcal G}]\le C\frac{kd}{n_1}.
\]
\end{lemma}
\begin{proof}
\emph{Probability.} $Y$ is subgaussian with constant $K$ (Lemma~\ref{lem:T-hess}), so the first two conditions fail with probability at most
$Ce^{-cn_1}$ when $n_1\ge Cd$. Given the $Y_i$ with $S_Y\preceq2KI$, $G$ is a linear image of the Gaussian vector $(\zeta_i)$ with
$\E\|G\|_F^2\le2Kkd/(n_1-1)$ and Lipschitz constant at most $(2K/(n_1-1))^{1/2}$; for $n_1\ge Ckd$ Gaussian concentration gives the third
condition. Finally $\widehat b-b$ is subgaussian with constant $K/n_1$, so $\Pr(\|\widehat b-b\|^2>Kk)\le2^{d/2}e^{-n_1k/4}\le e^{-n_1/8}$ for $n_1\ge4d$.

\emph{Angle.} Let $\widehat D$ be the diagonal matrix of the $d-k$ smallest eigenvalues and $M=V^\top\widehat V_\perp$. Multiplying
$\widehat\Sigma\widehat V_\perp=\widehat V_\perp\widehat D$ on the left by $V^\top$ gives $S_YM-M\widehat D=-\sigma GV_\perp^\top\widehat V_\perp$.
On $\mathcal G$, $S_Y\succeq(\sigma^2+\frac7{8K})I$, and by the Courant--Fischer principle $0\preceq\widehat D\preceq(\sigma^2+\frac1{8K})I$. So
the left side has Frobenius norm at least $\frac1{2K}\|M\|_F$, the right side at most $\sigma\|G\|_F$, and $\tau=\|M\|_F^2\le4K^2\sigma^2\|G\|_F^2$.

\emph{Variance.} By Ky Fan's principle $\tr(\widehat\Sigma\widehat P_\perp)\le\sigma^2\tr S_\zeta$. In the other direction, the blocks of $\widehat P_\perp$
give $\tr(\widehat\Sigma\widehat P_\perp)-\sigma^2\tr S_\zeta\ge-2\sigma\|G\|_F\sqrt\tau-\frac98\sigma^2\tau\ge-9K^2\sigma^2\|G\|_F^2$, since
$\tr V_\perp^\top\widehat PV_\perp=\tau$ and the off-diagonal block has Frobenius norm at most $\sqrt\tau$. Hence
$|\varrho-\tr S_\zeta/(d-k)|\le9K^2\|G\|_F^2/(d-k)\le\frac9{256}$ and $|\varrho-1|<\frac14$.

\emph{Expectations.} $\E\|G\|_F^2\le Kkd/(n_1-1)$ gives the bound on $\tau$. Gaussian moments give $\E\|G\|_F^4\le C(d-k)^2k^2/n_1^2$. Since
$g=\widehat P_\perp V\bar Y+\sigma\widehat P_\perp V_\perp\bar\zeta$ and $\|\widehat P_\perp V\|_\op^2\le\tau$, Cauchy--Schwarz gives
$\E[\|g\|^2\mathbf 1_{\mathcal G}]\le C\sigma^2(\frac{kd}{n_1}\cdot\frac k{n_1}+\frac d{n_1})$. Finally $\tr S_\zeta/(d-k)$ has mean one and variance
$2/((n_1-1)(d-k))$, so $(d-k)\E[(\varrho-1)^2\mathbf 1_{\mathcal G}]\le C(\frac1{n_1}+\frac{dk^2}{n_1^2})\le Ck/n_1$.
\end{proof}

\paragraph{Alignment.} On $\mathcal G$, $\tau\le1/64$, so $\widehat V^\top V$ is invertible. Let $\widehat V^\top V=OS$ be its polar decomposition, with
$O$ orthogonal and $0\prec S\preceq I$ symmetric, and $U=\widehat VO$. Then
\begin{equation}\label{eq:sub-align}
 U^\top V=S,\quad UU^\top=\widehat P,\quad\tr(I-S^2)=\tau,\quad\|U-V\|_F^2\le2\tau,\quad\|\widehat P-VV^\top\|_F^2=2\tau .
\end{equation}
$O$ is used only in the analysis.

\paragraph{Arithmetic.} Exact eigenvectors are not needed. Let $\Omega\in\R^{d\times k}$ have independent $N(0,1)$ entries and let $\widehat V^\circ$ be an
orthonormal basis of the range of $\widehat\Sigma^j\Omega$. On $\mathcal G$ the eigenvalues of $\widehat\Sigma$ satisfy
$\lambda_{k+1}/\lambda_k\le(\sigma^2+\frac1{8K})/(\sigma^2+\frac7{8K})\le1-\frac6{8K+7}$ and $\lambda_{k+1}/\lambda_k\le2K\sigma^2$, since $\lambda_{k+1}\le\max_{\|x\|=1,\,x\perp V}x^\top\widehat\Sigma x=\sigma^2\|S_\zeta\|_\op\le\frac98\sigma^2$ by
the Courant--Fischer principle and $\lambda_k\ge\lambda_{\min}(S_Y)\ge\frac7{8K}$. Write $\Omega_1,\Omega_2$
for the coordinates of $\Omega$ along the top $k$ and the bottom $d-k$ eigenvectors. The standard bound for subspace iteration gives
\[
 \bigl\|\widehat V_\perp^\top\widehat V^\circ\bigr\|_F\le\Bigl(\frac{\lambda_{k+1}}{\lambda_k}\Bigr)^j\|\Omega_2\Omega_1^{-1}\|_F ,
\]
because $\widehat\Sigma^j\Omega$ has coordinates $\widehat D_1^j\Omega_1$ and $\widehat D_2^j\Omega_2$, and its range is that of
$\binom{I}{\widehat D_2^j\Omega_2\Omega_1^{-1}\widehat D_1^{-j}}$. By Edelman's bound $\|\Omega_1^{-1}\|_\op\le\sqrt k/\omega'$ except with
probability $\omega'$, and $\|\Omega_2\|_F\le2\sqrt{dk}$ except with probability $e^{-dk/2}$, by the Laurent--Massart bound for $\chi^2$ with at most $dk$ degrees
of freedom. Using one factor $\lambda_{k+1}/\lambda_k\le2K\sigma^2$ and
$j-1$ factors $1-\frac6{8K+7}$, $j=C\log(n_1d/\omega')$ steps make the sine above at most $s_\circ=\sigma^2(n_1d)^{-2}$. Then the angle $\tau^\circ$ of
$\widehat V^\circ$ satisfies $\sqrt{\tau^\circ}\le\sqrt\tau+s_\circ$, and $\tr(\widehat\Sigma\widehat P_\perp)$ changes by at most $C\|\widehat\Sigma\|_\op k\,s_\circ$,
so $\widehat\sigma^2$ changes by a factor $1+O(k(n_1d)^{-2})$,
and Lemma~\ref{lem:sub-pca} and everything after it hold for $\widehat V^\circ$ with other constants. The number of steps does not depend on
$\sigma$. The failure probability $\omega'$ is added to the TV error.

\subsection{Reduction to \texorpdfstring{$k$}{k} dimensions}\label{app:sub-reduction}
The learner works with fresh points $\widetilde Y_i=\widehat V^\top(X_i-\widehat b)\in\R^k$. Put $a=\widehat V^\top(b-\widehat b)$.

\begin{lemma}[Projected data are almost ideal]\label{lem:sub-proj}
Fix the first stage in $\mathcal G$. Let $\widetilde r$ be the law of $\widehat V^\top(X-\widehat b)$ and $r'$ the law of $a+OY$. Then
$\KL(\widetilde r\|r')\le(1+\frac{K^2}2)\tau^2+\frac K2\sigma^2\tau$.
\end{lemma}
\begin{proof}
We have $\widehat V^\top(X-\widehat b)=a+O(SY+\sigma\zeta')$ with $\zeta'=U^\top V_\perp\zeta\sim N(0,I-S^2)$ independent of $Y$, so it suffices to compare
$SY+\sigma\zeta'$ with $Y$. Convolution does not decrease entropy, so $\Ent(SY+\sigma\zeta')\ge\Ent(Y)+\log\det S$. With $\xi=(S-I)Y+\sigma\zeta'$ and
$-\nabla^2\log r\preceq KI$,
\[
 -\E\log r(Y+\xi)\le\Ent(Y)-\E\nabla\log r(Y)\cdot\xi+\tfrac K2\E\|\xi\|^2=\Ent(Y)-\tr(I-S)+\tfrac K2\E\|\xi\|^2 ,
\]
since integration by parts gives $\E\nabla\log r(Y)^\top(S-I)Y=-\tr(S-I)$. Adding, the two first-order terms $-\log\det S$ and $-\tr(I-S)$ cancel to
second order: $\KL\le-\log\det S-\tr(I-S)+\frac K2(K\|I-S\|_F^2+\sigma^2\tau)$. Use $-\log(1-x)-x\le x^2$ on $[0,\frac12]$ and
$\|I-S\|_F^2\le\|I-S^2\|_F^2\le\tau^2$.
\end{proof}

\begin{lemma}[Putting the pieces back]\label{lem:sub-back}
Fix the first stage in $\mathcal G$, and let $\widetilde p$ be the law of $\widehat b+\widehat VY'+\widehat\sigma\widehat V_\perp\zeta$ with $Y'\sim r'$ and
$\zeta\sim\gamma_{d-k}$ independent. Then
\[
 \KL(\widetilde p\|p)\le C\Bigl(\frac{\tau+\|g\|^2}{\sigma^2}+(d-k)(\varrho-1)^2\Bigr),\qquad
 W_2^2(\widetilde p,p)\le C\bigl(\tau+\|g\|^2+\sigma^2(d-k)(\varrho-1)^2\bigr),
\]
so $\E[\KL(\widetilde p\|p)\mathbf 1_{\mathcal G}]\le Ckd/n_1$ and $\E[W_2^2(\widetilde p,p)\mathbf 1_{\mathcal G}]\le C\sigma^2kd/n_1$.
\end{lemma}
\begin{proof}
As $\widehat b+\widehat Va=b+g$, a draw from $\widetilde p$ is $\widetilde X=b+g+UY+\widehat\sigma\widehat V_\perp\zeta$, whose entropy is
$\Ent(Y)+\frac{d-k}2\log(2\pi e\widehat\sigma^2)$, and $-\log p(x)=-\log r(V^\top(x-b))+\frac{\|V_\perp^\top(x-b)\|^2}{2\sigma^2}+\frac{d-k}2\log(2\pi\sigma^2)$.
The tangential part is handled as in Lemma~\ref{lem:sub-proj}, with $\xi=(S-I)Y+V^\top g+\widehat\sigma V^\top\widehat V_\perp\zeta$; the constant $V^\top g$
adds nothing at first order because $\E\nabla\log r(Y)=0$. For the normal part, $\E\|V_\perp^\top(\widetilde X-b)\|^2\le\|g\|^2+K\tau+\widehat\sigma^2(d-k-\tau)$,
because $U^\top V_\perp V_\perp^\top U=I-S^2$. Adding,
\[
 \KL(\widetilde p\|p)\le\tfrac K2\bigl(K\tau^2+\|g\|^2+\widehat\sigma^2\tau\bigr)+\frac{\|g\|^2+K\tau}{2\sigma^2}+\frac{d-k}2(\varrho-1-\log\varrho),
\]
and $\varrho-1-\log\varrho\le(\varrho-1)^2$ for $\varrho\ge\frac12$. For $W_2$, replace $\widehat V_\perp$ by $\widehat V_\perp Q$ with $Q$ orthogonal and
$\|\widehat V_\perp Q-V_\perp\|_F^2\le2\tau$, as in \eqref{eq:sub-align}, and couple through the same $(Y,\zeta)$. The expectations follow from
Lemma~\ref{lem:sub-pca}.
\end{proof}
The KL defect is linear in $\tau$, and $\tau$ is of order $\sigma^2kd/n_1$, so the factor $1/\sigma^2$ in the first bound cancels: TV and $W_2$
pay nothing for a small $\sigma$.

\begin{proposition}[Reduction]\label{prop:sub-reduction}
For each $\sigma$ let $\mathcal C_\sigma\subseteq\Tclass_k(K)$ be closed under rotations and translations, with $\Cov(r)\succeq(\sigma^2+\frac1K)I$ on
$\mathcal C_\sigma$. Suppose a $k$-dimensional learner, given $n_2$ samples of $r\in\mathcal C_\sigma$ and a number $\widetilde s\in[\frac12\sigma^2,\sigma^2]$,
has one of the guarantees below. Let $0<\omega\le1$. Then a learner for all laws \eqref{eq:sub-wide} with $r\in\mathcal C_\sigma$, not told $b,V,\sigma$, uses
$n_1+n_2$ samples and has:
\begin{enumerate}
\item $\E\TV\le\eps+\omega$ if the given learner has $\E\TV\le\eps$, with $n_1=\lceil Ckd(n_2+1)/\omega^2\rceil$;
\item $\E W_2^2\le4h^2+\omega$ if it has $\E W_2^2\le h^2$, with $n_1=\lceil Ckd(n_2+1)(k+\log\frac2\omega)^2/\omega^2\rceil$;
\item squared score error at most $2\delta^2+\omega/\sigma^2$ if it estimates $\nabla\log r$ with squared error $\delta^2$, given also $\sigma_0\le\sigma$, with
$n_1=\lceil C\{kd(n_2+1)(k+\log\frac2\omega)^2/\omega^2+\log\frac2{\sigma_0}\}\rceil$.
\end{enumerate}
Laws are returned as samplers. The extra work per draw is $O(dk)$: draw $z\sim\gamma_d$ and output $\widehat b+\widehat V\widehat Y+\widehat\sigma(z-\widehat Pz)$,
which has the law of $\widehat b+\widehat V\widehat Y+\widehat\sigma\widehat V_\perp\zeta$ without forming $\widehat V_\perp$.
\end{proposition}
\begin{proof}
Run the first stage, put $\widetilde s=\frac23\widehat\sigma^2$, which lies in $[\frac12\sigma^2,\frac56\sigma^2]$ on $\mathcal G$, and give the points
$\widetilde Y_i$ and $\widetilde s$ to the learner, with output $\widehat r$ or $\widehat s_k$. Let $\Pi$ be the projection of $\R^k$ onto the ball of radius $B$,
$B^2=C_B(k+\log\frac2\omega)$. Return the law of $\widehat b+\widehat V\widehat Y+\widehat\sigma\widehat V_\perp\zeta$, with $\widehat Y\sim\widehat r$ for part~1 and
$\widehat Y\sim\Pi_\#\widehat r$ for part~2, or the field
\[
 \widehat s(x)=\widehat V\,\Pi\widehat s_k(\widehat V^\top(x-\widehat b))-\frac{\widehat P_\perp(x-\widehat b)}{\max(\widehat\sigma^2,\sigma_0^2/2)} .
\]
Fix the first stage in $\mathcal G$. On samples of $r'$, a rotated translate of $r$, the learner's guarantee applies. By Lemma~\ref{lem:sub-proj} and
Pinsker's inequality, $n_2+1$ samples of $\widetilde r$ and of $r'$ are within TV $\beta=\min(1,\sqrt{C(n_2+1)\tau})$, and
$\E[\beta\mathbf 1_{\mathcal G}]\le\sqrt{C(n_2+1)\sigma^2kd/n_1}$.

1. On $\mathcal G$, $\TV(\widehat P,\widetilde p)=\TV(\widehat r,r')$, as both laws are images of products with the same Gaussian factor under one injective
affine map. So $\E\TV(\widehat P,p)\le\Pr(\mathcal G^c)+\eps+\E[\beta\mathbf 1_{\mathcal G}]+\E[\sqrt{\KL(\widetilde p\|p)/2}\,\mathbf 1_{\mathcal G}]\le\eps+\omega$.

2. On $\mathcal G$, $\|a\|^2\le Kk$, and for large $C_B$, $W_2^2(\Pi_\#r',r')\le\omega/64$ by Lemma~\ref{lem:T-hess}. As $\Pi$ is a contraction,
$W_2(\Pi_\#\widehat r,r')\le W_2(\widehat r,r')+\sqrt\omega/8$, whose square has mean at most $2h^2+\omega/32$ with ideal data. The left side is at most $CB$, so
with the actual data its square has mean at most $2h^2+\omega/32+CB^2\beta$. Also $W_2(\widehat P,\widetilde p)\le W_2(\Pi_\#\widehat r,r')$, so
$\E[W_2^2(\widehat P,p)\mathbf 1_{\mathcal G}]\le4h^2+\frac\omega{16}+CB^2\E[\beta\mathbf 1_{\mathcal G}]+2\E[W_2^2(\widetilde p,p)\mathbf 1_{\mathcal G}]\le4h^2+\frac\omega2$.
On $\mathcal G^c$, second moments give $W_2^2(\widehat P,p)\le C(B^2+d\widehat\sigma^2+d+\|\widehat b-b\|^2)$, which contributes at most $\omega/2$ by
Cauchy--Schwarz.

3. Let $X\sim p$ be the test point, $x_0=X-b$ and $\widetilde y=\widehat V^\top(X-\widehat b)\sim\widetilde r$. Then
$\nabla\log p(X)=V\nabla\log r(V^\top x_0)-\sigma^{-2}V_\perp V_\perp^\top x_0$, and on $\mathcal G$ the maximum in $\widehat s$ is $\widehat\sigma^2$. Since
$\widehat V\nabla\log r'(\widetilde y)=U\nabla\log r(U^\top x_0)$, the error is $e_1+e_2+e_3$ with
\begin{gather*}
 e_1=\widehat V[\Pi\widehat s_k(\widetilde y)-\nabla\log r'(\widetilde y)],\qquad e_2=U\nabla\log r(U^\top x_0)-V\nabla\log r(V^\top x_0),\\
 e_3=\Bigl(\frac1{\sigma^2}-\frac1{\widehat\sigma^2}\Bigr)V_\perp V_\perp^\top x_0+\frac{(\widehat P-VV^\top)x_0}{\widehat\sigma^2}+\frac g{\widehat\sigma^2}.
\end{gather*}
By \eqref{eq:sub-align} and $\Cov X\preceq KI$, $\E[\|e_3\|^2\mathbf 1_{\mathcal G}]\le\frac C{\sigma^2}\frac{kd}{n_1}$. As $\nabla\log r$ is $K$-Lipschitz with
$\|\nabla\log r(0)\|\le C\sqrt k$, $\E[\|e_2\|^2\mathbf 1_{\mathcal G}]\le Ck\E[\tau\mathbf 1_{\mathcal G}]\le Ck^2d/n_1$. For $e_1$, projection onto the ball only
helps where $\|\nabla\log r'(\widetilde y)\|\le B$, and elsewhere $\|e_1\|^2\le4\|\nabla\log r'(\widetilde y)\|^2$, whose contribution is at most $\omega/16$ by a
Gaussian tail beyond $C\sqrt k$. Comparing the $n_2$ training points and the test point with $n_2+1$ samples of $r'$ gives
$\E\|e_1\|^2\le\delta^2+4B^2\beta+\omega/16$. Altogether $\E[\|\widehat s-\nabla\log p\|^2\mathbf 1_{\mathcal G}]\le2\delta^2+\frac\omega{2\sigma^2}$ for the
stated $n_1$. On $\mathcal G^c$, $\|\widehat s(X)\|^2\le2B^2+8\sigma_0^{-4}\|X-\widehat b\|^2$, and this part is at most $\omega/2$ since
$n_1\ge C(d+\log\frac2\omega+\log\frac2{\sigma_0})$.
\end{proof}

\subsection{Learning from noisy samples}\label{app:sub-noisy}
Theorem~\ref{thm:estimator} estimates $\nabla\log q_t$ from samples of $q$. Inside the subspace only samples of a noised law are available. The rates
are the same.

\begin{proposition}\label{prop:sub-noisy}
For every $K\ge1$ there are $c,C$ such that for $k\ge1$, real $m\ge C$ and $t\in[0,1]$ some estimator, given $t$ and $n\le\exp(Cm\log(2+k/m))$ samples
of $q_t$, returns $\widehat q\in\Tclass_k(K)$ with, for every $q\in\Tclass_k(K)$ and $E=e^{-cmt}$,
\[
 \E\|\nabla\log\widehat q_t-\nabla\log q_t\|^2_{2,q_t}\le C\frac kmE,\qquad\E\KL(q_t\|\widehat q_t)\le C\frac k{m^2}E,\qquad\E W_2^2(\widehat q_t,q_t)\le C\frac k{m^3}E .
\]
\end{proposition}
\begin{proof}
By Lemma~\ref{lem:sub-class}, $q_t\in\Tclass_k(K')$, and $\Tclass_k(K)\subseteq\Tclass_k(K')$. Use the constants of Appendix~\ref{app:class} for $K'$:
$L'=K'(2K'+1)^2$, $\Gamma=e^{7L'}$, $\mathsf R=\sqrt{20K'}$, $x=\max(1,k/m)$, $A$, $T=(Ax)^2$, $\nu=m/(6\Gamma)$, and the weighted moment distance $\rho$
through degree $m$.

\emph{Estimator.} As for Theorem~\ref{thm:estimator}, center the data at the mean $\bar w$ of $\lceil m/k\rceil+1$ samples and compute the empirical moments
$\widehat M$ of $\lceil16e^{5m}(Ax)^m\rceil$ further samples. Take a countable subset of $\{q\in\Tclass_k(K):\|\E_qW\|\le\mathsf R\sqrt k\}$ whose
\emph{noised} moment vectors are dense among those of the whole set, and let $\widehat q$ be its first member for which $\rho(\widehat q_t,\widehat M)$ is
within $\frac12(Ax)^{-m/2}$ of the infimum. Translate back by $\bar w$.

\emph{Good event.} The data have a law in $\Tclass_k(K')$, and the computation for Theorem~\ref{thm:estimator}, which uses only Lemma~\ref{lem:T-hess}, shows
that except with probability $2e^{-4m}$, $\bar w$ is within $\mathsf R\sqrt k$ of $\E W$ and $\widehat M$ within $\frac14(Ax)^{-m/2}$ of the moments of the
centered law $q^c_t$. Then $\rho(\widehat q_t,q^c_t)\le(Ax)^{-m/2}$, and Lemma~\ref{lem:T-chi} applied to $q^c_t,\widehat q_t\in\Tclass_k(K')$ gives
$D(T')\le(Ax)^{-m/2}$ with $T'=T+t$ and $D(u)=\KL(q^c_u\|\widehat q_u)$.

\emph{Backwards in time.} Let $J(u)$ be the relative Fisher information of $q^c_u,\widehat q_u$ and $\Xi(u)=(1+u)J/D$. Let $u_0$ be the infimum of
$\{u\in[0,T']:\Xi(u)\le\nu\}$, or $T'$ if the set is empty, and $\eta_0=(Ax)^{-m/4}\le e^{-3m}$. If the set is not empty, Proposition~\ref{prop:quotient}
gives $\Xi\le\Gamma\nu=m/6$ on $[u_0,T']$, and as $1+T'\le(Ax)^3$, $D(u)\le D(T')(1+T')^{m/12}\le\eta_0$ and $J(u)\le m\eta_0/(6(1+u))$ there. On $[0,u_0)$,
$\Xi>\nu$, and Lemma~\ref{lem:T-conseq} gives $J(u)\le e^{2L'}J(0)(1+u)^{-\nu/4}$ with $J(0)\le16K'^2k/\nu$, for $m$ so large that $\nu\ge24L'$. So on $[0,T']$
\begin{equation}\label{eq:sub-Jall}
 J(u)\le C\frac km(1+u)^{-\nu/4}+\frac{m\eta_0}{1+u}.
\end{equation}
\emph{Score.} At $u=t\le1$, $(1+t)^{-\nu/4}\le e^{-\nu t/8}$ and $m\eta_0\le e^{-m}/m$, so $J(t)\le C\frac kme^{-cmt}$.
\emph{Entropy.} If $t<u_0$, $D(t)=(1+t)J(t)/\Xi(t)\le2J(t)/\nu$; otherwise $D(t)\le\eta_0$. Both are at most $C\frac k{m^2}e^{-cmt}$.
\emph{Transport.} Lemma~\ref{lem:T-flow} for $q^c_t,\widehat q_t\in\Tclass_k(K')$ with horizon $T$ bounds $W_2(q^c_t,\widehat q_t)$ by
$e^{L'/2}\bigl(W_2(q^c_{T'},\widehat q_{T'})/\sqrt{1+T}+\frac12\int_0^T\sqrt{J(t+u)/(1+u)}\dd u\bigr)$. The first term of \eqref{eq:sub-Jall} contributes
$C\sqrt{k/m}\,m^{-1}(1+t)^{-\nu/16}$, the second $C\sqrt m\,e^{-3m/4}$. As $1+T'\ge2L'$, Lemma~\ref{lem:T-hess} makes $\widehat q_{T'}$ $\frac1{2(1+T')}$-log-concave,
and Talagrand's inequality gives $W_2^2(q^c_{T'},\widehat q_{T'})\le4(1+T')D(T')\le8(1+T)e^{-6m}$. Squaring gives $C\frac k{m^3}e^{-cmt}$.

\emph{Bad event.} By Lemma~\ref{lem:T-crude} in $\Tclass_k(K')$ all three losses are at most $C(k+\|\bar w-\E W\|^2)$, with second moment at most $Ck^2$, so the
bad event contributes at most $Cke^{-2m}$.
\end{proof}

\subsection{Upper bounds}\label{app:sub-upper}
\begin{lemma}\label{lem:sub-lambert}
Let $M_j(s)>0$ solve $M^je^{Ms}=k$. Then $\frac12m_j\le M_j(\sigma^2)\le j\,m_j$.
\end{lemma}
\begin{proof}
With $w=M_j\sigma^2/j$ and $y=k^{1/j}\sigma^2$ the equation is $we^w=y/j$. For $w\ge0$, $e^w\le1+we^w\le e^{2w}$, so $w\le\log(1+y/j)\le2w$, and
$\frac1j\log(1+y)\le\log(1+y/j)\le\log(1+y)$.
\end{proof}

\begin{proof}[Proof of the upper bounds of Theorem~\ref{thm:sub-rates}]
Here $r=q_{\sigma^2}$ and $\mathcal C_\sigma=\{q_{\sigma^2}:q\in\Tclass_k(K)\}$, which is closed under rigid motions. The $k$-dimensional learner receives
$\widetilde s\in[\frac12\sigma^2,\sigma^2]$. It writes $r=(q')_{\widetilde s}$ with $q'=q_{\sigma^2-\widetilde s}\in\Tclass_k(K')$ and runs Proposition~\ref{prop:sub-noisy}
for $\Tclass_k(K')$ at the known time $\widetilde s$; this is how the unknown $\sigma$ is avoided. It takes $m=C_1\max(M_j(\widetilde s),C)$. Since
$\widetilde s\le\sigma^2$, $M_j(\widetilde s)\ge M_j(\sigma^2)$, and the risks satisfy
\[
 \frac k{m^j}e^{-cm\widetilde s}\le C_1^{-j}\frac k{M_j(\widetilde s)^j}e^{-cC_1M_j(\widetilde s)\widetilde s}\le C_1^{-j}\qquad(cC_1\ge1),
\]
for score, entropy and $W_2^2$ with $j=1,2,3$. Since $\widetilde s\ge\sigma^2/2$ and $m_j$ is computed at variance $\sigma^2/2$ at most twice its value at
$\sigma^2$, Lemma~\ref{lem:sub-lambert} gives $M_j(\widetilde s)\le2j\,m_j$, so $\log n_2\le Cm\log(2+k/m)\le C'(F_j+1)$.

The degree, and so $n_2$, depends on the first stage. So the full learner takes a budget $n$, uses $n_1=\lfloor n/2\rfloor$ samples for the first stage,
computes $n_2$, and proceeds only if $n_2\le n-n_1$ and $n_1$ is at least the value required by Proposition~\ref{prop:sub-reduction} for this $n_2$; otherwise it
returns the output with $\widehat r=\delta_0$ or $\widehat s_k=0$. On $\mathcal G$ it proceeds once $n$ is at least twice the bound obtained with $n_2$ replaced by
its maximum over $\widetilde s\in[\frac12\sigma^2,\sigma^2]$, and the bounds on $\mathcal G^c$ in that proof hold for the default output. For TV use
$\E\TV\le(\E\KL/2)^{1/2}$. Proposition~\ref{prop:sub-reduction} with $\omega=\eps/2$ for TV, $\omega=\min(1,h^2/2)$ for $W_2$ and
$\omega=c_\delta\sigma_0^2$ for the score gives $\log N\le C(F_j+\log d)$ for TV and $W_2$ and $C(F_1+\log(d/\sigma))$ for the score.
\end{proof}

\begin{proof}[Proof of the upper bound of Theorem~\ref{thm:sub-degree}]
By Lemma~\ref{lem:sub-class}, $r=q_{\sigma^2}\in\Tclass_k(K')$. Use the sampler of Theorem~\ref{thm:explicit-T}, part~1, for $\Tclass_k(K')$ with accuracy $\eps/2$,
ignoring $\widetilde s$. It takes $n_2\le\binom{k+m}m(k/\eps)^C$ samples with $m=\lceil C\sqrt k/\eps\rceil$, and
$\log\binom{k+m}m\le m\log(e(1+k/m))\le C'\sqrt k\log k/\eps=C'(\Lambda/\eps)\log d$. Its degree does not depend on $\sigma$, so $n_1$ can be fixed in advance.
Proposition~\ref{prop:sub-reduction}, part~1, with $\omega=\eps/4$ and the arithmetic paragraph of Section~\ref{app:sub-pca} with $\omega'=\eps/4$ complete the proof.
The first stage costs $O(n_1d^2+d^2k\,j)$ operations, and each draw $O(dk)$ more than a draw of the $k$-dimensional sampler.
\end{proof}

\subsection{Lower bounds}\label{app:sub-lower}
\paragraph{Inside the subspace.} Suppose the estimator knows $b=0$, $V$ and $\sigma$. A learner that sees clean samples $W_i\sim q$ can form
$X_i=VW_i+\sigma Z_i$ itself. If $\widehat P$ estimates $p$, then $V^\top_\#\widehat P$ estimates $q_{\sigma^2}$ with no larger TV or $W_2$ error. If $\widehat s$
estimates the score, draw $\zeta\sim\gamma_{d-k}$ once and return $y\mapsto V^\top\widehat s(Vy+\sigma V_\perp\zeta)$; as
$V^\top\nabla\log p(Vy+\sigma V_\perp\zeta)=\nabla\log q_{\sigma^2}(y)$, its error is the tangential error. So it suffices to bound below the cost of
$q_t$ and $\nabla\log q_t$, $t=\sigma^2$, from clean samples of $q\in\Pclass_k$. We use that $x\mapsto x\log(1+k/x)$ is increasing, and that
$\theta x\log(1+k/(\theta x))\ge\theta x\log(1+k/x)$ and $\log(1+\theta x)\ge\theta\log(1+x)$ for $0<\theta\le1$.

\emph{Score.} Let $v=\max(1,\delta^2)$. For large $k$, $v\le c_*k$, and $m=t^{-1}\log(1+tk/v)\le k$. Corollary~\ref{cor:noise-angular} in dimension $k$ gives
$\log N_{\rm sc}\ge cm\log(1+k/m)$, and $m\ge m_1/v$ gives $\log N_{\rm sc}\ge cF_1/v$.

\emph{Wasserstein.} For laws $u,w$ on $\R^k$ with $\frac13I\preceq-\nabla^2\log u,-\nabla^2\log w\preceq2I$ and $J=\E_u\|\nabla\log(u/w)\|^2$, the proof
of Lemma~\ref{lem:interpolate} with $s=\frac{3J}{10(J+3k)}$ (allowed since $\nabla^2\log(u/w)$ has eigenvalues in $[-\frac53,\frac53]$) gives
$\KL(u\|w)\ge0.21\,J^2/(J+3k)$, and with the HWI inequality $J\le C\{(kW_2(u,w))^{2/3}+W_2^2(u,w)\}$. By Lemma~\ref{lem:curvature} all $q_t$ with $q\in\Pclass_k$
and $t\le1$ satisfy these curvature bounds. Suppose $n$ samples give $\widehat Q$ with $\E W_2^2(\widehat Q,q_t)\le h^2$ for all $q\in\Mclass_k(\lfloor b_\ast m\rfloor)$, where $b_\ast$ is the constant $b$ of Theorem~\ref{thm:accuracy}.
Choose measurably, from a countable $W_2$-dense subset of $\{\bar q_t:\bar q\in\Mclass_k(\lfloor b_\ast m\rfloor)\}$, a $\bar q_t$ within $h$ of the infimum of
$W_2(\widehat Q,\cdot)$. Then $\E W_2^2(\bar q_t,q_t)\le10h^2$, and by Jensen's inequality $\nabla\log\bar q_t$ estimates $\nabla\log q_t$ with squared error at most
$C_hk^{2/3}=:v$. Take $m=t^{-1}\log(1+tk^{1/3}/C_h)$; Corollary~\ref{cor:noise-angular} gives $\log n\ge cm\log(1+k/m)\ge c_hF_3$.

\emph{Total variation, every fixed $\eps<1$.} Fix $\eps<1$ and $H$ with $2\Pr(Z_1>H)<\frac{1-\eps}2$. Let $\lambda$ be the amplitude constant of
Appendix~\ref{sec:clean-lower}, $\eta\le\min(\frac1{64},\frac\lambda{2H})$, and $\kappa$ an odd integer in $[\eta m_2/2,\eta m_2]$, where $m_2$ is taken at
$\sigma^2=t$. Then $\kappa\to\infty$ uniformly in $t\le1$ and $\kappa\le\eta\sqrt k\le k/8$. Use the construction of Appendix~\ref{sec:clean-lower} in dimension $k$
with tensor degree $\kappa$ and amplitude $\alpha=\lambda\sqrt k/\kappa$: $\Phi(x)=(x/\|x\|)^{\otimes\kappa}$, Gaussian coefficients $G$, the event $E$ and laws
$p_G\in\Mclass_k(\lfloor b_0\kappa\rfloor)\subseteq\Pclass_k$. For $l=n,n+1$ let $Q_l$ draw $v_1,\ldots,v_l\sim\gamma_k$ independently and then
$G=\alpha\sum_{i\le l}\Phi(v_i)+G_*$ with $G_*$ standard and independent. For $n\le\exp(cF(\kappa))$, $F(\kappa)=\kappa\log(ek/\kappa)$, the comparison
\eqref{eq:clean-mass}--\eqref{eq:clean-tilt} and its good event show that the density of $p_G^{\otimes l}$ with respect to $\gamma_k^{\otimes l}$, at $G\in E$,
dominates $(1-u)^le^{-\sqrt u}$ times the density of $Q_l$ on an event of $Q_l$-probability $1-o(1)$, with $lu=o(1)$.

Given the clean training points, the estimator outputs a law $\widehat Q$ meant to approximate the law of $V+\sqrt t\,Z'$, $V\sim p_G$. Let
\[
 E_G=\Bigl\{y:\Bigl\langle G-\alpha\sum_{i\le n}\Phi(v_i),\Phi(y)\Bigr\rangle>H\Bigr\}.
\]
Under $Q_n$, $G-\alpha\sum_{i\le n}\Phi(v_i)=G_*$ is independent of the data and of a draw $\widehat y\sim\widehat Q$, and $\|\Phi(\widehat y)\|=1$, so the statistic at
$\widehat y$ is standard Gaussian and $\E\widehat Q(E_G)\le\Pr(Z_1>H)$. Under $Q_{n+1}$ let $y=v_{n+1}+\sqrt t\,Z'$. The statistic at $y$ is a standard Gaussian
plus $\alpha z^\kappa$, where $z$ is the cosine of the angle between $v_{n+1}$ and $y$. Except with probability $o(1)$, $\|v_{n+1}\|\ge\sqrt k/2$, the component
of $\sqrt t\,Z'$ along $v_{n+1}$ is at most $\sqrt k/4$ in absolute value and the orthogonal component has norm at most $2\sqrt{tk}$; then $\tan^2\le64t$ and
$z\ge e^{-32t}$. As $\sqrt k=(e^{tm_2}-1)/t\ge m_2e^{tm_2/2}$,
\[
 \alpha z^\kappa\ge\frac{\lambda\sqrt k}{\eta m_2}e^{-32t\eta m_2}\ge\frac\lambda\eta\,e^{(1/2-32\eta)tm_2}\ge2H .
\]
For every $G$, $\TV(\widehat Q,\text{law of }y)\ge\Pr(y\in E_G)+\widehat Q(E_G^c)-1$. Both terms are integrals of nonnegative functions of the data, $G$ and an extra
point, so the density comparison, with $l=n+1$ and $l=n$, bounds their expectations under the real experiments below by those under $Q_{n+1}$ and $Q_n$ up to
factors $1-o(1)$, after integrating over $G$; no measurable choice of $p_G$ is needed. Hence the worst-case expected TV error is at least
$1-2\Pr(Z_1>H)-o(1)>\eps$. As $F(\kappa)\ge c_\eta F_2$, this gives $\log N_{\TV}(\eps)\ge c_\eps F_2$ for every fixed $\eps<1$.

\paragraph{Outside the subspace.} Let $V$ and $\sigma$ be known, $q=\gamma_k$, and $b\in V^\perp$ unknown with prior $N(0,\sigma^2I_{d-k})$; the posterior after
$n$ samples is $N(\cdot,\frac{\sigma^2}{n+1}I)$. \emph{Score.} The normal part of $\nabla\log p(x)$ is $-(P_{V^\perp}x-b)/\sigma^2$, so
$P_{V^\perp}X+\sigma^2P_{V^\perp}\widehat s(X)$ estimates $b$ from $n+1$ samples with error $\sigma^2P_{V^\perp}(\widehat s-\nabla\log p)(X)$. Hence the
squared score error is at least $(d-k)/(\sigma^2(n+2))$, and $\log N_{\rm sc}\ge c\log(d/\sigma)$ for $d\ge2k$. \emph{TV.} Fix $\eps<\theta<1$. By the list bound of
Appendix~\ref{app:from-packing}, a law is within TV $\theta$ of at most $2/(1-\theta)^2$ laws with pairwise affinities at most $(1-\theta)^2/2$. As
$N(b,\sigma^2I)$ and $N(b',\sigma^2I)$ have affinity $e^{-\|b-b'\|^2/(8\sigma^2)}$, the set of $b$ with $\TV(\widehat P,p_b)\le\theta$ is covered by at most
$2/(1-\theta)^2$ balls of radius $C_\theta\sigma$, each of posterior probability at most $\Pr(\chi^2_{d-k}\le C_\theta^2(n+1))=e^{-c(d-k)}$ if
$n+1\le(d-k)/(2C_\theta^2)$. This contradicts $\Pr(\TV\le\theta)\ge1-\eps/\theta$, so $N_{\TV}(\eps)\ge c_\eps d$. Since $\log\max(N',N'')\ge\frac12(\log N'+\log N'')$,
the lower bounds of Theorem~\ref{thm:sub-rates} follow.

\paragraph{The factor $1/\eps$ in Theorem~\ref{thm:sub-degree}.} Let $q\in\Pclass_k$. As in Lemma~\ref{lem:sub-proj} with $S=I$, $\KL(q_{\sigma^2}\|q)\le\sigma^2k$,
so $\TV(q_{\sigma^2},q)\le\sigma\sqrt{k/2}\le\eps$ when $\sigma^2\le\eps^2/k$, and an estimate of $q_{\sigma^2}$ to error $\eps$ is one of $q$ to error $2\eps$. The TV
lower bound of Theorem~\ref{thm:accuracy} in dimension $k$ with $m=\sqrt k/(2\eps)$, where $m_0\sqrt k\le m\le k$ for $k^{-1/4}\le\eps\le1/(2m_0)$, gives
$\log N_{\TV}(\eps)\ge c\frac{\sqrt k}\eps\log(1+2\eps\sqrt k)\ge c'\frac{\Lambda}\eps\log d$.

\subsection{Proofs of the corollary and the proposition}
\begin{proof}[Proof of Corollary~\ref{cor:sub-window}]
At $k=\lfloor(\log d/\log\log d)^2\rfloor$, $\log k=(2+o(1))\log\log d$ and $\sqrt k=(1+o(1))\log d/\log\log d$, so $\Lambda\to2$. Part~1 is
Theorem~\ref{thm:sub-degree}: for $d^{-1}\le\eps<1$ and $\Lambda\le3$, $d/\eps\le d^2$ and $1+\Lambda/\eps\le4/\eps$, so
$(d/\eps)^{C(1+\Lambda/\eps)}\le d^{8C/\eps}$.

Part~2. With $\log(d/\sigma)=O(\log d)$, Theorem~\ref{thm:sub-rates} says that $N_{\rm sc}(1)=d^{\omega(1)}$ if and only if $F_1/\log d\to\infty$. Write
$\sigma^2=s\log k/\sqrt k$, so $s\asymp\sigma^2\log d/(\log\log d)^2$. If $s\ge s_0>0$ then $m_1\le\log(1+k)/\sigma^2\le\frac2{s_0}\sqrt k$ and
$F_1\le C_{s_0}\sqrt k\log k=O(\log d)$. If $s\to0$, note that $F_1$ is nonincreasing in $\sigma$, so for a lower bound we may replace $s$ by
$\max(s,1/\log k)$, which still tends to $0$. Then $k\sigma^2\ge\sqrt k$, $m_1\ge\frac{\log k}{2\sigma^2}=\frac{\sqrt k}{2s}$ and $m_1\le2\sqrt k\log k\le k^{3/4}$, so
$F_1\ge\frac{\sqrt k}{2s}\cdot\frac14\log k$ and $F_1/\log d\to\infty$. If $\sigma^2\le1/k$, then $(\log2)k\le m_1\le k$ and $F_1\ge(\log2)^2k\ge k/3$; with
$\sigma^2\ge d^{-1}$, $\log(d/\sigma)\le2\log d\le2k$ for large $d$, and $\log N_{\rm sc}(1)=\Theta(k)$. Finally $k/\log d\asymp\log d/(\log\log d)^2$.

Part~3. By the reduction at the start of Section~\ref{app:sub-lower} and Corollary~\ref{cor:noise-angular} at error $v$, the cost is at least
$\exp\{cm\log(1+k/m)\}$ with $m=\sigma^{-2}\log(1+\sigma^2k/v)\ge(\log2)k/v$. So $\log N\ge c\frac kv\log(1+v)$, which is at least
$c\frac{\sqrt k}v\cdot\frac14\sqrt k\log k$ if $v\ge k^{1/4}$ and at least $ck^{3/4}\log2$ otherwise. Both are $\omega(\sqrt k\log k)=\omega(\log d)$, and
$v\le c_*k$ for large $k$.
\end{proof}

\begin{proof}[Proof of Proposition~\ref{prop:sub-scale}]
1. In the coordinates $(V^\top(x-b),V_\perp^\top(x-b))$ both laws are products with the same second factor, so KL and the relative Fisher information are those
of $q_{\sigma^2},q'_{\sigma^2}\in\Tclass_k(K')$, and Lemma~\ref{lem:T-crude} applies.
2. $\E\|\nabla\log q_{\sigma^2}\|^2=-\E\Delta\log q_{\sigma^2}\le K'k$, and the normal part is $-V_\perp\zeta/\sigma$.
3. Run the proof of the upper bounds with Proposition~\ref{prop:sub-noisy} at $m=C_1\max(\sqrt k,C)$, which does not depend on $\sigma$. The squared error times
$\sigma^2$ is at most $C\frac{\sqrt k}{C_1}\sigma^2e^{-cC_1\sqrt k\sigma^2/2}\le\frac C{C_1}\cdot\frac2{ecC_1}\le\frac{\delta^2}4$ for large $C_1$. Proposition~\ref{prop:sub-reduction},
part~3, with $\omega=\min(1,\delta^2/2)$ and the given $\sigma_0$ bounds the score error by $\delta^2/\sigma^2$.
\end{proof}

%% file: moments.tex
\section{Explicit constants for laws in $\Pclass_d$ that match Gaussian moments}
\label{app:moments}
On $\Pclass_d$, and with $q=\gamma$, Theorem~\ref{thm:moments} holds for every $m\ge1$ with small explicit constants.
The proof below uses the decay estimate of Appendix~\ref{app:decay} and does not need the quotient argument.

\begin{proposition}\label{prop:gauss-ref}
If $p\in\Pclass_d$ agrees with $\gamma$ on polynomials through degree $2m$, $m\ge1$, then
\[
 \E_p\|X+s_0(X)\|^2\le\frac dm,\qquad
 \KL(p\|\gamma)\le\frac{d}{m(2m+1)},\qquad
 W_2^2(p,\gamma)\le\frac d{m^3}.
\]
\end{proposition}
\begin{proof}
The function $g(x)=x+s_0(x)$ is orthogonal in $L^2(p)$ to vector
polynomials $P$ through degree $2m-1$, since integration by
parts gives $\E_p[g\cdot P]=\E_p[X\cdot P-\operatorname{div}P]$
and the latter expectation equals its Gaussian value zero.
The orthogonal case of Theorem~\ref{thm:heat-jackson} gives
\[
 \|g\|_{2,p}^2\le m^{-1}\E_p\|I+\nabla^2\log p\|_F^2\le d/m.
\]
Write $\gamma_t=N(0,(1+t)I)$. Gaussian differentiation and
score propagation yield
\[
 \E[g(X)\mid Y_t]=(1+t)\nabla\log(p_t/\gamma_t)(Y_t).
\]
Thus \eqref{eq:heat-decay} bounds the squared $L^2(p_t)$ norm
of this log-ratio gradient by $(d/m)(1+t/2)^{-2m-2}$.
Differentiating $\KL(p_t\|\gamma_t)$ by the heat equation for
both densities and integrating by parts gives minus half that
squared norm. At time $T$ the divergence is at most
$\E\|X-Z\|^2/(2T)=d/T$ by joint convexity applied to Gaussian
mixtures with independent $X\sim p$, $Z\sim\gamma$.
Integration to infinity gives the entropy bound.

For the transport bound, let $q_s$ be the law of $Y_t/\sqrt{1+t}$ at $1+t=e^{2s}$. These laws follow the
Ornstein--Uhlenbeck flow $\partial_sq_s=\operatorname{div}(q_s\nabla\log(q_s/\gamma))$, which moves mass with
velocity $-\nabla\log(q_s/\gamma)$. Its norm in $L^2(q_s)$ is $\sqrt{1+t}\,\|\nabla\log(p_t/\gamma_t)\|_{2,p_t}$, and
$\dd s=\dd t/(2(1+t))$. The length of the curve bounds $W_2$ \citep[Theorem~8.3.1]{agsbook}, and $q_s\to\gamma$ in $W_2$, so
\[
 W_2(p,\gamma)\le\frac12\int_0^\infty\frac{\|\nabla\log(p_t/\gamma_t)\|_{2,p_t}}{\sqrt{1+t}}\dd t
 \le\frac12\sqrt{\frac dm}\int_0^\infty(1+t/2)^{-m-1}\dd t=\frac1m\sqrt{\frac dm}.
\]
\end{proof}

%% file: necessary.tex
\section{Smooth subgaussian laws without the covariance condition}\label{app:necessary}
We prove Theorem~\ref{thm:necessary}.

\paragraph{The tail condition.} The bound $\E_pe^{h\cdot X}\le K_0e^{K_0\|h\|^2}$ in the theorem is stated without centering and with a
prefactor. By Jensen's inequality it bounds $h\cdot\E_pX$ by $\log K_0+K_0\|h\|^2$, so the mean has norm $O(1)$, and the condition is
equivalent up to constants to an $O(1)$ subgaussian norm of every one-dimensional marginal around the mean. This is the tail
property that Lemma~\ref{lem:T-hess}(1) gives on $\Tclass_d(K)$, so the family below differs from the class only in condition (ii).

\paragraph{Which condition fails.} Every $p\in\mathcal A_d$ satisfies condition (i) of $\Tclass_d(K)$ with $K=K_0$, as shown below. Hence
for every fixed $K$ and all large $d$, condition (ii) with constant $K'=\max(K,K_0)$, and so with $K$, fails for some member of $\mathcal A_d$. Otherwise
$\mathcal A_d\subseteq\Tclass_d(K')$, and Theorem~\ref{thm:estimator} for $\Tclass_d(K')$, run with a constant $m=m(K')$ so large that $C_{K'} d/m^3\le c\,d$, would reach
expected $W_2^2$ error $c\,d$ with $\exp(C_{K'}m\log(2+d/m))=d^{O_K(1)}$ samples, against part 1 of the theorem. Heuristically, a linear
tilt toward one of the bumps below can balance the Gaussian part against that bump. The tilted law then has two pieces at distance
of order $\sqrt d$, and its covariance in that direction is of order $d$.

\paragraph{Centers.} Let $k=\lfloor d/2\rfloor$ and $M=2^k$. A uniformly random $k$-dimensional subspace $\mathcal C\subset\mathbb F_2^d$ contains a given nonzero word with
probability $(2^k-1)/(2^d-1)$. There are at most $2^{0.47d}$ words of weight at most $0.1d$, so with probability tending to one $\mathcal C$ contains none of them
except zero. The same holds for the dual code $\mathcal C^\perp$, a uniform subspace of dimension $d-k\le\frac d2+1$. Fix such a $\mathcal C$ and let $c_1,\ldots,c_M\in\{-1,1\}^d$ be the
vectors $((-1)^{w_j})_j$, $w\in\mathcal C$. Then $\|c_i\|=\sqrt d$ and $\|c_i-c_j\|\ge2\sqrt{0.1d}>0.63\sqrt d$ for $i\ne j$.

\paragraph{Bumps.} Let $r=0.15$ and $\mathsf H(z)=8d\,(1-\|z\|^2/(r^2d))_+^3$. It is $C^2$, supported in $\|z\|\le r\sqrt d$, and
$\|\nabla^2\mathsf H\|_{\op}\le48/r^2$. For $0\le\theta\le1$ the number
$w(\theta)=\int\gamma(x)(e^{\theta\mathsf H(x-c_i)}-1)\dd x$ does not depend on $i$ and increases continuously from $0$. On $\|z\|\le\frac r2\sqrt d$ we have $\mathsf H\ge8d(3/4)^3$ and
$\|c_i+z\|\le(1+\frac r2)\sqrt d$. The volume of this ball is $(2\pi e/d)^{d/2}(r\sqrt d/2)^d$ up to a polynomial factor in $d$, so
\[
 \log(1+w(1))\ge d\Bigl(8\bigl(\tfrac34\bigr)^3-\tfrac12\bigl(1+\tfrac r2\bigr)^2+\tfrac12\log\frac{e\,r^2}4\Bigr)-O(\log d)\ge0.7d-O(\log d).
\]
Hence there is $\theta$ with $w(\theta)=2/M$. Fix it and put $\beta_i(x)=\gamma(x)(e^{\theta\mathsf H(x-c_i)}-1)$, a measure of mass $2/M$.

\paragraph{The family.} Group the indices in $M/2$ pairs. For each $S$ containing exactly one index of every pair let
\[
 p_S=\tfrac12\gamma+\tfrac12\sum_{i\in S}\beta_i .
\]
It has mass $\frac12+\frac12\cdot\frac M2\cdot\frac2M=1$. The supports of the $\beta_i$ are disjoint, so $-\log p_S(x)=\frac12\|x\|^2-\theta\sum_{i\in S}\mathsf
H(x-c_i)+\mathrm{const}$ and $\|\nabla^2\log p_S\|_{\op}\le1+48/r^2$.

\paragraph{Tails.} Let $h\in\R^d$. Under the normalized $\beta_i$ write $x=c_i+z$. The density of $z$ is proportional to $e^{-c_i\cdot z}g(\|z\|)$ with
$g\ge0$ supported on $[0,r\sqrt d]$. Put $G(u)=\log\int e^{\sqrt u\,z_1}g(\|z\|)\dd z$. By rotation invariance,
\[
 \frac M2\int e^{h\cdot x}\dd\beta_i=\exp\bigl(\zeta+G(\|h\|^2+d-2\zeta)-G(d)\bigr),\qquad\zeta=h\cdot c_i .
\]
On a sphere of radius $\varrho$ the mean of $z_1$ under the tilt $e^{\kappa z_1}$ is between $0$ and $\kappa\varrho^2/d$. (With $\Sigma_d(s)=\E e^{sU_1}$ for $U$ uniform on the unit sphere,
$\Sigma_d'(s)=\frac sd\Sigma_{d+2}(s)\le\frac sd\Sigma_d(s)$ by comparing power series.) Averaging over radii, $0\le G'(u)\le r^2/2$. So the exponent is at most
$\frac{r^2}2\|h\|^2+\zeta$ if $\zeta\ge0$ and at most $\frac{r^2}2\|h\|^2+(1-r^2)\zeta$ if $\zeta<0$. With $\Phi(h)=\frac1M\sum_{i=1}^Me^{h\cdot c_i}$,
\[
 \E_{p_S}e^{h\cdot X}\le\tfrac12e^{\|h\|^2/2}+\frac1M\sum_{i=1}^M\frac M2\int e^{h\cdot x}\dd\beta_i
 \le\tfrac12e^{\|h\|^2/2}+e^{r^2\|h\|^2/2}\bigl(\Phi(h)+\Phi((1-r^2)h)\bigr).
\]
It remains to bound $\Phi$. Expanding $e^{\pm h_j}=\cosh h_j(1\pm\tanh h_j)$ and averaging characters over the code,
\[
 \Phi(h)=\prod_j\cosh h_j\sum_{u\in\mathcal C^\perp}\prod_{j\in u}\tanh h_j .
\]
A nonzero $u\in\mathcal C^\perp$ has at least $0.1d$ elements, and $\prod_{j\in u}|h_j|\le(\|h\|^2/|u|)^{|u|/2}$ by the arithmetic-geometric mean inequality. If
$\|h\|^2\le2^{-20}\cdot0.1d$ this is at most $2^{-d}$. As $|\mathcal C^\perp|\le2^{d/2+1}$, the sum is at most $3$ and $\Phi(h)\le3e^{\|h\|^2/2}$. For larger $h$,
$\Phi(h)\le e^{\|h\|\sqrt d}\le e^{C\|h\|^2}$.

\paragraph{Learning the law.} Let $B_i,B_i',B_i''$ be the balls around $c_i$ of radii $0.15\sqrt d$, $0.2\sqrt d$, $0.25\sqrt d$. The balls $B_i''$ are disjoint. On $B_i''$ we have
$\|x\|\ge\frac34\sqrt d$, so
\[
 \log\bigl(M\gamma(B_i'')\bigr)\le d\Bigl(\tfrac12\log2+\tfrac12\log\tfrac e{16}-\tfrac9{32}\Bigr)+O(\log d)\le-0.8d+O(\log d).
\]
Thus $p_S(B_i)\ge1/M$ for $i\in S$, and $p_S(B_i'')=\frac12\gamma(B_i'')\le\frac1{8M}$ for $i\notin S$ and large $d$.

Let $S$ be uniform and let the estimator see $n\le M/2$ samples, together with the information which component $\gamma$ or $\beta_i$ each came from. A
given pair is never selected with probability at least $1-n/M\ge\frac12$, and then its choice is a fair coin given all the data. Given the output $\widehat P$, guess in each pair
the index with the larger $\widehat P(B_i')$. The expected number $e$ of wrong guesses is at least $\frac M2\cdot\frac12\cdot\frac12=\frac M8$.

Consider a wrongly guessed pair with $i\in S$, $i'\notin S$ and $\widehat P(B'_{i'})\ge\widehat P(B'_i)$. For TV, $|p_S-\widehat P|(B_i'\cup B_{i'}')\ge p_S(B_i')-p_S(B_{i'}')\ge\frac7{8M}$, so
$\TV\ge\frac{7e}{16M}$, with expectation at least $\frac7{128}>\frac1{20}$. For $W_2$ take any coupling of $p_S$ and $\widehat P$. Either $\widehat P(B_i')\le\frac1{2M}$,
and then mass at least $\frac1{2M}$ starts in $B_i$ and ends outside $B_i'$. Or $\widehat P(B'_{i'})\ge\frac1{2M}$, and then mass at least $\frac1{2M}-\frac1{8M}$ ends in $B'_{i'}$ and starts outside $B''_{i'}$. In both cases
mass at least $\frac3{8M}$ moves a distance at least $0.05\sqrt d$. Over different pairs each unit of mass is counted at most twice, so $\E W_2^2(\widehat P,p_S)\ge\frac12\cdot\frac M8\cdot\frac3{8M}\cdot0.0025d$.
Both bounds hold on average over $S$, hence for some $S$, whenever $n\le M/2$.

\paragraph{The score.} Put $s_*(x)=-x+\theta\sum_{i=1}^M\nabla\mathsf H(x-c_i)$. It differs from $\nabla\log p_S$ only on the balls $B_i$ with $i\notin S$, by at most $\|\nabla\mathsf
H\|\le C\sqrt d$, and there $p_S=\frac12\gamma$. So the squared error is at most $Cd\,M\max_i\gamma(B_i)\le e^{-cd}$. \qed

%% file: decay.tex
\section{Polynomial approximation under Gaussian smoothing}
\label{app:decay}
\paragraph{Polynomial approximation and prior work.}
The Gaussian rate of polynomial approximation for strongly
log-concave measures using the heat semigroup was announced by
\citet{biz26}, in a talk on joint work with Klartag. The Gaussian observation argument below
was outlined by \citet[footnote~7]{cgmv}, who explain how to
combine the large-noise behavior of conditional expectations with
the heat-flow analysis of \citet{kp}, who prove that the spectrum of the Laplace operator of a log-concave law is monotone along the heat flow. See also
\citet[Proposition~A.1]{lmv} for a formulation of the announcement
for Gaussian smoothing of bounded functions. We give the details
of the Sobolev estimate we use, including constants, and claim no novelty for it. The proof below is complete and uses only the published
analysis of \citet{kp}; no proof in this paper depends on the
announced work.

\begin{theorem}[Polynomial approximation under a curvature lower bound]
\label{thm:heat-jackson}
Let $\mu=e^{-V}\dd x$ be a probability law on $\R^d$ with
$V\in C^2$ and $\nabla^2V\succeq\alpha I$, $\alpha>0$.
Let $\Pi_m$ be the $L^2(\mu)$ projection onto polynomials of total
degree at most $m\ge0$. For $f\in H^1(\mu)$,
\[
 \|f-\Pi_m f\|_{2,\mu}^2
 \le \frac{4(m+1)}{\alpha(m+2)^2}
       \int\|\nabla f\|^2\dd\mu .
\]
If $\Pi_m f=0$, the coefficient can be replaced by
$1/(\alpha(m+1))$, sharp already for a Gaussian.
\end{theorem}

\paragraph{Idea of the proof.}
Observe $X\sim\mu$ through additive Gaussian noise of variance $t$.
For a function orthogonal to degree $m$ and below, the squared norm
of its conditional mean is $O(t^{-m-1})$ at large $t$, by cancellation
of the first $m+1$ terms of an exponential series. Curvature makes
the logarithm of this norm convex in $\log(1+\alpha t)$.
Consequently the same power law, with constant one for a unit
vector, holds at every noise level. Integrating the change of a
conditional inner product gives the approximation bound.

\begin{proof}[Proof of Theorem~\ref{thm:heat-jackson}]
Take $X\sim\mu$ and an independent $Z\sim\gamma$. Write
$Y_t=X+\sqrt t Z$, $\mu_t=\mathcal L(Y_t)$,
$f_t(y)=\E[f(X)\mid Y_t=y]$, and put
\[
 u_f(t)=\int f_t^2\dd\mu_t,\qquad
 D_f(t)=\int\|\nabla f_t\|^2\dd\mu_t,\qquad a(t)=1+\alpha t.
\]
A posterior law $\mu(\,\cdot\mid Y_t=y)$ has potential
$V(x)+\|y-x\|^2/(2t)$ up to a constant. By the strongly log-concave
Poincar\'e inequality its Poincar\'e constant is at most $t/a(t)$.
Writing $\rho_t=e^{-V_t}$ for the density of $\mu_t$,
Gaussian differentiation gives
\[
 \nabla^2 V_t(y)=t^{-1}I-t^{-2}\operatorname{Cov}(X\mid Y_t=y)
 \succeq \alpha a(t)^{-1}I,\qquad
 \nabla f_t(y)=t^{-1}\operatorname{Cov}(X,f(X)\mid Y_t=y).
\]
Apply Cauchy--Schwarz and posterior Poincar\'e to $f$ and to
an arbitrary unit projection of $X$. This gives
\begin{equation}\label{eq:heat-post}
 D_f(t)\le a(t)^{-2}D_f(0),\qquad
 u_f(0)-u_f(t)=\E\Var(f(X)\mid Y_t)\le t a(t)^{-1}D_f(0).
\end{equation}

\paragraph{A decay inequality.}
We show that $g\in L^2(\mu)$ with $\Pi_m g=0$ satisfies
\begin{equation}\label{eq:heat-decay}
 u_g(t)\le a(t)^{-m-1}u_g(0).
\end{equation}
First take nonzero $g\in C_c^\infty$. We use the heat identities
of \citet[Section~2]{kp}, retaining the curvature term in their
Rayleigh quotient argument. For $t>0$ and
$L_t=\Delta-\nabla V_t\cdot\nabla$,
\begin{align}
 u_g'&=-D_g,\nonumber\\
 u_g''&=\int\big[(L_tg_t)^2+
    \langle\nabla^2 V_t\,\nabla g_t,\nabla g_t\rangle\big]\dd\mu_t
 \ \ge\ (u_g')^2/u_g-(\alpha/a)u_g'.\label{eq:heat-frequency}
\end{align}
Indeed $\rho_t$ and $g_t\rho_t$ solve the heat equation with
generator $\Delta/2$, so $\partial_t g_t=\Delta g_t/2-
\nabla V_t\cdot\nabla g_t$. Differentiation and integration by
parts give $u_g'=-D_g$ and
$D_g'=-2\int(L_tg_t)^2\dd\mu_t+\int\|\nabla^2g_t\|_F^2\dd\mu_t$.
Use the integrated Bochner identity and
$D_g=-\int g_t L_tg_t\dd\mu_t$.
The denominator $u_g$ is positive by injectivity of Gaussian
convolution on finite signed measures.

For justification on a compact time interval in $(0,\infty)$,
$\rho_t$ has a uniform Gaussian upper envelope. The conditional
mean of $X$ grows at most linearly in $y$ since its derivative is
$t^{-1}\operatorname{Cov}(X\mid Y_t=y)$. Centered conditional
moments are uniformly bounded there. Indeed the same covariance
bound holds after any linear tilt of the posterior, so integrating
the second derivative of its log moment generating function gives
a subgaussian bound in each direction. Differentiating Gaussian
kernels and dividing by $\rho_t$ thus gives at most polynomial
growth of the derivatives used above, which justifies all operations.

It follows from \eqref{eq:heat-frequency} that
$R(t)=-a(t)u_g'(t)/u_g(t)$ is nonincreasing. To bound it from
below, translate so $\E X=0$, preserving the orthogonality.
The density of $Y_t/\sqrt t$ relative to $\gamma$ is
$B(y)=\E\exp(y\cdot X/\sqrt t-\|X\|^2/(2t))$,
at least $\exp(-\E\|X\|^2/(2t))$ by Jensen.
Let $N(y)$ denote the same expectation with an extra factor $g(X)$.
For an independent copy $X'$,
\[
 u_g(t)=\int N(y)^2 B(y)^{-1}\dd\gamma(y),\qquad
 \int N(y)^2\dd\gamma(y)=
 \E[g(X)g(X')\exp(X\cdot X'/t)] .
\]
Every Taylor term through order $m$ vanishes by orthogonality.
Compact support of $g$ bounds the remainder by $O(t^{-m-1})$
as $t\to\infty$. If $R(t_0)<\alpha(m+1)$ for any $t_0>0$,
integration for $t\ge t_0$ gives
$u_g(t)\ge u_g(t_0)(a(t)/a(t_0))^{-R(t_0)/\alpha}$,
contradicting this decay. Thus $R(t)\ge\alpha(m+1)$.
Integrate from zero using \eqref{eq:heat-post} to obtain
\eqref{eq:heat-decay}.

Smooth compactly supported functions orthogonal through degree
$m$ are dense in this $L^2$ orthogonal complement. To see this,
approximate in $L^2$ by smooth compactly supported functions,
then subtract linear combinations of fixed test functions with
invertible moment matrix. One may use the monomials times a common
nonnegative smooth bump positive on an open ball. The correction
coefficients tend to zero. Conditional expectation is an $L^2$
contraction, extending \eqref{eq:heat-decay} to the whole complement.
For $g$ in this complement and in $H^1$, combine the second
inequality in \eqref{eq:heat-post} with \eqref{eq:heat-decay},
divide by $t$ and take $t\downarrow0$ to obtain the sharper
Poincar\'e assertion. A Hermite polynomial of degree $m+1$
under $N(0,\alpha^{-1}I)$ gives equality.

\paragraph{From decay to approximation.}
Take $f,g\in C_c^\infty$ with $\Pi_m g=0$. Polarizing
$u'=-D$, then integrating from zero to infinity, gives
\[
 \langle f,g\rangle_\mu=
 \int_0^\infty\!\int\langle\nabla f_t,\nabla g_t\rangle
                       \dd\mu_t\dd t .
\]
The endpoint at zero follows from \eqref{eq:heat-post} and at
infinity from \eqref{eq:heat-decay} and contraction for $f_t$.
Set $w(t)=a(t)^{m/2}$. By \eqref{eq:heat-post},
\[
 \int_0^\infty D_f(t)/w(t)\dd t
 \le \frac{2D_f(0)}{\alpha(m+2)}.
\]
Integration by parts and \eqref{eq:heat-decay} give
\[
 \int_0^\infty w(t)D_g(t)\dd t
 =u_g(0)+\int_0^\infty w'(t)u_g(t)\dd t
 \le\frac{2(m+1)}{m+2}u_g(0).
\]
The product bounds $|\langle f,g\rangle_\mu|^2$ by weighted
Cauchy--Schwarz. Take the supremum over unit $g$ in the
orthogonal complement by the density argument above, then use
cutoff and mollification to pass from test functions to $H^1(\mu)$.
\end{proof}

%% file: projection.tex
\section{Polynomial approximation along the heat flow}
\label{app:heat-score}

Write $p_t$ for the law of $Y_t=X+B_t$, where $X\sim p\in\Pclass_d$
and $B$ is independent standard Brownian motion. Let
\[
 b_t=2+t,\qquad s_t=\nabla\log p_t,\qquad
 L_t=\Delta+s_t\cdot\nabla .
\]
Write $\Pi_{m,t}$ for componentwise orthogonal projection in $L^2(p_t)$
onto polynomials of total degree at most $m$, and put
$E_m(t)=\|s_t-\Pi_{m,t}s_t\|_{2,p_t}$.

\begin{lemma}[Curvature along the heat flow]\label{lem:curvature}
For $p\in\Pclass_d$ and $t\ge0$,
\[
 (2+t)^{-1}I\preceq-\nabla^2\log p_t\preceq(\tfrac12+t)^{-1}I .
\]
\end{lemma}
\begin{proof}
Let $t>0$ and let $\Sigma$ be the covariance of $X$ given $Y_t=y$. This posterior has
potential $V$ with $(\frac12+t^{-1})I\preceq\nabla^2V\preceq(2+t^{-1})I$. The Poincar\'e
inequality gives $\Sigma\preceq(\frac12+t^{-1})^{-1}I$. For a unit vector $e$, integration by
parts gives $\operatorname{Cov}(e\cdot X,e\cdot\nabla V)=1$ and
$\Var(e\cdot\nabla V)=\E[e^\top\nabla^2V\,e]\le2+t^{-1}$. By Cauchy--Schwarz,
$\Sigma\succeq(2+t^{-1})^{-1}I$. Insert both bounds in
$-\nabla^2\log p_t(y)=t^{-1}I-t^{-2}\Sigma$.
\end{proof}

We prove Lemma~\ref{lem:gain} on $\Pclass_d$. The estimate
$E_m(0)^2\le32d/m$ there is Theorem~\ref{thm:heat-jackson} with $\alpha=1/2$ applied to the components of
$s_0$, since $\|\nabla s_0\|_F^2\le4d$ and $8(m+1)/(m+2)^2\le8/m$.
The integrated bound and its version on a grid of step $h$, $h\sum_{j\ge1}E_m(jh)^2\le e^{(m-1)h/2}\,36d/m^2$, are proved as follows.

\begin{proof}[Proof of the integrated bounds]
The vector field
\[
 f_t(y)=y+b_t s_t(y)
\]
is the conditional expectation of $f_0(X)$ given $Y_t=y$.
Indeed $\E[X\mid Y_t=y]=y+t s_t(y)$ by Gaussian differentiation,
and $\E[s_0(X)\mid Y_t=y]=s_t(y)$ by integration by parts.
Consequently $f_u(Y_u)=\E[f_t(Y_t)\mid Y_u]$ for $u\ge t$.
This choice of $f_t$ absorbs the slowly varying linear part of the score.

Set $A(u)=\|L_u f_u\|_{2,p_u}$, applying the generator by component.
Summing the heat identities \eqref{eq:heat-frequency} over components gives
\[
 \int_0^\infty A(u)^2\dd u
 \le\int\|I+2\nabla^2\log p\|_F^2 p\dd x
 \le 9d .
\]
In detail, $-\frac{\dd}{\dd u}\int\|\nabla f_u\|_F^2 p_u\dd x
\ge A(u)^2$ since the curvature term is nonnegative.
Integrate first on compact subintervals of $(0,\infty)$ and use
\eqref{eq:heat-post} at the lower endpoint. The heat identities apply
since $f_0$ grows at most linearly and has bounded derivative.
The posterior moment bounds used to justify \eqref{eq:heat-frequency}
continue to give polynomial growth after inserting $f_0$.

Fix $t\ge0$. Let $g$ be a smooth compactly supported vector field
of unit norm in $L^2(p_t)$ orthogonal to the vector polynomials
through degree $m$. Write $g_u(Y_u)=\E[g(Y_t)\mid Y_u]$ for $u\ge t$.
By \eqref{eq:heat-decay} at base time $t$,
\[
 \|g_u\|_{2,p_u}\le (b_t/b_u)^{(m+1)/2}.
\]
Polarizing the first heat identity and integrating by parts in space gives
\[
 \frac{\dd}{\dd u}\langle f_u,g_u\rangle_{p_u}
 =\langle L_u f_u,g_u\rangle_{p_u}.
\]
The inner product tends to zero at infinity by the preceding decay
and contraction for $f_u$. It is continuous at the lower endpoint
by \eqref{eq:heat-post}. Since $m\ge1$ removes the linear term in
$f_t$, integration followed by duality yields
\[
 E_m(t)\le F(t):=\frac1{b_t}
 \int_t^\infty (b_t/b_u)^{(m+1)/2}A(u)\dd u .
\]
Here the compactly supported test fields suffice by the same finite
moment correction used in the proof of \eqref{eq:heat-decay}.

Cauchy--Schwarz, with
$\int_t^\infty (b_t/b_u)^{1+m/2}\dd u=2b_t/m$, gives
\[
 F(t)^2\le \frac{2}{m b_t}
 \int_t^\infty (b_t/b_u)^{m/2} A(u)^2\dd u .
\]
Integrating in $t$ and using
$\int_0^u (b_t/b_u)^{m/2}\dd t/b_t\le2/m$ proves
$\int F^2\le 4\int A^2/m^2\le36d/m^2$.
For $(j-1)h\le t\le jh$,
\[
 F(jh)\le (b_{jh}/b_t)^{(m-1)/2} F(t)
 \le e^{(m-1)h/4}F(t).
\]
Integrating this comparison squared proves the grid estimate.
\end{proof}

%% file: sampler.tex
\section{A finite reverse Gaussian chain}
\label{app:reverse-chain}

Take a point $a\in\R^d$, times $t_j=jh$ for $0\le j\le N$,
$T=Nh$, and score estimates $\widehat s_j$ at times $t_j$, $j\ge1$.
Start at $W_N\sim N(a,T I)$ and, for $j=N,\ldots,1$, set
\begin{equation}\label{eq:reverse-step}
 W_{j-1}=W_j+h\widehat s_j(W_j)+\sqrt h\,Z_j
\end{equation}
using fresh independent standard Gaussian vectors.
Write $\widehat P$ for the law of $W_0$ conditional on the entire
fitted procedure, including $a$ and all score estimates.
Only the fresh randomness in the chain is averaged in $\widehat P$.

\begin{lemma}\label{lem:reverse-kl}
For every fixed fitted procedure,
\[
 \KL(p\|\widehat P)
 \le \frac{\E_{X\sim p}\|X-a\|^2}{2T}
      +dh+\frac h2\sum_{j=1}^N\|s_{t_j}-\widehat s_j\|_{2,p_{t_j}}^2.
\]
\end{lemma}
\begin{proof}
Compare the joint law of the true heat observations in reverse time
to the law in \eqref{eq:reverse-step}. Data processing bounds the
terminal divergence by the joint divergence. Its initial term is at most
$\E\|X-a\|^2/(2T)$ by convexity applied to the Gaussian mixture $p_T$.

For one step from $t=t_j$ to $v=t-h$, the true reverse conditional
density at $x$ given $y$ is $p_v(x)\phi_h(y-x)/p_t(y)$,
where $\phi_h$ is the $N(0,hI)$ density. Compare this with
$\phi_h(x-y-h\widehat s_j(y))$. Since
$\E[Y_v-Y_t\mid Y_t]=h s_t(Y_t)$, the expected log ratio is
\[
 \mathcal H(p_t)-\mathcal H(p_v)-\frac h2 I(t)
 +\frac h2\|s_t-\widehat s_j\|_{2,p_t}^2,
\]
where $\mathcal H(p)=-\int p\log p\dd x$ and $I(t)=\|s_t\|_{2,p_t}^2$.
Differentiating the entropy by the heat equation and integrating by
parts gives $\mathcal H'(p_t)=I(t)/2$, where the derivative is in $t$.
This integrates down to zero since $p_t$ converges pointwise to $p$
and, on bounded time intervals, convolution preserves a Gaussian
upper envelope and a Gaussian lower envelope with modified constants.
The scores propagate by conditional expectation, so $I$ is nonincreasing.
The first three terms are thus at most $h(I(v)-I(t))/2$.
Summing by the chain rule and using
$I(0)=-\E_p\Delta\log p\le2d$ proves the claim.
\end{proof}

%% file: global.tex
\subsection{Polynomial regression with a linear sample bound}

We adapt the leave-one-out argument of \citet[Theorem~1]{mvz}
by controlling a Gaussian vector response outside a clipping ball.

\begin{lemma}\label{lem:clipped-score}
Let $\mathsf B=\binom{d+m}{d}$ and $n\ge \mathsf B+1$. Given $n$ independent
samples from $p$ and any $t>0$, one can fit a clipped vector
polynomial $\widehat s_t$ using polynomially many real arithmetic
operations, comparisons, square roots and scalar Gaussian draws
in $n,d,\mathsf B$, such that
\[
 \E_{\rm train}\|\widehat s_t-s_t\|_{2,p_t}^2
 \le E_m(t)^2 + C\frac{(d+\log n)\mathsf B}{nt}.
\]
The estimate takes values in the Euclidean ball of squared radius
$B^2=16(d+\lceil\log_2 n\rceil)/t$.
\end{lemma}

\begin{proof}
Generate independent pairs $Y_i=X_i+\sqrt t Z_i$,
$W_i=-Z_i/\sqrt t$ with independent standard Gaussian noises.
The conditional mean of $W_i$ given $Y_i$ is $s_t(Y_i)$ by
Gaussian differentiation. Fit ordinary least squares on all
monomials through degree $m$, with vector response $W_i$, then
project each prediction onto the ball of radius $B$. Use zero
if the design lacks full rank. This event has probability zero.
Indeed one can select $\mathsf B$ evaluation vectors spanning $\R^{\mathsf B}$
by linear independence of the monomials. The corresponding
determinant is a nonzero polynomial in the evaluation points,
which have a joint density.

Consider $n+1$ pairs. Let $M$ be their design matrix with rows
$u_i^\top$, and let $H=M(M^\top M)^{-1}M^\top$. Write
$\ell_i=H_{ii}$ and $R_i$ for the $i$th vector residual of the
full fit before clipping. If $\widetilde W_i$ is the prediction
at $Y_i$ with pair $i$ omitted, before clipping, then almost surely
\[
 W_i-\widetilde W_i=R_i/(1-\ell_i),\qquad 0\le\ell_i<1 .
\]
Indeed subtracting the two normal equations shows that the full
coefficient matrix minus the reduced one is
$(M^\top M)^{-1}u_i(W_i-\widetilde W_i)^\top$.
The deleted design still has full rank, so
$M^\top M-u_i u_i^\top$ is positive definite.

Let $L_i$ be the squared loss at the omitted pair after clipping.
On $\|W_i\|\le B$, projection cannot increase the loss, so
$(1-\ell_i)^2L_i\le\|R_i\|^2$ and $L_i\le4B^2$.
On its complement, $L_i\le4\|W_i\|^2$. Together these give
\[
 L_i\le\|R_i\|^2+8B^2\ell_i+
           4\|W_i\|^2\mathbf 1_{\{\|W_i\|>B\}}.
\]
The expected last term is at most $C d/(nt)$ by
$\E[\|Z_i\|^2e^{\|Z_i\|^2/4}]=d\,2^{1+d/2}$.
Sum over $i$ and use $\sum_i\ell_i=\mathsf B$. The full training
sum of squared residuals is no larger than the training loss
of $\Pi_{m,t}s_t$. By exchangeability the expected average
deleted loss equals the prediction risk against an independent
response after training on $n$ pairs. Subtracting the common
noise floor $\E\|W_i-s_t(Y_i)\|^2$ from the two population
risks proves the result.
\end{proof}

On the mesh $t_j=jh$, $1\le j\le N$, the same $n$ inputs may
be used for all fits. The expected weighted sum of squared score
errors, with weights $h$, is at most
\[
 h\sum_{j=1}^N E_m(t_j)^2+
 C\frac{(d+\log n)\mathsf B\log(2N)}{n}.
\]
Only the marginal training law at each requested time was used.

\section{Learning a sampler from independent observations}
\label{app:sample-sampler}

\begin{theorem}\label{thm:arithmetic-sampler}
Let $p\in\Pclass_d$, $0<\eps<1$, and $0<\delta<1$.
Set $A=128$ and
\[
 m=\lceil A\sqrt d/\eps\rceil,\quad \mathsf B=\binom{d+m}{d},\quad
 \ell=\lceil\log_2(2d/\eps)\rceil,\qquad R=d\ell^2/\eps^2 .
\]
A learner using $O(\mathsf BR)$ independent samples returns a sampler
whose conditional law $\widehat P$ satisfies
$\E\KL(p\|\widehat P)\le\eps^2$.
With $O(\mathsf BR\log(2/\delta))$ samples a learner achieves
$\KL(p\|\widehat P)\le\eps^2$ with probability at least $1-\delta$.
Each procedure takes at most
$\mathsf B^3\operatorname{poly}(d/\eps,\log(2/\delta))$
real arithmetic operations for fitting and for one fresh draw.
We count comparisons, square roots and independent standard Gaussian
draws at unit cost. These bounds make no claim about bit complexity.
\end{theorem}

In particular, the expected or high-probability guarantees hold for
$\TV$ and $H$ at accuracy $\eps$ by $\TV\le H\le\sqrt{\KL}$.
For $\eps\sqrt d\ge1$,
\[
 \log \mathsf B=O\left(\frac{\sqrt d}{\eps}
                         \log(1+\eps\sqrt d)\right).
\]
Thus the time bound at fixed confidence has the same order on
the logarithmic scale as the sample bound in this regime.

\begin{proof}
Take $T=A d/\eps^2$, $N=\lceil T^2\rceil$, $h=T/N$, and $t_j=jh$.
Then $(m-1)h\le1$, $dh\le\eps^2/A$ and $\log(2N)\le C\ell$.
Let $\mu=\E_p X$. For an anchor $a$ and a list of score estimates
$S=(\widehat s_j)_{1\le j\le N}$ put
\[
 Q(a,S)=\frac{\|a-\mu\|^2}{2T}
   +\frac h2\sum_{j=1}^N\|\widehat s_j-s_{t_j}\|_{2,p_{t_j}}^2 .
\]
Since $\E_p\|X-\mu\|^2\le2d$ by Poincar\'e,
Lemma~\ref{lem:reverse-kl} gives the deterministic bound
\[
 \KL(p\|\widehat P)\le 2\eps^2/A+Q(a,S).
\]

\paragraph{One fit.}
Use $n=\lceil C_0\mathsf BR\rceil$ independent observations with $C_0\ge2$
a sufficiently large absolute constant. Take the first observation
as $a$ and at each $t_j$ use Lemma~\ref{lem:clipped-score} on all
$n$ observations with fresh Gaussian noise. The same data may be
used throughout because $Q$ is a sum of marginal risks.
The regression and grid bounds yield
\begin{align*}
 \E Q(a,S)
 &\le d/T+18e^{1/2}d/m^2
       +C(d+\log n)\frac{\mathsf B}{n}\sum_{j=1}^N\frac1j\\
 &\le \left(\frac1A+\frac{18e^{1/2}}{A^2}
       +C'\frac{1+\log C_0}{C_0}\right)\eps^2
 \le \eps^2/32 .
\end{align*}
Indeed $\log \mathsf B\le d\log(e(1+m/d))\le C d\ell$ and
$\log R\le C\ell$. This proves the expectation guarantee.

\paragraph{Confidence by coordinatewise medians.}
Form $K=72\lceil\log_2(2/\delta)\rceil+1$ independent fits
$(a_k,S_k)$ using disjoint samples and independent training noises.
Use the coordinatewise median of the anchors for $a_*$.
At each time and input use the coordinatewise median of the $K$
fitted predictions for $S_*$. These functions are fixed before
the fresh chain is drawn.

Let $G=\{k:Q(a_k,S_k)\le\eps^2/8\}$. Each index belongs to $G$
with probability at least $3/4$ by Markov's inequality.
By Hoeffding's inequality, $|G|\ge2K/3$ except with probability
at most $e^{-K/72}\le\delta$. On this event, for any scalar target
$z$ and values $v_1,\ldots,v_K$ with median $v_*$,
\[
 \bigl(|G|-(K-1)/2\bigr)|v_*-z|^2
 \le\sum_{k\in G}|v_k-z|^2 .
\]
Indeed at least $(K+1)/2$ values are at least the median and
at least as many are at most the median. Use the former group
if $v_*\ge z$ and the latter otherwise.
Apply this inequality to the anchor coordinates and pointwise to
the score coordinates, then integrate and sum. This gives
\[
 Q(a_*,S_*)\le
 \frac{\sum_{k\in G}Q(a_k,S_k)}{|G|-(K-1)/2}
 \le 4\cdot\eps^2/8 .
\]
The deterministic divergence bound proves the confidence guarantee.

\paragraph{Arithmetic cost.}
For each fit and time, generating the monomials recursively and
solving the least squares problem costs
$O(n\mathsf B^2+\mathsf B^3+nd\mathsf B)$ operations by dense linear algebra, since $d\le \mathsf B$.
Evaluation of one clipped prediction costs $O(d\mathsf B)$.
Taking the medians by sorting costs $O(dK\log(2K))$ per queried
input and time, and once for the anchor. The integer logarithms
can be found by doubling. These bounds and the polynomial grid
size give the stated cost.
\end{proof}

%% file: score-upper.tex
\section{Upper bound for estimating the score}\label{app:clean-score}

\begin{theorem}[Score upper bound]\label{thm:clean-upper}
There is an absolute constant $C$ such that for $d\ge2$,
$0<\delta^2\le d$ and $m=d/\delta^2$,
\[
 \log N_{\rm sc}(\Pclass_d,\delta)\le
 \begin{cases}
 C\,m\log(1+d/m)&(1\le m\le d),\\
 C\,d\log(em/d)+C\log d&(m\ge d).
 \end{cases}
\]
The estimator uses a number of real arithmetic operations polynomial in
the bound on the sample size, for fitting and for each evaluation.
\end{theorem}
\begin{proof}
Put $v=\delta^2$, $M=\lceil Ad/v\rceil$ for a large absolute integer $A$,
and $t=1/M$. Fit $s_t$ by Lemma~\ref{lem:clipped-score} with degree $M$.
Draw one standard Gaussian vector $Z$, store it, and return the field
$\widehat s(x)=\widehat s_t(x+\sqrt t\,Z)$.

Let $X\sim p$ be an independent test point and $Y=X+\sqrt t\,Z$.
Conditionally on the fit, $Z$ is independent of $X$, so averaging over
the stored vector gives $Y$ the law $p_t$. Differentiating the
convolution gives $s_t(Y)=\E[s_0(X)\mid Y]$, so the cross term vanishes
and
\begin{equation}\label{eq:clean-shift}
 \E\|\widehat s(X)-s_0(X)\|^2
 =\E\|\widehat s_t(Y)-s_t(Y)\|^2+\E\|s_0(X)-s_t(Y)\|^2 .
\end{equation}
Conditional expectation is the best predictor given $Y$ and $s_0$ is
$2$-Lipschitz, so the last term is at most
$\E\|s_0(X)-s_0(Y)\|^2\le4dt=4d/M$.

For the approximation error, Lemma~\ref{lem:curvature} shows that $p_t$ has
curvature at least $1/3$ and $0\preceq-\nabla s_t\preceq2I$. Theorem~\ref{thm:heat-jackson}
gives $E_M(t)^2\le12\cdot4d/M$. The regression term is at most
$C(d+\log n)\mathsf BM/n$ with $\mathsf B=\binom{d+M}d$. Since $\log \mathsf B\le Cd\log(eM)$,
the choice $n=\lceil C'\mathsf B\,d\,M^3\rceil$ makes it at most $d/M$ for large
absolute $C'$. All three terms are $O(d/M)$, and a large $A$ makes the
risk at most $v$.

It remains to bound $\log n$. We have $\log \mathsf B\le M\log(e(1+d/M))$ and
$\log \mathsf B\le d\log(e(1+M/d))$. If $m\le d$ use the first, with
$M\le(A+1)m$. The factor $dM^3$ adds at most $4\log((A+1)d)$, and
$m\log(1+d/m)\ge\log(1+d)$ by concavity of the logarithm.
If $m\ge d$ use the second, and
$\log(dM^3)\le C(\log d+\log(em/d))$.
\end{proof}

%% file: explicit-class.tex
\section{Explicit algorithms for TV and for the clean score on $\Tclass_d(K)$}\label{app:explicit-T}
We extend Lemma~\ref{lem:gain} and the TV and score algorithms of Section~\ref{sec:sampler} from $\Pclass_d$ to $\Tclass_d(K)$. The constants $L$ and $\Gamma$ are those of Appendix~\ref{app:class}.
Let $E_m(t)$ be the distance in $L^2(p_t)$ from $s_t$ to vector polynomials of degree at most $m$.

\begin{lemma}\label{lem:approx-T}
Let $p\in\Tclass_d(K)$, $\mathsf M=e^L$ and $m+1\ge4\mathsf M$. For $t\ge0$ and $h>0$,
\[
 E_m(t)^2\le\frac{\mathsf M^2(1+K)^2d}{m+1},\qquad
 h\sum_{j\ge1}E_m(jh)^2\le e^{(m+1)h}\,\frac{8\mathsf M^3(1+K)^2d}{(m+1)^2}.
\]
\end{lemma}
\begin{proof}
Let $\kappa_t=\frac1{1+t}-\frac L{(1+t)^2}$, so $H_t\succeq\kappa_tI$ and $\exp\int_t^u\kappa\ge\frac{1+u}{\mathsf M(1+t)}$ for $u\ge t$. Let $\mathcal L_t=\Delta+s_t\cdot\nabla$.

\emph{Decay.} Fix $t\ge0$ and a smooth compactly supported $g$ orthogonal in $L^2(p_t)$ to polynomials of degree at most $m$. For $u\ge t$ let $g_u(y)=\E[g(Y_t)\mid Y_u=y]$ along Brownian
paths and $U(u)=\|g_u\|^2_{2,p_u}$, $\mathcal D(u)=\|\nabla g_u\|_{2,p_u}^2$. As in Appendix~\ref{app:decay}, with the operations justified on $\Tclass_d(K)$ by items (a)--(c) of Appendix~\ref{app:class}, $\partial_ug_u=\frac12\Delta g_u+s_u\cdot\nabla g_u$, $U'=-\mathcal D$ and, by Bochner's identity,
\begin{equation}\label{eq:T-bochner}
 -\mathcal D'=\E_{p_u}\bigl[(\mathcal L_ug_u)^2+\nabla g_u^\top H_u\nabla g_u\bigr].
\end{equation}
Since $\mathcal D=-\E_{p_u}[g_u\mathcal L_ug_u]$, Cauchy--Schwarz gives $U''\ge(U')^2/U+\kappa_u\mathcal D$. So $\varphi=-U'/U$ satisfies $\varphi'\le-\kappa_u\varphi$, and
$\varphi(v)\le\mathsf M\varphi(u)\frac{1+u}{1+v}$ for $v\ge u$. Integrating $-U'/U=\varphi$ from $u$ to $u'$,
\[
 U(u')\ge U(u)\Bigl(\frac{1+u'}{1+u}\Bigr)^{-\mathsf M(1+u)\varphi(u)} .
\]
On the other hand $U(u')=O((u')^{-m-1})$, because the first $m+1$ terms of the exponential series in
$\E[g(X_1)g(X_2)e^{X_1\cdot X_2/(u'-t)}]$, with $X_1,X_2\sim p_t$ independent, vanish by orthogonality, and the density of $Y_{u'}$ relative to $N(0,(u'-t)I)$ is bounded below by Jensen's inequality, after translating so that $\E Y_t=0$, which preserves orthogonality to polynomials. So
$\mathsf M(1+u)\varphi(u)\ge m+1$ for all $u>t$ and
\begin{equation}\label{eq:T-decay}
 \|g_u\|_{2,p_u}\le\Bigl(\frac{1+t}{1+u}\Bigr)^{k/2}\|g\|_{2,p_t},\qquad k=\frac{m+1}{\mathsf M}\ge4 .
\end{equation}

\emph{Total change.} Let $f_t(y)=y+(1+t)s_t(y)=\E[X+s_0(X)\mid Y_t=y]$, using $\E[X\mid Y_t=y]=y+ts_t(y)$. Then \eqref{eq:T-bochner} holds for each component of $f$. With
$\mathcal A(t)=\|\mathcal L_tf_t\|_{2,p_t}$ and $F(t)=\E_{p_t}\|\nabla f_t\|_F^2$ it gives $-F'\ge\mathcal A^2+\kappa_tF$. Since $\nabla f_t\to\nabla f_0$ boundedly as $t\downarrow0$,
$F(0)\le(1+K)^2d$. Multiplying by $\exp\int_0^t\kappa$ and integrating,
\[
 \int_0^\infty(1+t)\mathcal A(t)^2\dd t\le\mathsf M(1+K)^2d=:\mathsf S .
\]
(Convergence of $\nabla f_t=I-(1+t)H_t$ holds because $-H_t(y)=\E[\nabla^2\log p(X)\mid Y_t=y]+\Cov(s_0(X)\mid Y_t=y)$ and the posterior concentrates at $y$.)

\emph{Combination.} Let $g$ be a vector field as above with unit norm. The inner product $\langle f_u,g_u\rangle_{p_u}$ has derivative $-\E\langle\nabla f_u,\nabla
g_u\rangle=\langle\mathcal L_uf_u,g_u\rangle_{p_u}$ and tends to zero at infinity. Since $m\ge1$, $\langle s_t,g\rangle=\langle f_t,g\rangle/(1+t)$. Compactly supported tests suffice by the finite moment correction in the proof of Theorem~\ref{thm:heat-jackson}. So
\[
 E_m(t)\le\Psi(t):=\frac1{1+t}\int_t^\infty\Bigl(\frac{1+t}{1+u}\Bigr)^{k/2}\mathcal A(u)\dd u .
\]
Cauchy--Schwarz with weight $1+u$ gives $\Psi(t)^2\le\frac1{(1+t)^2}\cdot\frac1k\cdot\mathsf S$, the first claim. Splitting the power instead,
\[
 \Psi(t)^2\le\frac1{(1+t)^2}\cdot\frac2k\int_t^\infty\Bigl(\frac{1+t}{1+u}\Bigr)^{k/2}(1+u)\mathcal A(u)^2\dd u,\qquad
 \int_0^u\!\frac{(1+t)^{k/2-2}}{(1+u)^{k/2}}\dd t\le\frac{4}{k(1+u)},
\]
so $\int_0^\infty\Psi^2\le\frac8{k^2}\int\mathcal A^2\le\frac{8\mathsf S}{k^2}$. For $(j-1)h\le t\le jh$, $\Psi(jh)\le(\frac{1+jh}{1+t})^{k/2-1}\Psi(t)\le e^{kh/2}\Psi(t)$, which gives the grid bound.
\end{proof}

\begin{theorem}\label{thm:explicit-T}
Fix $K\ge1$. There is $C=C(K)$ with the following properties for all $d\ge2$ and $p\in\Tclass_d(K)$.
\begin{enumerate}
\item For $0<\eps<1$ the sampler of Figure~\ref{fig:train} with degree $m=\lceil C\sqrt d/\eps\rceil$, $T=Cd/\eps^2$, $\lceil T^2\rceil$ steps and
$n\le\binom{d+m}m\,(d/\eps)^C$ samples returns a law with $\E\KL(p\|\widehat P)\le\eps^2$.
\item For $0<\delta^2\le d$ regression at the single noise level $1/m$ with degree $m=\lceil Cd/\delta^2\rceil$ and $n\le\binom{d+m}m\,(dm)^C$ samples, followed by one stored Gaussian shift, estimates
$\nabla\log p$ to expected squared error $\delta^2$.
\end{enumerate}
The number of arithmetic operations is polynomial in $n$, $d$ and $1/\eps$, for fitting and for each draw or evaluation.
\end{theorem}
\begin{proof}
Two results are used. Lemma~\ref{lem:clipped-score} states that with $\mathsf B=\binom{d+m}d$ and $n>\mathsf B$ samples the clipped least-squares fit has expected squared error at most $E_m(t)^2+C(d+\log n)\mathsf B/(nt)$ in
$L^2(p_t)$. Its proof uses only Gaussian differentiation and holds for every law with finite second moment. The proof of Lemma~\ref{lem:reverse-kl} gives, before its last step,
\[
 \KL(p\|\widehat P)\le\frac{\E\|X-a\|^2}{2T}+\frac h2\E_p\|s_0\|^2+\frac h2\sum_j\|\widehat s_j-s_{jh}\|_{2,p_{jh}}^2 .
\]
That proof uses that $p$ has Gaussian upper and lower envelopes. The lower one follows from $\nabla^2\log p\succeq-K I$. For the upper one, $\nabla^2\log p\succeq-KI$ and averaging over $\pm z$ give
$p(y)\int_{\|z\|\le1}e^{-K\|z\|^2/2}\dd z\le\Pr(\|X-y\|\le1)$, which has Gaussian decay by Lemma~\ref{lem:T-hess}. Finally $\E_p\|s_0\|^2=-\E_p\Delta\log p\le Kd$.

1. With $a$ one sample, $\E\|X-a\|^2\le2Kd$. Here $h=T/\lceil T^2\rceil\le1/T$, so $mh\le2$ for $C\ge1$. The first two terms are at most $2Kd/T=2K\eps^2/C$. By Lemma~\ref{lem:approx-T} the approximation error is at most
$C_Kd/m^2\le C_K\eps^2/C^2$. The regression error sums to at most $C_K(d+\log n)\mathsf B\log(2T^2+2)/n$, which the stated $n$ makes at most $\eps^2/4$. Take $C$ large.

2. Let $t=1/m$, let $\widehat s$ be the fit at level $t$, and return $x\mapsto\widehat s(x+\sqrt t\,Z)$ for one stored $Z\sim\gamma$. With $Y=X+\sqrt t\,Z$, $s_t(Y)=\E[s_0(X)\mid Y]$, so the squared error is the regression error plus
$\E\|s_0(X)-s_t(Y)\|^2\le\E\|s_0(X)-s_0(Y)\|^2\le K^2d/m$. Lemma~\ref{lem:approx-T} bounds $E_m(t)^2$ by $C_Kd/m$, and the stated $n$ makes the remaining term at most $d/m$.
\end{proof}
Together with the lower bounds of Section~\ref{sec:results}, polynomial regression attains $d^{\Theta(\sqrt d)}$ for TV and $e^{\Theta(d)}$ for the score on $\Tclass_d(K)$, in samples and in arithmetic operations. We do not
extend the explicit $W_2$ sampler of Theorem~\ref{thm:filter-main}. On $\Tclass_d(K)$ the upper bounds for $W_2$ and for noisy scores come only from Theorem~\ref{thm:estimator}, which is a statement about samples.

\subsection{Integrated score error}\label{app:integrated}
\begin{proof}[Proof of Corollary~\ref{cor:integrated}]
Write $T=S\tau$, so $\tau\le1/d$ and $T\ge d$.

\emph{Lower bound.} Let $p\in\Pclass_d$ and suppose an estimator uses $n$ samples and returns fields with $\E\mathcal I_\tau(\widehat s)\le\delta^2$.
Draw one more sample $a$ and, for the fitted fields, let $\widehat P$ be the law of the output $W_0$ of the chain of
Appendix~\ref{app:reverse-chain} with $h=\tau$, $N=S$ and start $N(a,TI)$; it depends measurably on the data. By Lemma~\ref{lem:reverse-kl},
\[
 \KL(p\|\widehat P)\le\frac{\E_{X\sim p}\|X-a\|^2}{2T}+d\tau+\frac12\mathcal I_\tau(\widehat s).
\]
On $\Pclass_d$ the Brascamp--Lieb inequality gives $\Cov(p)\preceq2I$, so $\E\|X-a\|^2=2\tr\Cov(p)\le4d$ and the expected right side is at
most $\kappa=3+\delta^2/2$. The Bretagnolle--Huber inequality gives $\TV(\widehat P,p)\le(1-e^{-\KL(p\|\widehat P)})^{1/2}$, and this function of
$\KL$ is concave and increasing, so by Jensen's inequality $\E\TV(\widehat P,p)\le(1-e^{-\kappa})^{1/2}=:\eps_\delta<1$. Hence
$N_{\TV}(\Pclass_d,\eps_\delta)\le N_{\rm int}(\Pclass_d,\delta)+1$, and the TV lower bound of Theorem~\ref{thm:constant} on $\Pclass_d$, at the
fixed tolerance $\eps_\delta$, gives $\log N_{\rm int}(\Pclass_d,\delta)\ge c\sqrt d\log d$. As $\Pclass_d\subseteq\Tclass_d(2)\subseteq\Tclass_d(K)$, the
same holds for $\Tclass_d(K)$.

\emph{Upper bound.} Let $p\in\Tclass_d(K)$, $\mathsf M=e^L$ and $m=\lceil C_1\sqrt d/\delta\rceil$ with $C_1^2=16e\mathsf M^3(1+K)^2$. For large $d$,
$m+1\ge4\mathsf M$ and $(m+1)\tau\le(C_1\sqrt d/\delta+2)/d\le1$. At each level $j\tau$ fit $\widehat s_j$ by Lemma~\ref{lem:clipped-score} from
the same $n$ samples, with fresh noise; the expectation of $\mathcal I_\tau$ is the sum of the expectations of its terms, so the reuse is harmless.
By Lemma~\ref{lem:clipped-score} and Lemma~\ref{lem:approx-T} with $h=\tau$,
\[
 \E\mathcal I_\tau(\widehat s)\le\tau\sum_{j\ge1}E_m(j\tau)^2+\tau\sum_{j=1}^S\frac{C(d+\log n)\mathsf B}{nj\tau}
 \le\frac{8e\mathsf M^3(1+K)^2d}{(m+1)^2}+\frac{C(d+\log n)\mathsf B(1+\log S)}n ,
\]
with $\mathsf B=\binom{d+m}m$. The first term is at most $\delta^2/2$. Take $n=\lceil4C\mathsf Bd(1+\log S)/\delta^2\rceil$. Since
$\log\mathsf B\le m\log(e(1+d/m))\le C_\delta\sqrt d\log d$ and $\log(1+\log S)\le1+\sqrt d$, we have $\log n\le C'_\delta\sqrt d\log d\le d$ for large
$d$, so the second term is at most $2Cd\mathsf B(1+\log S)/n\le\delta^2/2$. Hence $\E\mathcal I_\tau(\widehat s)\le\delta^2$ with
$\log n\le C'_\delta\sqrt d\log d$, using a number of arithmetic operations polynomial in $n$, $d$ and $S$.
\end{proof}
The lower bound uses no property of the fields beyond measurability, and the chain runs to time $0$ with the last field at time $\tau$, so no
early stop is needed. The weight in $\mathcal I_\tau$ is the unit weight of Lemma~\ref{lem:reverse-kl}; under the noise-prediction weight $t$ the
lower bound above does not apply, and we do not treat it.

\paragraph{The threshold.} Lemma~\ref{lem:approx-T} needs $m+1\ge4e^L$, and $L=K(2K+1)^2$. For $K=2$ this is $m+1\ge4e^{50}$. The constant $C(K)$ in Theorem~\ref{thm:explicit-T} must be at least of this size, so these guarantees are asymptotic only.

%% file: packing.tex
\section{Lower bound for total variation}\label{app:packing}

All lower bounds rest on one packing of laws near $\gamma$. This appendix states it, proves it from estimates on random fields
(Appendices~\ref{app:field}--\ref{app:fine-pack}), and deduces the TV lower bounds of Theorem~\ref{thm:accuracy} for every $m\ge m_0$.

\begin{proposition}[Packing with prescribed moments]\label{prop:pack}
There are absolute constants $a_0,c_0,b_1,c,C>0$ with the following property.
Fix $0<\theta<1$. For $d\ge d_0(\theta)$, let $k\ge\theta\sqrt d$ be an integer and suppose $0<a\le a_0$ and $ak/\sqrt d\le c_0$. Put
\[
 \rho=\begin{cases}(2k/d)^{k/2},& k\le d/8,\\ (1+k/(2d))^{-d/2},& k>d/8.\end{cases}
\]
There are $M$ laws $p_i\in\Mclass_d(\lfloor b_1k\rfloor)$ with $\log M\ge c/\rho$,
\[
 \KL(p_i\|\gamma)\le Ca^2\quad\text{and}\quad\TV(p_i,p_j)\ge a/8\quad(i\ne j).
\]
If $k>d/8$, moreover $p_i\in\Mclass_d(k)$ and $\frac12\gamma\le p_i\le\frac32\gamma$.
\end{proposition}
Fano's inequality then requires $n\gtrsim\log M/a^2$ samples. For $k\le d/8$ this is $e^{\Omega(k\log(d/k))}$, and for $k>d/8$ it is
$(1+k/(2d))^{\Omega(d)}$.

\subsection{From a random field to a packing}

Take $h_G(x)=\langle G,\Phi(x)\rangle$, where $G$ is a vector of independent standard Gaussians and $\|\Phi(x)\|=1$, so that the field
has variance one at every point; for $k\le d/8$, $\Phi(x)=(x/\|x\|)^{\otimes k}$ away from zero, and for $k>d/8$, $\Phi$ is the periodic
feature map of Appendix~\ref{app:fine-pack}. Let $\sigma$ be the squared operator norm of the map $G\mapsto h_G$ into $L^2(\gamma)$.
Then $\sigma\le\rho$. For $k>d/8$ this is shown in Appendix~\ref{app:fine-pack}. For $k\le d/8$ the
covariance operator is this map times its adjoint, and its norm is at most
the largest absolute row integral of the covariance kernel, which is
\[
 \E|U_1|^k\le(\E U_1^{2k})^{1/2}\le(2k/d)^{k/2}=\rho
\]
for a uniform direction $U$. Here
$\E U_1^{2k}=\prod_{j=0}^{k-1}(2j+1)/(d+2j)$ by Gaussian polar coordinates.

For independent $G,G'$, the distance
$\|h_G-h_{G'}\|_{1,\gamma}$ has mean $2/\sqrt\pi$ by the
pointwise variances. It is $\sqrt{2\sigma}$-Lipschitz in the
joint vector by Cauchy--Schwarz. Gaussian concentration gives
\begin{equation}\label{eq:raw-separate}
 \Pr\{\|h_G-h_{G'}\|_{1,\gamma}<1/2\}
 \le e^{-c/\sigma}.
\end{equation}
This leaves considerable room to impose extra constraints.
In Appendices~\ref{app:field}--\ref{app:fine-pack} we construct
a coefficient event $E$ with $\log(1/\Pr(E))=o(1/\sigma)$.
For every $G\in E$ there is a density $p_G$ with the prescribed
moments and curvature whose ratio $w_G=p_G/\gamma$ satisfies
\begin{align}
 \|w_G-1\|_{2,\gamma}&\le Ca,\label{eq:chi}\\
 \|w_G-1-ah_G\|_{1,\gamma}&\le Ca^2+o(a).\label{eq:lin}
\end{align}
The remainders are uniform over the allowed $a,k$ for fixed
$\theta$ as $d$ grows.

Conditioning both vectors on $E$ multiplies the bound
in \eqref{eq:raw-separate} by at most $\Pr(E)^{-2}$.
It remains at most $e^{-c/(2\sigma)}$ for large $d$. A union
bound over pairs of independent conditional draws gives
$\log M\ge c'/\sigma\ge c'/\rho$ vectors with all raw distances at least
$1/2$. Choose a valid density for each of these finitely many
vectors. By \eqref{eq:lin} the resulting TV distances are
at least $a/8$ if $a_0$ is small enough. By \eqref{eq:chi}
the chi-square divergence to $\gamma$, hence also KL, is at
most $Ca^2$. This proves Proposition~\ref{prop:pack} given the
field estimates.

\subsection{From the packing to sample size}\label{app:from-packing}

We prove the TV lower bound of Theorem~\ref{thm:accuracy}, first for $m\le d$. Here
$\eps=\sqrt d/m$. Take $a=A_0\eps$ with $A_0$ a sufficiently large absolute constant and
$k=\lfloor\lambda m\rfloor$, where $0<\lambda<1/8$ and $A_0\lambda\le c_0$, so that
$ak/\sqrt d\le c_0$ and $k\le d/8$. Choose $m_0$ large enough that
$A_0/m_0\le a_0$. Since $\eps\le1$ we have $k\ge\lambda\sqrt d/2$ for large $d$, so
Proposition~\ref{prop:pack} applies with $\theta=\lambda/2$ and gives at least
$\lfloor bm\rfloor$ matched degrees for $b\le b_1\lambda/2$.

Choose a uniform label and draw $n$ samples from its law.
The nearest packing law to an estimator of
expected TV error at most $\eps$ identifies the label whenever
the error is less than $a/16$. Taking $A_0\ge 48$, the error
probability is at most $1/3$ by Markov's inequality.
For the uniform label $J$ and data $Y$, including any
independent random seed, Fano's inequality gives
\begin{align*}
 \tfrac23\log M-\log2
 &\le \mathsf I(J,Y)\\
 &\le\frac{n}{M}\sum_{i=1}^M\KL(p_i\|\gamma)
 \le Cna^2 .
\end{align*}
The average divergence of the product laws to
$\gamma^{\otimes n}$ equals the mutual information plus
the nonnegative divergence of their mixture to that reference.
Consequently
\[
 n\ge c\eps^{-2}/\rho.
\]
Since $k\le d/8$, $\log(1/\rho)=\frac k2\log(d/(2k))$ has order
$k\log(ed/k)$, hence order $m\log(1+d/m)$. Also $\eps\le1$. This proves the bound for $m\le d$.

\paragraph{High accuracy, $m\ge d$.} Let $b_\circ$ be the constant just used, and let $m_1=1/(4\lambda)$, so that $\lambda m\ge2\cdot d/8$
when $m\ge m_1d$.
\emph{If $d\le m\le m_1d$}, the tolerance $\eps=\sqrt d/m$ is at most the tolerance $1/\sqrt d$ at $m=d$, and the sample size cannot
decrease when the tolerance does. For $b\le b_\circ/m_1$ we have $\lfloor bm\rfloor\le\lfloor b_\circ d\rfloor$, so every class
$\mathcal C\supseteq\Mclass_d(\lfloor bm\rfloor)$ contains $\Mclass_d(\lfloor b_\circ d\rfloor)$, and the case $m=d$ gives
$\log N_{\TV}\ge cd\log2\ge c'd\log(1+m/d)$, since $m/d\le m_1$.
\emph{If $m\ge m_1d$}, take $a=A_0\eps$ and $k=\lfloor\lambda m\rfloor>d/8$ as before. Then $ak/\sqrt d\le A_0\lambda\le c_0$, and
$a\le A_0/(m_1\sqrt d)\le a_0$ for large $d$, so the second case of Proposition~\ref{prop:pack} applies and gives laws in
$\Mclass_d(k)\subseteq\Mclass_d(\lfloor bm\rfloor)$ for $b\le\lambda/2$. The Fano argument above is unchanged and gives, with
$k\ge\lambda m/2$,
\[
 n\ge c\eps^{-2}/\rho\ge c\,\frac{m^2}d\Bigl(1+\frac{\lambda m}{4d}\Bigr)^{d/2}.
\]
Since $m^2/d\ge d$ and $\log(1+\lambda x/4)\ge(\lambda/4)\log(1+x)$ for $x\ge0$, $\log N_{\TV}\ge c\,d\log(1+m/d)$. With
$b=\min(b_\circ/m_1,\lambda/2)$ this proves the TV lower bound of Theorem~\ref{thm:accuracy} for every $m\ge m_0\sqrt d$, since
$\log\binom{d+m}m$ is at most a constant times $m\log(1+d/m)$ for $m\le d$ and $d\log(1+m/d)$ for $m\ge d$.

\paragraph{Every fixed accuracy.}
For Theorem~\ref{thm:constant} we need every fixed $\eps<1$. Fix $\eps<\eta<1$.
Apply the proposition with fixed small $a>0$ and
$k=\lfloor\sqrt{d'}\rfloor$ in dimension $d'=\lfloor d/r\rfloor$.
TV separation bounds pairwise affinities by $1-ca^2$.
Replace each $p_i$ by $p_i^{\otimes r}$, with the same label on every block, times a
standard Gaussian on the remaining coordinates. Choose fixed $r$ large
enough that pairwise affinities become at most $(1-\eta)^2/2$.
The product preserves curvature and matches Gaussian moments
through degree $\lfloor b_\eps\sqrt d\rfloor$ for some
$b_\eps>0$ by factoring monomials. KL to the Gaussian is
$O_\eps(1)$ and $\log M\ge d^{\Omega_\eps(\sqrt d)}$.

Any proposed law is within loss $\eta$ of at most
$2/(1-\eta)^2$ labels. Its square root has inner product at
least $1-\eta$ with each such square root, using a common
dominating measure, by integrating the smaller density. The squared norm of the average of
$\ell$ such square roots is at most $1/\ell+(1-\eta)^2/2$,
proving the list size bound by Cauchy--Schwarz.

An estimator of expected loss at most $\eps$ gives a list
containing the true label with probability at least
$1-\eps/\eta$. Conditioning on success or failure bounds the
conditional entropy of the label given the data and seed by
$\log 2+\log(2/(1-\eta)^2)+(\eps/\eta)\log M$.
The same information bound now gives
$n\ge d^{\Omega_\eps(\sqrt d)}$.

%% file: fields.tex
\section{Local control and extension of random fields}\label{app:field}

Here and in Appendices~\ref{app:repair} and~\ref{app:fine-pack} the parameters are those of Proposition~\ref{prop:pack}.
The symbol $C$ denotes an absolute constant that may increase
from line to line, and similarly $c$ denotes a positive absolute
constant that may decrease. Constants with subscripts may
depend on the indicated fixed parameters. All limits as $d$
grows are uniform in $k,a$ under the stated restrictions for
fixed $\theta$. We will establish the coefficient event and
approximations \eqref{eq:chi}--\eqref{eq:lin} used in
Appendix~\ref{app:packing}. All events on which we condition
are imposed on the raw Gaussian fields. Once a coefficient
vector belongs to the event, its extension can be chosen
deterministically without requiring a measurable selection.

\subsection{A local Gaussian bound}

Consider a finite-dimensional field
$h_G(x)=\langle G,\Phi(x)\rangle$ with standard Gaussian
coefficient vector $G$. Let $s>0$ and take a ball of radius
$R=1/s$ centered at $x$. Suppose $\|\Phi\|=1$ and
\begin{equation}\label{eq:der}
 \|D^j\Phi(y)[v_1,\ldots,v_j]\|\le C s^j
 \quad (1\le j\le3,\ \|y-x\|\le R,\ \|v_i\|=1).
\end{equation}
Define
\[
 J_G(x)=\max\left\{|h_G(x)|,\ s^{-1}\|\nabla h_G(x)\|, s^{-2}\sup_{\|y-x\|\le R}\|\nabla^2 h_G(y)\|_{\op}\right\}.
\]
We claim that for absolute $u_0,c>0$ depending only on the
constant in \eqref{eq:der},
\begin{equation}\label{eq:local-field-tail}
 \Pr_G\{J_G(x)>u\sqrt d\}\le C e^{-cu^2d}\qquad(u\ge u_0).
\end{equation}
The value satisfies this bound by the scalar Gaussian tail.
For the gradient take a $1/4$-net of the unit sphere with
at most $9^d$ elements. The supremum over the net controls
the norm within a factor two, so the directional Gaussian
tails from \eqref{eq:der} suffice.

Fix one direction $v$ from the same net. The process
$Z_y=D^2 h_G(y)[v,v]$ on the ball has standard deviations
at most $Cs^2$ and increments with standard deviations at
most $Cs^3\|y-z\|$ by \eqref{eq:der}. For $j\ge1$ take a
$2^{-j}R$-net in the ball with at most $(1+2^{j+1})^d$
points, using $\{x\}$ at level zero. Assign each point
a nearest parent in the previous net. The increment on
each level-$j$ edge has standard deviation at most
$Cs^2 2^{-j}$. For $w$ sufficiently large, a union bound
over all net directions and all edges at that level gives
\[
 \Pr_G\{\text{some level-}j\text{ increment exceeds }
 w s^2 2^{-j}\sqrt{d(j+1)}\text{ in magnitude}\}
 \le e^{-c w^2 d(j+1)}.
\]
The same bound with $j=0$ applies to the value at $x$.
Sum over levels, telescope along the parent paths, and use
continuity. Since $\sum 2^{-j}\sqrt{j+1}$ is finite and
the direction net controls symmetric operator norms within
a factor two, this proves \eqref{eq:local-field-tail}
after rescaling $w$ by an absolute constant.

\subsection{Extension from the accepted points}

Fix $G$, a threshold $T\ge1$ and a nonempty set
$A\subseteq\{x:J_G(x)\le T\sqrt d\}$. Assume
$A$ is compact, or that $A$, $h_G$ and $\Phi$ are periodic with the same lattice of periods. We show that for any tolerance $\xi>0$ there
is a smooth extension up to error $\xi$ on $A$, satisfying
\begin{equation}\label{eq:ext}
 \sup_{x\in A}|H_G(x)-h_G(x)|\le\xi,\qquad
 \sup_{x\in\R^d}\|D^jH_G(x)\|_{\op}\le C_T\sqrt d\,s^j
 \quad(0\le j\le2).
\end{equation}
For $j=0$ the norm is absolute value. In the periodic case $H_G$ has the same periods.

We use a bounded variant of the convex-envelope construction
for extending first-order data in \citet{alm}.
Write $h=h_G$, $g_x=\nabla h(x)$ and $L=4T\sqrt d\,s^2$.
For every $x,y\in A$ we have
\begin{equation}\label{eq:jets}
 \|g_x-g_y\|\le L\|x-y\|,\qquad
 |h(x)-h(y)-g_y\cdot(x-y)|\le L\|x-y\|^2.
\end{equation}
For $\|x-y\|\le R$ use Taylor's theorem on the ball about $y$.
Otherwise use the value and gradient bounds together with
$s\|x-y\|>1$.

Let $l_x(z)=h(x)+g_x\cdot(z-x)$, $B'=4L$, and put
\begin{align*}
 D&=T\sqrt d+T^2 d s^2/(4B'),\\
 U(z)&=\min\{D,\inf_{x\in A}(l_x(z)+B'\|z-x\|^2)\},\\
 V(z)&=\max\{-D,\sup_{x\in A}(l_x(z)-B'\|z-x\|^2)\}.
\end{align*}
We have $V\le U$. Indeed by \eqref{eq:jets}
\[
 l_x(z)-l_y(z)\le L(\|x-y\|^2+\|x-y\|\|z-x\|)
 \le 4L(\|z-x\|^2+\|z-y\|^2).
\]
Completing the square verifies the bounds against the two
constant obstacles $\pm D$. In particular $V=U=h$ on $A$.

Let $F_0$ be the greatest convex minorant of $U+B'\|\cdot\|^2$.
Since $V+B'\|\cdot\|^2$ is convex, $H_0=F_0-B'\|\cdot\|^2$
lies between $V$ and $U$. The centered second differences of
$F_0$ with increment $z$ are between zero and $4B'\|z\|^2$.
For the upper bound, $U-B'\|\cdot\|^2$ is concave, so the
bound holds for $U+B'\|\cdot\|^2$. Represent $F_0(x)$ up
to arbitrary positive error by a finite convex combination
of values of this latter function at points with barycenter
$x$. Translating the points by $\pm z$ gives upper bounds
for $F_0(x\pm z)$, and taking the error to zero proves the
claim. Consequently $H_0$ is continuous, bounded by
$D=O_T(\sqrt d)$ in absolute value and has centered second
differences at most $2B'\|z\|^2$ in absolute value.

In the periodic case the two obstacles $U$ and $V$ are periodic. Translating
$U+B'\|\cdot\|^2$ by a period adds an affine function, and taking greatest convex minorants commutes with translations
and with adding affine functions, so $H_0$ is periodic.
Convolve $H_0$ with a nonnegative smooth unit-mass mollifier
of sufficiently small support to ensure error at most $\xi$
on $A$, using uniform continuity on compact sets, or periodicity.
The result $H_G$ remains bounded by $D$. Passing from the
second difference bounds to second derivatives gives
$\|\nabla^2H_G\|_{\op}\le2B'$ everywhere. Taylor's theorem
over a distance $1/s$ in any direction gives
$\|\nabla H_G\|\le C_T\sqrt d\,s$, completing \eqref{eq:ext}.

\section{Angular perturbations with matched moments}\label{app:repair}

Suppose $\theta\sqrt d\le k\le d/8$. Use $s=\sqrt{k/d}$,
$\Phi(x)=(x/\|x\|)^{\otimes k}$ for $x\ne0$ and
$K(x,y)=\langle\Phi(x),\Phi(y)\rangle$.
Appendix~\ref{app:packing} established
\begin{equation}\label{eq:row}
 \sup_{x\ne0}\int |K(x,y)|\dd\gamma(y)\le\rho.
\end{equation}
On the shell $\sqrt d/2\le\|x\|\le2\sqrt d$, every ball
of radius $1/s$ about $x$ stays at radius at least $\sqrt d/4$
once $k\ge16$, which holds for large $d$ since $k\ge\theta\sqrt d$.

\paragraph{Derivative bounds.}
To verify \eqref{eq:der}, differentiate
$\Phi(x)=u(x)^{\otimes k}$ with $u(x)=x/\|x\|$ along one
unit direction. Writing primes for these derivatives, we have
$u'\perp u$ and $\|u^{(j)}\|\le C_j\|x\|^{-j}$ by
differentiating the normalization.
The $k$ terms with one $u'$ are mutually orthogonal.
At order two, the terms with one $u''$ have total norm at most
$Ck/\|x\|^2$ by the triangle inequality. The terms with
two $u'$ have the same bound by orthogonality for distinct
unordered pairs of slots. At order three, the terms containing
one $u'''$ have total norm at most $Ck/\|x\|^3$. For terms with
one $u''$ and one $u'$, first fix the slot of $u''$ and sum
over the orthogonal placements of $u'$. Then sum over the
$k$ choices of the fixed slot. The bound is $Ck^{3/2}/\|x\|^3$.
The terms with three $u'$ satisfy this same bound by
orthogonality for distinct triples. Polarization gives
\eqref{eq:der} for mixed directions with absolute constants.

Let $A_G$ consist of the points of the shell satisfying
$J_G(x)\le T\sqrt d$ for a sufficiently large fixed absolute
$T$. By \eqref{eq:local-field-tail}, the Gaussian shell tail,
integration over $x$ and Markov's inequality,
\begin{equation}\label{eq:goodmass}
 \Pr_G\{\gamma(A_G^c)>e^{-c_1d}\}\le e^{-c_1d}
\end{equation}
for an absolute $c_1>0$. On the good event use \eqref{eq:ext}
with $A=A_G$ and $\xi=e^{-d}$. Then
$\|\nabla H_G\|\le C\sqrt k$ and
$\|\nabla^2 H_G\|_{\op}\le Ck/\sqrt d$.

\paragraph{Exponential tilting.}
Let $r_G=\exp(ah_G-a^2/2)$ and $v_G=\exp(aH_G-a^2/2)$.
All function norms in this calculation are with respect to $\gamma$ unless
specified otherwise. For $Z\sim N(0,1)$ and $0<a\le1$,
Taylor expansion in $a$ gives
\[
 \E |e^{aZ-a^2/2}-1|^4\le Ca^4,\qquad
 \E |e^{aZ-a^2/2}-1-aZ|\le Ca^2.
\]
For example the first two derivatives in $a$ are bounded in
absolute value by $C(1+Z^2)e^{|Z|}$. Integrating over $x$ and
using Markov's inequality, with probability at least $9/10$,
\begin{equation}\label{eq:raw}
 \|r_G-1\|_4\le C a,\qquad \|r_G-1-ah_G\|_1\le Ca^2.
\end{equation}
On this event and the good event of \eqref{eq:goodmass},
\begin{equation}\label{eq:replacement}
 \|v_G-r_G\|_2\le a e^{-c_2d}
\end{equation}
for large $d$. On $A_G$, use both bounds in \eqref{eq:ext}
and the mean value theorem to get $a e^{-d+C\sqrt d}$ pointwise.
On $A_G^c$, bound $|v_G-1|$ by $Ca\sqrt d\,e^{C\sqrt d}$ and
use $\|(r_G-1)\mathbf 1_{A_G^c}\|_2\le Ca\gamma(A_G^c)^{1/4}$
by \eqref{eq:raw}. The factor $a$ in \eqref{eq:replacement}
is important for arbitrarily small errors.

\paragraph{Moment errors.}
Put $F(u)=u\log(ed/u)$ for $0<u\le d$. There is an absolute
$c_4>0$ such that $\rho\le e^{-c_4 F(k)}$ by comparing
$\log(d/(2k))$ with $\log(ed/k)$ for $d/k\ge8$.
Moreover $F(k)\ge c_\theta\sqrt d\log d$ since $F$ is
increasing. Let $t=\lfloor b_1 k\rfloor$ for a sufficiently
small absolute $b_1\in(0,1)$, so $1\le t\le d$ for large
$d$, and let
$\Psi=(\psi_\alpha)_{|\alpha|\le t}$ be the vector of orthonormal
probabilists' Hermite polynomials, including the constant.
There are $D_t=\binom{d+t}{d}$ components. Their normalization
gives $\int\Psi\Psi^\top\dd\gamma=I$.
For every $\psi$ of unit norm in $L^2(\gamma)$,
\[
 \E_G\left[\left(\int\psi(r_G-1)\dd\gamma\right)^2\right]
 =\iint\psi(x)\psi(y)(e^{a^2K(x,y)}-1)\dd\gamma(x)\dd\gamma(y)
 \le C a^2\rho .
\]
Indeed $|e^{a^2K}-1|\le C a^2 |K|$, so \eqref{eq:row} and
$2|\psi(x)\psi(y)|\le\psi(x)^2+\psi(y)^2$ suffice.
With probability at least $9/10$ we therefore have
$\|\int\Psi(r_G-1)\dd\gamma\|\le Ca\sqrt{D_t\rho}$.
Combining with \eqref{eq:replacement} and Bessel's inequality
yields
\begin{equation}\label{eq:moment}
 \left\|z_G\right\|\le Ca\sqrt{D_t\rho}+a e^{-c_2d},
 \qquad z_G=\int\Psi(v_G-1)\dd\gamma .
\end{equation}
The events used so far have joint probability at least $1/2$
for all large $d$.

\paragraph{A compactly supported correction.}
Choose a smooth cutoff $\chi$ with values in $[0,1]$ equal to
one on the ball of radius $4\sqrt d$ and zero outside the ball
of radius $5\sqrt d$, using a fixed function of $\|x\|^2/d$.
We claim that, for an absolute $C_4$,
\begin{equation}\label{eq:hermitepoly}
 D_t\le e^{C_4F(t)},\qquad
 \sup_x\|D^j(\chi\Psi)(x)\|_{\op}\le e^{C_4F(t)}
 \quad(0\le j\le2),\qquad
 \left\|I-\int\chi\Psi\Psi^\top\dd\gamma\right\|_{\op}\le 3/8 .
\end{equation}
The first inequality follows from $D_t\le(2ed/t)^t$.
Derivative norms use unit input directions and the Euclidean
norm on the vector of outputs. To establish the second bound,
use the generating function
\[
 \exp\left(\sum_i x_i z_i-\tfrac12\sum_i z_i^2\right)
 =\sum_{\alpha\in\mathbb{N}_0^d}
    \frac{\psi_\alpha(x)}{\sqrt{\alpha!}}z^\alpha.
\]
For any $|\alpha|\le t$ take complex radii
$|z_i|=\sqrt{\alpha_i t/d}$, setting variables with zero
index to zero. Then $\sum|z_i|^2\le t^2/d$.
On $\|x\|\le5\sqrt d$ the left side is bounded in modulus by
$e^{5t+t^2/(2d)}$. Cauchy's coefficient estimate and
$\alpha_i!\le\alpha_i^{\alpha_i}$ on positive indices give
\[
 |\psi_\alpha(x)|\le e^{6t}(d/t)^{|\alpha|/2}.
\]
The derivative identity
$\partial_i\psi_\alpha=\sqrt{\alpha_i}\,\psi_{\alpha-e_i}$
with zero derivative at $\alpha_i=0$ bounds partial derivatives
through order two by $t$ times this uniform bound. Counting
components and partial derivatives costs at most a polynomial
in $d$ times $D_t$, absorbed into $e^{C_4F(t)}$ since
$F(t)\ge\log(ed)$. This also covers the bounded cutoff
derivatives.

For the last inequality in \eqref{eq:hermitepoly}, let
$Q=\langle v,\Psi\rangle$ with $\|v\|=1$.
The Hermite recurrence
$x_i\psi_\alpha=\sqrt{\alpha_i+1}\,\psi_{\alpha+e_i}
+\sqrt{\alpha_i}\,\psi_{\alpha-e_i}$ and orthogonality within
each of the two sums give
\[
 \int\|x\|^2 Q^2\dd\gamma
 =\sum_i \|x_i Q\|_2^2
 \le2\sum_{|\alpha|\le t}(d+2|\alpha|)v_\alpha^2
 \le2(d+2t).
\]
Thus $\int (1-\chi)Q^2\dd\gamma\le2(d+2t)/(16d)\le3/8$,
which proves the claim.

Write $B_\chi=\int\chi\Psi\Psi^\top\dd\gamma$. Define
\[
 P_G(x)=\chi(x)\langle\Psi(x), B_\chi^{-1}z_G\rangle,
 \qquad w_G=v_G-P_G .
\]
Then $\int\Psi(w_G-1)\dd\gamma=0$ exactly. We have
$F(t)\le b_1(1+\log(1/b_1))F(k)$ by monotonicity and
the formula for $F$. In particular the bounds
\eqref{eq:moment}--\eqref{eq:hermitepoly} give a cost at most
$Ca e^{2C_4F(t)}(e^{-c_4F(k)/2}+e^{-c_2 d})$ for each
derivative through order two, since $\|B_\chi^{-1}\|_{\op}\le2$.
Since $F(k)\le F(d/8)\le d$, the term $e^{-c_2d}$ is also exponentially small in
$F(k)$. Taking $b_1$ sufficiently small yields
\[
 \sup_x (|P_G|+\|\nabla P_G\|+\|\nabla^2P_G\|_{\op})
 \le a e^{-c_3 F(k)}
\]
for an absolute $c_3>0$. By \eqref{eq:ext},
$v_G^{-1}\le e^{C\sqrt d}$ and its first two derivative
norms are bounded by $e^{C'\sqrt d}$, using
$a\sqrt k\le\sqrt{a c_0\sqrt d}$ and $ak/\sqrt d\le c_0$.
Thus $P_G/v_G$ and its first two derivatives are $o(a)$
uniformly. It follows that $w_G>0$ and
\[
 \sup_x\|\nabla^2\log w_G(x)\|_{\op}
 \le Cak/\sqrt d +o(a)\le 1/2
\]
by choosing $c_0$ small enough. Consequently $p_G=\gamma w_G$
lies in $\Mclass_d(t)$, including normalization.
Finally \eqref{eq:raw}, \eqref{eq:replacement} and the uniform
bound on $P_G$ prove \eqref{eq:chi} and \eqref{eq:lin}.
Taking $E$ to be the intersection of the three events for
the raw field used above yields $\Pr(E)\ge1/2$. In particular
$\log(1/\Pr(E))=o(1/\rho)$ as required.

\section{Periodic perturbations with matched moments}\label{app:fine-pack}

This appendix proves the second case of Proposition~\ref{prop:pack}, $k>d/8$, which gives the lower bounds of
Theorem~\ref{thm:accuracy} for $m\ge d$. The constraint $ak/\sqrt d\le c_0$ now forces $a\sqrt d\le8c_0$, so a field bounded by a
constant times $\sqrt d$ can enter the density ratio linearly. The difficulty is to match the moments through degree $k$, which may be
arbitrarily large compared with $d$. We use an oscillating field whose frequencies all have norm of order $\sqrt k$, for which every Gaussian
Hermite moment through degree $k$ is exponentially small, and we keep the curvature bounded by local control on many small cubes.

\paragraph{Constants.} Fix the cutoff $\zeta$ below and the absolute constants $C_5,C_6,C_7$ that it determines, and let $D_1=\max(1,C_5)$.
Then choose a large absolute $B$, then the threshold $T=T(B)$, then a large absolute $A_1\ge3D_1$, and finally the constant $c_0$ of
Proposition~\ref{prop:pack} small. Each choice depends only on the earlier ones.

\subsection{A periodic Gaussian field}

Work with functions on $\R^d$ that are $2\pi$-periodic in each coordinate, and write $\mu$ for the uniform probability measure on the
torus $[0,2\pi)^d$. Put $\ell=\lceil A_1\sqrt{k/d}\rceil$,
\[
 \Omega=\{w\in\mathbb Z^d:\ 4\ell\le|w_i|<5\ell\ \text{for all }i\},\qquad|\Omega|=(2\ell)^d,
\]
and
\[
 h_G(x)=|\Omega|^{-1/2}\sum_{w\in\Omega}\bigl(G_w\cos(w\cdot x)+G'_w\sin(w\cdot x)\bigr),
\]
with independent standard Gaussian coefficients, jointly denoted $G$. Thus $h_G=\langle G,\Phi\rangle$ with $\|\Phi(x)\|=1$, and every
value $h_G(x)$ is standard Gaussian.

\emph{Derivative bounds.} For a unit vector $v$ the squared norm of $D^j\Phi(x)[v,\ldots,v]$ is $\E(w\cdot v)^{2j}$ for $w$ uniform on
$\Omega$. The coordinates of $w$ are independent with symmetric signs and $|w_i|<5\ell$, so $\E e^{\tau w\cdot v}\le e^{25\ell^2\tau^2/2}$
and $\E(w\cdot v)^{2j}\le C_j\ell^{2j}$. H\"older's inequality handles mixed directions. So \eqref{eq:der} holds at every point with
$s=\ell$, and \eqref{eq:local-field-tail} applies at every $x$.

\emph{The field map.} The set $\Omega$ is symmetric and does not contain $0$. Pairing $w$ with $-w$, the field is a combination of
$\cos(w\cdot x)$ and $\sin(w\cdot x)$ over half of $\Omega$, with coefficients $G_w+G_{-w}$ and $G'_w-G'_{-w}$, and these functions are
orthogonal in $L^2(\mu)$ with squared norm $\frac12$. Hence $\|h_G\|_{2,\mu}^2\le\|G\|^2/|\Omega|$. The standard Gaussian, wrapped
onto the torus, has density at most $C_5^d$ with respect to $\mu$, since the periodized one-dimensional Gaussian density is bounded. So
for every nonnegative periodic $f$,
\begin{equation}\label{eq:wrap}
 \int f\dd\gamma\le C_5^d\int f\dd\mu ,
\end{equation}
and the map $G\mapsto h_G$ into $L^2(\gamma)$ has squared operator norm at most $C_5^d/|\Omega|=(C_5/(2\ell))^d$, hence at most
\[
 \sigma=(D_1/\ell)^d\le\bigl(1+k/(2d)\bigr)^{-d/2}=\rho .
\]
The inequality holds because $k/d>1/8$ gives $1+k/(2d)\le 9k/d$, while $\ell\ge A_1\sqrt{k/d}\ge3D_1\sqrt{k/d}$.

\subsection{Simultaneous local control}

Tile the torus by $\ell^d$ congruent cubes $Q$ of side $2\pi/\ell$. Integrating \eqref{eq:local-field-tail} over the excess, for
$T=T(B)$ large enough,
\[
 \sup_x\E_G\bigl(J_G(x)-T\sqrt d\bigr)_+^2\le e^{-8Bd}.
\]
For each cube impose the constraint
\begin{equation}\label{eq:local-excess}
 \frac1{|Q|}\int_Q\bigl(J_G(x)-T\sqrt d\bigr)_+^2\dd x\le e^{-6Bd}.
\end{equation}
The map $G\mapsto J_G(x)$ is a seminorm, and $r\mapsto(r-T\sqrt d)_+^2$ is convex and nondecreasing on $[0,\infty)$, so each constraint
is a closed symmetric convex set of coefficient vectors, since $G\mapsto|Q|^{-1}\int_Q(J_G(x)-T\sqrt d)_+^2\dd x$ is a finite even convex
function and hence continuous. By Markov's inequality it has probability at least $1-e^{-2Bd}$. Also impose
$\|h_G\|_{2,\gamma}\le2$, a symmetric convex constraint of probability at least $3/4$, since $\E\|h_G\|_{2,\gamma}^2=1$. The Gaussian
correlation inequality \citep[Theorems~1 and~2]{gci} states that the Gaussian measure of the intersection of two closed symmetric convex sets is
at least the product of their measures. Applied repeatedly to these finitely many constraints, it shows that their intersection $E$ has
\begin{equation}\label{eq:local-conditioning}
 \Pr(E)\ge\tfrac34\bigl(1-e^{-2Bd}\bigr)^{\ell^d}\ge\tfrac34\exp\bigl(-2e^{-2Bd}\ell^d\bigr).
\end{equation}
Hence $\sigma\log(1/\Pr(E))\le\sigma\log\frac43+2(D_1e^{-2B})^d=o(1)$ once $e^{2B}>D_1$, uniformly in $\ell$: the cost of conditioning
is negligible against $1/\sigma$ even when $\Pr(E)$ is extremely small.

Fix $G\in E$. The periodic set $A_G=\{x:J_G(x)\le2T\sqrt d\}$ is nonempty by \eqref{eq:local-excess}. Apply \eqref{eq:ext} in the periodic
case with threshold $2T$, $s=\ell$ and tolerance $\xi=e^{-3Bd}$, to get a smooth periodic $H_G$ with $\|D^jH_G\|_{\op}\le C_B\sqrt d\,\ell^j$
for $j\le2$. Outside $A_G$ we have $J_G-T\sqrt d\ge\max(T\sqrt d,J_G/2)$, so $|H_G-h_G|\le C_B\sqrt d+J_G\le C_B'(J_G-T\sqrt d)_+$. With
\eqref{eq:local-excess} and the approximation on $A_G$ this gives, for large $d$,
\begin{equation}\label{eq:cube-error}
 \sup_Q\Bigl(\frac1{|Q|}\int_Q|H_G-h_G|^2\dd x\Bigr)^{1/2}\le e^{-2Bd},
\end{equation}
for every cube of the periodic tiling of $\R^d$. By \eqref{eq:wrap}, $\|H_G-h_G\|_{2,\gamma}\le C_5^{d/2}e^{-2Bd}\le e^{-Bd}$.

\subsection{Removing low frequencies}

Take a real even $C^\infty$ function $\zeta$ supported in $[-1,1]$ with $\sum_{j\in\mathbb Z}\zeta(u-j)=1$, for instance a smooth bump
positive on $(-1,1)$ divided by the sum of its integer translates. With $\widehat f(\xi)=\int f(x)e^{-i\xi\cdot x}\dd x$, define an
integrable real kernel $\kappa_\ell$ on $\R^d$ by
\[
 \widehat\kappa_\ell(\xi)=\sum_{z\in\mathbb Z^d:\ \|z\|\le2\sqrt d}\ \prod_{i=1}^d\zeta(\xi_i/\ell-z_i).
\]
A summand is nonzero only if $\|\xi/\ell-z\|\le\sqrt d$. So if $\|\xi\|\le\ell\sqrt d$, every $z$ with a nonzero term of the full
partition of unity $\sum_{z\in\mathbb Z^d}\prod_i\zeta(\xi_i/\ell-z_i)=1$ has $\|z\|\le2\sqrt d$, and $\widehat\kappa_\ell(\xi)=1$. If
$\|\xi\|>3\ell\sqrt d$, then $\widehat\kappa_\ell(\xi)=0$; this includes every $w\in\Omega$, since $\|w\|\ge4\ell\sqrt d$. Convolution with
$\kappa_\ell$ multiplies the Fourier coefficients of a periodic function by $\widehat\kappa_\ell$ at the integer frequencies. Hence
$\kappa_\ell*h_G=0$, and
\[
 \widetilde H_G=H_G-\kappa_\ell*H_G=H_G-\kappa_\ell*(H_G-h_G)
\]
is a smooth periodic function with no frequencies of norm at most $\ell\sqrt d$.

Each summand of $\kappa_\ell$ is a product of $d$ rescaled one-dimensional inverse transforms of $\zeta$ times $e^{i\ell z\cdot x}$, and
these inverse transforms and their first two derivatives decay at least quadratically. There are at most $C^d$ summands, by packing
disjoint unit cubes into a ball of radius $3\sqrt d$. Factors polynomial in $d$ from the phase are absorbed in the base, so
\[
 \|D^j\kappa_\ell(x)\|_{\op}\le C_6^d\,\ell^{d+j}\prod_{i=1}^d(1+\ell|x_i|)^{-2}\qquad(0\le j\le2).
\]
Summing over the cubes of the tiling of $\R^d$, after scaling by $\ell$ the sum factors into $d$ one-dimensional sums of suprema of
$(1+|u|)^{-2}$ over consecutive intervals of length $2\pi$, so
\[
 \sum_Q|Q|\sup_{y\in Q}\|D^j\kappa_\ell(x-y)\|_{\op}\le C_7^d\,\ell^j\qquad\text{for every }x.
\]
Cauchy--Schwarz on each cube and \eqref{eq:cube-error} give $\sup_x\|D^j(\kappa_\ell*(H_G-h_G))(x)\|_{\op}\le C_7^d\ell^je^{-2Bd}\le
\ell^je^{-Bd}$ for $B$ large. Therefore
\begin{equation}\label{eq:filtered}
 \sup_x\|D^j\widetilde H_G(x)\|_{\op}\le C_B\sqrt d\,\ell^j\quad(0\le j\le2),\qquad\|\widetilde H_G-h_G\|_{2,\gamma}\le2e^{-Bd}.
\end{equation}

\subsection{Matching every moment through degree $k$}

Let $\psi_\alpha$ be the orthonormal Hermite polynomials of Appendix~\ref{app:repair}, and put
\[
 b_\alpha=\E_\gamma\bigl[\widetilde H_G(X)\psi_\alpha(\sqrt2X)\bigr],\qquad
 P_G(x)=2^{d/2}e^{-\|x\|^2/2}\sum_{|\alpha|\le k}b_\alpha\psi_\alpha(\sqrt2x).
\]
The substitution $y=\sqrt2x$ shows that $\int P_G(x)\psi_\beta(\sqrt2x)\dd\gamma(x)=b_\beta$ for $|\beta|\le k$, so $\widetilde H_G-P_G$ is
orthogonal in $L^2(\gamma)$ to every $\psi_\beta(\sqrt2\,\cdot)$ with $|\beta|\le k$, and these span the polynomials of degree at most $k$.

\emph{The coefficients are tiny.} Extend the dot product bilinearly to $\mathbb C^d$. For $w\in\R^d$ and $z\in\mathbb C^d$ the generating
function of Appendix~\ref{app:repair} gives
\[
 \sum_\alpha\E_\gamma\bigl[e^{iw\cdot X}\psi_\alpha(\sqrt2X)\bigr]\frac{z^\alpha}{\sqrt{\alpha!}}
 =\exp\bigl(-\|w\|^2/2+i\sqrt2\,w\cdot z+z\cdot z/2\bigr).
\]
For $|\alpha|\le k$ take radii $|z_i|=\sqrt{\alpha_i}$, with $z_i=0$ when $\alpha_i=0$. Then $\sum_i|z_i|^2\le k$, and
$\sqrt{\alpha!}\prod_{\alpha_i>0}\alpha_i^{-\alpha_i/2}\le1$. Cauchy's coefficient estimate and $\sqrt2\|w\|\sqrt k\le\|w\|^2/4+2k$ bound the
modulus of each coefficient by $\exp(-\|w\|^2/4+3k)$. The smooth periodic function $\widetilde H_G$ has an absolutely convergent Fourier
series, since $H_G$ is $C^\infty$ after mollification and $\kappa_\ell*H_G$ is a trigonometric polynomial, and its coefficients are at most $C_B\sqrt d$ in modulus by \eqref{eq:filtered}, and only frequencies with $\|w\|>\ell\sqrt d$ occur.
Hence
\[
 |b_\alpha|\le C_B\sqrt d\,e^{-\ell^2d/8+3k}\sum_{w\in\mathbb Z^d}e^{-\|w\|^2/8}\le e^{-\ell^2d/8+C(k+d)} .
\]

\emph{The correction is tiny.} The function $e^{-\|x\|^2/2}\sum_\alpha\psi_\alpha(\sqrt2x)z^\alpha/\sqrt{\alpha!}=\exp(-\|x\|^2/2+\sqrt2\,x\cdot z
-z\cdot z/2)$ and its spatial derivatives through order two are at most $C(1+\|x\|^2+k)\exp(-\|x\|^2/4+Ck)$ in operator norm at the same
radii, using $\sqrt2\|x\|\|z\|\le\|x\|^2/4+2\|z\|^2$. Cauchy's estimate for each directional derivative bounds
$e^{-\|x\|^2/2}\psi_\alpha(\sqrt2x)$ and its first two derivatives by $e^{Ck}$, uniformly in $x$. There are $\binom{d+k}k\le2^{d+k}$
terms, $k>d/8$, and $\ell^2d\ge A_1^2k$. So for $A_1$ large,
\[
 \sup_x\|D^jP_G(x)\|_{\op}\le e^{-\ell^2d/8+C(k+d)}\le e^{-\ell^2d/16}\qquad(0\le j\le2).
\]

\subsection{The density}

Put $f_G=\widetilde H_G-P_G$, $w_G=1+af_G$ and $p_G=\gamma w_G$. Uniformly for $G\in E$, by \eqref{eq:filtered} and the last display,
\[
 \|f_G-h_G\|_{2,\gamma}=o(1),\qquad\|f_G\|_{2,\gamma}\le3,\qquad\sup_x\|D^jf_G(x)\|_{\op}\le C_B\sqrt d\,\ell^j\quad(0\le j\le2).
\]
The moments of $f_G$ through degree $k$ vanish, including the constant, so $p_G$ integrates to one and matches $\gamma$ through degree $k$.
Since $a\sqrt d\le8c_0$, $\ell^2\le4A_1^2k/d$ and $ak/\sqrt d\le c_0$,
\[
 \sup_x|af_G|\le8C_Bc_0,\qquad
 \sup_x\|\nabla^2\log w_G\|_{\op}\le\frac{a\|\nabla^2f_G\|_{\op}}{w_G}+\frac{a^2\|\nabla f_G\|^2}{w_G^2}\le C_{A_1,B}(c_0+c_0^2).
\]
For $c_0$ small this gives $\frac12\le w_G\le\frac32$ and $\|\nabla^2\log w_G\|_{\op}\le\frac12$, so $-\nabla^2\log p_G=I-\nabla^2\log w_G$
lies between $\frac12I$ and $2I$, and $p_G\in\Mclass_d(k)$. Finally $w_G-1=af_G$ and $w_G-1-ah_G=a(f_G-h_G)$, so \eqref{eq:chi} and
\eqref{eq:lin} hold with remainder $o(a)$, and $\log(1/\Pr(E))=o(1/\sigma)$ by \eqref{eq:local-conditioning}. This completes the proof of
Proposition~\ref{prop:pack}.

%% file: score-lower.tex
\section{Lower bounds for estimating the clean score}\label{sec:clean-lower}

Write $s_p=\nabla\log p$. Let $N_{\rm sc}(\mathcal C,\delta)$
be the least number of independent observations permitting a
possibly randomized, measurable vector field $\widehat s$ with
\[
 \sup_{p\in\mathcal C}\E_p\int\|\widehat s-s_p\|^2p\dd x
 \le \delta^2.
\]
The expectation includes the training data and random seed.
The loss sums over coordinates and the estimator need not be a
gradient.

\begin{theorem}[Score lower bound]\label{thm:clean-lower}
There are absolute constants $b,c,c_*>0$ such that for all large $d$,
$1\le v=\delta^2\le c_*d$, and
$\mathcal C\supseteq\Mclass_d(\lfloor bd/v\rfloor)$,
\[
 \log N_{\rm sc}(\mathcal C,\delta)\ge c\,(d/v)\log(1+v).
\]
\end{theorem}

Let $K_0$ be a sufficiently large absolute integer. We prove that
for $K_0\le k\le d/8$ and
\[
 n\le\exp(c F(k)),\qquad F(k)=k\log(ed/k),
\]
the worst expected squared error on
$\Mclass_d(\lfloor b_0 k\rfloor)$ is at least $c' a^2 k$
for an absolute $b_0>0$. Here $a=\lambda\sqrt d/k$ for a sufficiently
small absolute $\lambda>0$, and $a$ can grow with $d$.
There may then be little overlap between the densities, so we do not
compare them pairwise. We instead ask for the score at one fresh draw
from the unknown law. In a comparison experiment the observations are
independent Gaussians and, conditional on all of them, the raw field
gradient at the fresh draw retains a Gaussian fluctuation in $d-1$
directions.

\paragraph{A tilted field.}
Use the angular field $h_G(x)=\langle G,\Phi(x)\rangle$ of
Appendix~\ref{app:repair} with $\Phi(x)=(x/\|x\|)^{\otimes k}$
and standard Gaussian coefficient law $\Gamma$. Define
\[
 r_G(x)=\exp(a h_G(x)-a^2/2),\qquad
 K(x,y)=\langle\Phi(x),\Phi(y)\rangle.
\]
Values at the origin are immaterial. For an absolute $q>0$,
\begin{equation}\label{eq:clean-row}
 \sup_{x\ne0}\int a^2 |K(x,y)|e^{a^2|K(x,y)|}\dd\gamma(y)
 \le e^{-q F(k)}.
\end{equation}
Indeed $|K(x,Y)|$ has the law of $|U_1|^k$ for a uniform
direction $U$. Since $k\ge2$, Cauchy--Schwarz bounds the
integral by
\[
 a^2 (2k/d)^{k/2}\big(\E e^{2a^2 U_1^2}\big)^{1/2}.
\]
The last factor is bounded by an absolute constant since
$\E U_1^{2j}\le (2j-1)!!/d^j$ and $a^2\le d/8$.
The negative logarithm of $(2k/d)^{k/2}$ is at least a fixed
multiple of $F(k)$ for $k\le d/8$. Taking $K_0$ large absorbs
the prefactor $O(d)$, since $F(k)\ge F(K_0)$.

\paragraph{Repairing moments by multiplication.}
We record a uniform approximation. For some absolute $q_1>0$ put
$u=e^{-q_1 F(k)}$. There is a measurable coefficient event
$E$ of probability $1-o(1)$ such that for every $G\in E$
there are a law $p_G\in\Mclass_d(\lfloor b_0 k\rfloor)$
and a set $A_G$ satisfying
\begin{align}
 1-u&\le\int_{A_G}r_G\dd\gamma\le\int r_G\dd\gamma\le1+u,
 \label{eq:clean-mass}\\
 \left|\frac{p_G(x)}{\gamma(x)r_G(x)}-1\right|
 &+\|s_{p_G}(x)+x-a\nabla h_G(x)\|\le u
 \quad(x\in A_G).\label{eq:clean-approx}
\end{align}
Both $E$ and $A_G$ will be specified using only the raw field.

Use the accepted shell $A_G$ of Appendix~\ref{app:repair}.
The local derivative estimates still apply since $K_0\ge16$
ensures $\sqrt{d/k}\le\sqrt d/4$. The proof of
\eqref{eq:goodmass} gives $\E_G\gamma(A_G^c)\le e^{-c_1d}$ for some $c_1>0$.
Since $\E_G r_G(x)^4=e^{6a^2}$, Cauchy--Schwarz gives
\[
 \E_G\|r_G\mathbf 1_{A_G^c}\|_{2,\gamma}^2
 \le e^{3a^2-c_1d/2}.
\]
Choose $\lambda$ small. By Markov's inequality, except with
probability $o(1)$, both $\gamma(A_G^c)$ and
$\|r_G\mathbf 1_{A_G^c}\|_{2,\gamma}$ are at most $e^{-c_2d}$.

For such $G$ use \eqref{eq:ext} with $s=\sqrt{k/d}$ and
tolerance $e^{-d}$ for both values and first derivatives on
$A_G$. To justify the latter, the obstacles sandwich $H_0(z)$
between $l_x(z)\pm B'\|z-x\|^2$ at each $x\in A_G$.
Convolving with a smooth mollifier of radius $r$ and
differentiating, the error in the gradient at $x$ is at most
$B'r\int\|z\|^2\|\nabla\varphi(z)\|\dd z$ for the unit
mollifier $\varphi$. We may take $r$ arbitrarily small.
Put $v_G=\exp(a H_G-a^2/2)$. The extension bound
$|H_G|\le C\sqrt d$ gives
\[
 \|v_G-r_G\|_{2,\gamma}\le e^{-c_3 d}
\]
for small enough $\lambda$. On $A_G$ use the mean value theorem
and on its complement use the preceding two tail bounds,
with $a\sqrt d\le\lambda d$.

Set $t=\lfloor b_0 k\rfloor$ and take $K_0$ large enough
that $t\ge1$. Use the Hermite vector $\Psi$, cutoff $\chi$
and matrix $B_\chi$ of \eqref{eq:hermitepoly}. For a scalar
function $r$ write
\[
 z(r)=\int\Psi(r-1)\dd\gamma,\qquad
 B(r)=\int\chi\Psi\Psi^\top r\dd\gamma.
\]
The raw field has $\E_G r_G(x)=1$ and covariance kernel
$e^{a^2K(x,y)}-1$. Its absolute row integrals are at most
$e^{-q F(k)}$ by \eqref{eq:clean-row}. Applying this operator
bound separately to each entry gives
\begin{align*}
 \E_G\big[\|z(r_G)\|^2+\|B(r_G)-B_\chi\|_F^2\big]
 &\le e^{-q F(k)}\left(D_t+\int\chi^2\|\Psi\|^4\dd\gamma\right)\\
 &\le e^{-q F(k)+C F(t)} .
\end{align*}
Indeed the integral is at most
$D_t\sup_x\|\chi(x)\Psi(x)\|^2$.
With probability $1-o(1)$ the bracketed quantity is at most
$e^{-q F(k)/2}$, by taking $b_0$ sufficiently small and using
$F(t)\le b_0(1+\log(1/b_0))F(k)$. Intersect this event with
the preceding two raw tail bounds to define $E$. Replacing
$r_G$ by $v_G$ in $z,B$ costs at most
$e^{-c_3 d+C F(t)}$ in the two norms by Cauchy--Schwarz.
In particular $\|B(v_G)^{-1}\|_{\op}\le 2$ for large $d$.

Now take
\[
 P_G=\chi\langle\Psi,B(v_G)^{-1}z(v_G)\rangle,
 \qquad p_G=\gamma v_G(1-P_G).
\]
This matches every required moment, including mass.
By \eqref{eq:hermitepoly}, shrinking $b_0$ if necessary,
$P_G$ and its first two derivatives are bounded in operator
norm by $e^{-c_4 F(k)}$. Here $F(k)\le d$, so a single
choice of $b_0$ works for both error terms. Consequently
$p_G>0$ and
\[
 \|\nabla^2\log(p_G/\gamma)\|_{\op}
 \le Cak/\sqrt d+o(1)\le1/2
\]
for sufficiently small $\lambda$. The constant entry of
$z(r_G)$ and the tail bound give \eqref{eq:clean-mass}.
On $A_G$, the value and gradient approximation of the
extension and the bounds on $P_G$ give \eqref{eq:clean-approx}.
It suffices to take $q_1\le q/4$ and $q_1<\min\{c_2,c_4\}$, since $F(k)\le d$.
The constants are chosen in the order $\lambda,q,b_0,K_0,q_1$, and then $c$, $\eta$, $b$ and $c_*$ below.
All estimates are uniform for $K_0\le k\le d/8$.

\paragraph{Comparison experiment.}
Write $N=n+1$ and $X=(X_0,\ldots,X_n)$, using $X_0$ for
the fresh observation. Let $Q$ first draw $X$ from
$\gamma^{\otimes N}$ and then draw
\[
 G\mid X\sim N\left(a\sum_{j=0}^n\Phi(X_j),I\right).
\]
Completing the square gives the exact density
\begin{equation}\label{eq:clean-tilt}
 \frac{\dd Q}{\dd(\Gamma\otimes\gamma^{\otimes N})}
 =\left(\prod_{j=0}^n r_G(X_j)\right)
   \exp\left(-a^2\sum_{i<j}K(X_i,X_j)\right).
\end{equation}
Take $n\le\exp(c F(k))$ with $c<q_1/8$.
Under $Q$ the event
\[
 \mathcal B=\left\{G\in E,\ X_j\in A_G\text{ for all }j,
 \ a^2\sum_{i<j}|K(X_i,X_j)|\le\sqrt u\right\}
\]
has probability $1-o(1)$. To see this, integrate first with
weight $\prod_j r_G(X_j)$ against the reference in
\eqref{eq:clean-tilt}. By \eqref{eq:clean-mass} the first
two restrictions retain mass at least
$\Gamma(E)(1-u)^N=1-o(1)$. On $G\in E$ the integral of
$a^2\sum_{i<j}|K(X_i,X_j)|$ with this weight is at most
\[
 N^2(1+u)^N
 \iint a^2 |K(x,y)| e^{a^2 K(x,y)}\dd\gamma(x)\dd\gamma(y)
 \le N^2(1+u)^N u .
\]
Indeed integrate out the other points and then drop the
restriction on $G$ in the nonnegative pair integral, using
$\E_G r_G(x)r_G(y)=e^{a^2K(x,y)}$. The mass lost by the last
restriction is $o(1)$ by Markov's inequality. On the remaining
set the exponential in \eqref{eq:clean-tilt} is at least
$e^{-\sqrt u}$, proving the claim.

\paragraph{A score component invisible in the observations.}
Condition on $X$ and the estimator's independent seed under $Q$.
With $e=X_0/\|X_0\|$, the covariance of $a\nabla h_G(X_0)$ is
\[
 a^2 D\Phi(X_0)^\top D\Phi(X_0)
 =\frac{a^2 k}{\|X_0\|^2}(I-ee^\top).
\]
The $k$ terms obtained by differentiating one tensor slot
are mutually orthogonal. Project in $e^\perp$ orthogonally
to the conditional mean of the error
$\widehat s(X_0)+X_0-a\nabla h_G(X_0)$, retaining at least
$d-2$ dimensions. When $\|X_0\|\le2\sqrt d$, the squared
norm of the projected error dominates
$(a^2 k/(4d))\chi^2_{d-2}$ in distribution. Consequently
\[
 Q\left\{\|\widehat s(X_0)+X_0-a\nabla h_G(X_0)\|
 \ge a\sqrt k/4\right\}=1-o(1).
\]
Intersect this event with $\mathcal B$. By
\eqref{eq:clean-approx}, the actual score error there is
at least $a\sqrt k/8$, since $a\sqrt k\ge\lambda\sqrt8$.
Moreover, on $\mathcal B$,
\[
 \prod_{j=0}^n\frac{p_G(X_j)}{\gamma(X_j)}
 \ge (1-u)^N e^{-\sqrt u}
 \frac{\dd Q}{\dd(\Gamma\otimes\gamma^{\otimes N})}.
\]
For each fixed $G\in E$, integrate this inequality on the
intersection over the points and seed. Its left side after
integration is bounded by the worst probability of actual
score error at least $a\sqrt k/8$ over the stated class.
Integrate the resulting bound on the right over $\Gamma$.
This uses only raw events and avoids selecting the extension
measurably in $G$. The worst probability is at least $1-o(1)$,
which gives the claimed expected loss since $X_0$ is an
independent test draw under each product law.

\paragraph{Choosing the degree.}
We have shown that the worst squared error is at least
$c'a^2k=c'\lambda^2d/k$ for every $n\le\exp(cF(k))$. Fix
$0<\eta<\min\{1/8,c'\lambda^2/2\}$ and set $k=\lfloor\eta d/v\rfloor$.
Since $v\ge1$, $k\le d/8$. For $c_*$ small enough, $k\ge K_0$ and
$k\ge\eta d/(2v)$. The error bound is at least $c'\lambda^2v/\eta>v$, so
$N_{\rm sc}>\exp(cF(k))$. The function $F$ is increasing on $(0,d]$, so
$F(k)\ge F(\eta d/(2v))\ge c_\eta(d/v)\log(1+v)$. The construction
matches moments through $\lfloor b_0k\rfloor\ge\lfloor bd/v\rfloor$ for
$b=b_0\eta/2$. This proves Theorem~\ref{thm:clean-lower}.

\subsection{Small errors: separation of scores}\label{app:score-fine}
We prove the score lower bound of Theorem~\ref{thm:accuracy} for $m\ge d$, where $\delta^2=d/m\le1$. Let $\lambda$ and $b$ be the
constants of the proof of Theorem~\ref{thm:clean-lower}, where we also take $\lambda\le c_0$, the constant of Proposition~\ref{prop:pack}.
Put $\eta_1=\lambda^2/600$ and $m_2=1/(4\eta_1)$.

\emph{If $d\le m\le m_2d$}, the tolerance is at most the tolerance $1$ at $m=d$, so the case $v=1$ of
Theorem~\ref{thm:clean-lower} applies to every class containing $\Mclass_d(\lfloor bd\rfloor)$, which holds if the class contains
$\Mclass_d(\lfloor b'm\rfloor)$ with $b'\le b/m_2$. It gives $\log N_{\rm sc}\ge c\,d\ge c'd\log(1+m/d)$, since $m/d\le m_2$.

\emph{If $m\ge m_2d$}, let $k=\lfloor\eta_1m\rfloor$, so that $k>d/8$, and $a=\lambda\sqrt d/k$. Then
$ak/\sqrt d=\lambda\le c_0$ and $a\le8\lambda/\sqrt d\le a_0$, so the second case of Proposition~\ref{prop:pack} gives $M$ laws
$p_i\in\Mclass_d(k)$ with $\log M\ge c/\rho$, $\rho=(1+k/(2d))^{-d/2}$, $\KL(p_i\|\gamma)\le Ca^2$, $\TV(p_i,p_j)\ge a/8$ and
$\frac12\le w_i=p_i/\gamma\le\frac32$.

\emph{Separation of scores.} Fix $i\ne j$ and put $h=w_i-w_j$ and $f=\log w_i-\log w_j$, so that $\nabla f=\nabla\log p_i-\nabla\log p_j$.
Norms and inner products in this paragraph are those of $L^2(\gamma)$. Since both laws match $\gamma$ through degree $k$, $h$ is orthogonal
to every polynomial of degree at most $k$. Let $\Pi_k$ be the orthogonal projection onto these polynomials. For $u,v\in[\frac12,\frac32]$,
$(u-v)(\log u-\log v)\ge\frac23(u-v)^2$, and the Hermite expansion gives $\|f-\Pi_kf\|^2\le\|\nabla f\|^2/(k+1)$, since a Hermite
polynomial of degree $|\alpha|$ contributes $|\alpha|$ times its squared coefficient to $\|\nabla f\|^2$. Hence
\[
 \tfrac23\|h\|^2\le\langle h,f\rangle=\langle h,f-\Pi_kf\rangle\le\|h\|\,\|\nabla f\|/\sqrt{k+1}.
\]
With $\|h\|\ge\|h\|_{1,\gamma}=2\TV(p_i,p_j)\ge a/4$, this gives $\|\nabla\log p_i-\nabla\log p_j\|_{2,\gamma}\ge a\sqrt{k+1}/6$.

\emph{Fano.} Given an estimate $\widehat s$, decode the index $\widehat\jmath$ minimizing $\|\widehat s-\nabla\log p_j\|_{2,\gamma}$ (any index if all are
infinite). If $\widehat\jmath\ne i$ then $\|\widehat s-\nabla\log p_i\|_{2,\gamma}\ge a\sqrt k/12$, and since $p_i\ge\frac12\gamma$ the loss under
$p_i$ is at least $a^2k/288$. For a uniform index the mutual information with the data is at most $n\max_i\KL(p_i\|\gamma)\le Cna^2$, so
Fano's inequality gives $\Pr(\widehat\jmath\ne J)\ge\frac12$ whenever $n\le c''a^{-2}/\rho$. The worst expected loss is then at least
$a^2k/576=\lambda^2d/(576k)\ge\lambda^2\delta^2/(576\eta_1)>\delta^2$. So
\[
 N_{\rm sc}>c''a^{-2}\rho^{-1}\ge\Bigl(1+\frac{\eta_1m}{4d}\Bigr)^{d/2},
\]
using $a^{-2}=k^2/(\lambda^2d)\ge d/(64\lambda^2)$ and $k\ge\eta_1m/2$. As in Appendix~\ref{app:from-packing}, $\log N_{\rm sc}\ge c\,d\log(1+m/d)$.
The laws lie in $\Mclass_d(k)\subseteq\Mclass_d(\lfloor b'm\rfloor)$ for $b'\le\eta_1/2$. Taking $b'=\min(b/m_2,\eta_1/2)$ proves the score lower bound of
Theorem~\ref{thm:accuracy} for $m\ge d$.

%% file: noise-lower.tex
\section{Lower bound for the score at a given noise level}
\label{app:noise-lower}

Write $N_{\rm sc}(\mathcal C,\delta;t)$ for the least number of
independent observations from $p$ allowing a measurable field
$\widehat s$ with
\[
 \sup_{p\in\mathcal C}\E\|\widehat s-s_t\|_{2,p_t}^2\le\delta^2,
 \qquad p_t=\mathcal L(X+\sqrt t Z),
\]
where $Z\sim\gamma$ is independent of $X\sim p$. The expectation
includes any independent seed. Only the test point is noisy.

Write $R_n(t,\mathcal C)$ for the least worst-case expected squared
$L^2(p_t)$ error in estimating $s_t=\nabla\log p_t$ from $n$ independent
draws from $p\in\mathcal C$. All coordinates contribute to the squared norm.

\begin{lemma}\label{lem:noise-angular}
There are absolute $c,b,K>0$ such that for all sufficiently large
$d$, odd integers $K\le k\le d/8$, and $t\ge0$ with
$k\log(1+t)\le c F(k)$, where $F(k)=k\log(ed/k)$,
\[
 n\le e^{cF(k)}\quad\Longrightarrow\quad
 R_n(t,\Mclass_d(\lfloor bk\rfloor))
 \ge c\frac d k(1+t)^{-k-1}.
\]
\end{lemma}

\begin{proof}
We test the error against a bounded vector field depending on the
unknown coefficient vector. This lets us evaluate the correlation
with the noisy score using only the clean score.

\paragraph{A bounded test.}
Use the angular construction of Section~\ref{sec:clean-lower},
with $a=\lambda\sqrt d/k$ and $b=b_0$.
For every $G\in E$, the constructed law satisfies
\[
 \|g_G\|_\infty\le C a\sqrt k,\qquad
 g_G(x)=s_{p_G}(x)+x.
\]
Indeed $g_G=a\nabla H_G-\nabla P_G/(1-P_G)$, so this follows
from \eqref{eq:ext} and the exponentially small correction.
Let $X=X_0$ denote the clean test point, independent of the training
sample $X_1,\ldots,X_n$. Put
\[
 \rho=(1+t)^{-1/2},\qquad
 Y=\rho X+\sqrt{1-\rho^2}\,Z .
\]
Under the actual experiment for $G$,
\[
 T_G(Y):=\rho^{-2}(s_t(Y/\rho)+\rho Y)
       =\E[g_G(X)\mid Y].
\]
For $t>0$ use $s_t(Y/\rho)=\E[s_{p_G}(X)\mid Y]$ and
$\E[X\mid Y]=Y/\rho+t s_t(Y/\rho)$, both by Gaussian
convolution. At $t=0$ this is immediate.
Transform any score estimate in the same way and project onto
the ball of radius $Ca\sqrt k$, calling the result $f(Y)$.
The original squared error dominates
$\rho^4\|T_G(Y)-f(Y)\|^2$.

Let $S=\{x:\sqrt d/2\le\|x\|\le 2\sqrt d\}$ and
$J_x=\mathbf 1_S(x)D\Phi(x)$. Let $[z]$ denote projection onto
the ball of radius $L\sqrt k$ for a sufficiently large absolute
$L$. Set $B_G(y)=[J_y^\top G]$.
If $R$ is the worst original risk of the estimator over the class,
then for each $G\in E$,
\begin{align*}
 L\sqrt{kR}/\rho^2
 &\ge\E_{p_G}\langle T_G(Y)-f(Y), B_G(Y)\rangle\\
 &=\E_{p_G}\langle g_G(X)-f(Y),B_G(Y)\rangle .
\end{align*}
Here the expectation includes training, test noise and estimator
randomization.

\paragraph{Transfer to Gaussian observations.}
Use $Q$ and $\mathcal B$ of \eqref{eq:clean-tilt} and the
following comparison argument there, adjoining independent noise
and estimator seed. For some absolute $q>0$, after decreasing $c$,
\[
 Q(\mathcal B^c)\le e^{-qF(k)},\qquad
 \prod_{j=0}^n\frac{p_G(X_j)}{\gamma(X_j)}
 \ge(1-e^{-qF(k)})\frac{\dd Q}{\dd(\Gamma\otimes\gamma^{\otimes(n+1)})}
 \quad\text{on }\mathcal B.
\]
Indeed in that construction $\Gamma(E^c)\le e^{-q' F(k)}$
by the two raw tail estimates and Markov's inequality for the
moment errors. With $u=e^{-q_1F(k)}$ and $N=n+1$, the other two restrictions in $\mathcal B$ remove
mass at most $Nu+O(N^2\sqrt u)$, by the computation following \eqref{eq:clean-tilt} and Markov's inequality.
On $\mathcal B$,
$g_G(X)=a[J_X^\top G]+O(u)$ by \eqref{eq:clean-approx} and the
accepted gradient bound. Hence
\begin{align}
 L\sqrt{kR}/\rho^2
 &\ge \E_Q\langle a[J_X^\top G]-f(Y),[J_Y^\top G]\rangle
       -Cak e^{-qF(k)} .\label{eq:noise-transfer}
\end{align}
We decrease $q$ as needed. Formally add $Cak$ to the integrand
in the actual experiment to make it nonnegative, restrict to
$\mathcal B$ and apply the density bound for each fixed $G\in E$.
Then integrate the resulting bound over $\Gamma$ on $E$.
Only raw quantities remain on the right, so no measurable
selection of the repaired laws is needed. The lost constant is
absorbed using the bound on $Q(\mathcal B^c)$.

\paragraph{The surviving correlation.}
Under $Q$, the observations are independent standard Gaussians and
\[
 G=G_*+a\Phi(X)+a\sum_{j=1}^n\Phi(X_j)
\]
with $G_*$ a standard Gaussian vector independent of all $X_j$, of the test noise and of the estimator seed.
For $W=X$ or $Y$, the last term contributes at most
\[
 \E_Q\left\|aJ_W^\top\sum_{j=1}^n\Phi(X_j)\right\|
 \le \frac{2nak}{\sqrt d}
       \left(\frac{2(k-1)}d\right)^{(k-1)/2}
 \le e^{-qF(k)}.
\]
Indeed $W$ is independent of each training point and the angular
derivative of the kernel is bounded by $k$ times the absolute
cosine to power $k-1$, divided by $\|W\|$. Use the spherical
moment estimate of Section~\ref{sec:lower}. The projections are
$1$-Lipschitz, so the training shifts can be dropped in
\eqref{eq:noise-transfer} at cost $Cak e^{-qF(k)}$.
We have $J_X^\top\Phi(X)=0$ and
$\|aJ_Y^\top\Phi(X)\|\le 2\lambda$.
Conditional on all observations and noises, the centered Gaussian
vectors $J_W^\top G_*$ have covariance bounded by $(4k/d)I$.
Consequently removing the projections now costs at most
$Cak e^{-q d}$ by Gaussian norm tails and Cauchy--Schwarz.
Integrating over $G_*$ leaves
\[
 a\E_Q\left[
 \operatorname{tr}(J_X^\top J_Y)
 -\langle f(Y),J_Y^\top\Phi(X)\rangle\right].
\]

Write $z=\langle X,Y\rangle/(\|X\|\|Y\|)$.
On $X,Y\in S$, mixed differentiation of $z^k$ gives
\[
 \operatorname{tr}(J_X^\top J_Y)
 =\frac{k z^{k-1}}{\|X\|\|Y\|}
       (d-1-k+k z^2)\ge c_1 k z^{k-1}.
\]
Here $k$ is odd. On $Y\in S$ the second term has absolute
value at most
$2Ca\sqrt k\,(k/\sqrt d)z^{k-1}
=(2C\lambda/\sqrt k) k z^{k-1}$.
Choose $K$ large. The trace vanishes off the two shells, and
the shell failure probability is exponentially small in $d$.
It follows that
\[
 L\sqrt{kR}/\rho^2
 \ge c_2 ak\E_Q z^{k-1}-Cak e^{-qF(k)} .
\]
For the direction map $x\mapsto x/\|x\|$, the degree-one
Gaussian Hermite projection is
$x\mapsto x\E\|X\|/d$. All degrees contribute nonnegatively
to its correlation at $\rho$, whence
$\E_Q z\ge \rho(\E\|X\|)^2/d\ge\rho(1-1/d)$ by Gaussian
Poincar\'e. Convexity gives $\E_Q z^{k-1}\ge c_3\rho^{k-1}$.
Taking $c$ sufficiently small in the noise restriction absorbs
the exponential remainder. Squaring yields
$R\ge c_4 a^2k\rho^{2k+2}$.
\end{proof}

\begin{corollary}\label{cor:noise-angular}
There are absolute $c_*,c,b>0$ such that the following holds for all large $d$.
Let $0\le t\le1$ and $0<v\le c_*d$. Put
$m=t^{-1}\log(1+td/v)$, with $m=d/v$ at $t=0$. If $m\le d$ then
\[
 n\le \exp\{c m\log(1+d/m)\}
 \quad\Longrightarrow\quad
 R_n(t,\Mclass_d(\lfloor bm\rfloor))>v .
\]
In particular this covers all $1\le v\le c_*d$.
\end{corollary}
\begin{proof}
Fix small absolute $\eta>0$ and choose an odd integer
$k\in[\eta m/2,\eta m]$. Since $m\ge\log(1+1/c_*)$, this
is possible with $k\ge K$ by taking $c_*$ small.
Taking $\eta$ sufficiently small gives $k\le d/8$ and
$\log(1+t)\le c\log(ed/k)$ as in the lemma.
Also $F(k)\gtrsim_\eta m\log(1+d/m)$ and the matched degree
covers $\lfloor bm\rfloor$ for sufficiently small $b$.
Write $x=tm$, so $v=(d/m)x/(e^x-1)$ with the continuous
interpretation at zero. The lemma gives risk at least
$c_0(d/m)\eta^{-1}e^{-\eta x}$ since $1+t\le2$.
Now $x/(e^x-1)\le e^{-x/2}$ for $x\ge0$. Choosing
$\eta<\min(c_0,1/2)$ proves the strict inequality.
\end{proof}

%% file: transport-lower.tex
\section{Lower bound for Wasserstein error}\label{app:transport-lower}

Write $N_W(\mathcal C,h)$ for the least number of observations
permitting an output law with
$\sup_{p\in\mathcal C}\E W_2^2(\widehat P,p)\le h^2$.

\begin{theorem}\label{thm:transport-lower}
There are absolute constants $b,c>0$ and $m_0\ge1$ such that the
following holds for all sufficiently large $d$. Let $h>0$, put
$m=(d/h^2)^{1/3}$, and suppose $m_0\le m\le d$. If
$\Mclass_d(\lfloor bm\rfloor)\subseteq\mathcal C\subseteq\Pclass_d$, then
\[
 \log N_W(\mathcal C,h)\ge c\,m\log(1+d/m).
\]
\end{theorem}

The proof turns a transport estimate into a score estimate. It uses
Lemma~\ref{lem:interpolate}, which compares the two losses inside the class.

\begin{lemma}[Transport controls the score]\label{lem:interpolate}
For $p,q\in\Pclass_d$ let $J=\E_p\|\nabla\log p-\nabla\log q\|^2$. Then
$J^{3/2}\le\tfrac92\,W_2(p,q)\,\bigl(J+\tfrac94d\bigr)$.
\end{lemma}

\begin{proof}[Proof of Lemma~\ref{lem:interpolate}]
Let $K=\KL(p\|q)$ and $f=\log(p/q)$. The HWI inequality of \citet{ottovillani}
gives $K\le\sqrt J\,W_2(p,q)$. For the other direction, push $p$ forward by
$S=\mathrm{Id}-s\nabla f$ with $0<s\le1/3$, and let $V=-\log q$. The Hessian of $f$ has
eigenvalues in $[-\frac32,\frac32]$, so $S$ is a diffeomorphism. Relative entropy is nonnegative, so
\[
 0\le K+\E_p\bigl[V\circ S-V-\log\det(I-s\nabla^2f)\bigr].
\]
Since $\nabla^2V\preceq2I$, the difference $V\circ S-V$ is at most
$-s\nabla V\cdot\nabla f+s^2\|\nabla f\|^2$. Since $-\log(1-x)\le x+x^2$ for $|x|\le\frac12$, the last
term is at most $s\Delta f+s^2\|\nabla^2f\|_F^2$. Integration by parts gives
$\E_p[\Delta f-\nabla V\cdot\nabla f]=-J$, and $\|\nabla^2f\|_F^2\le\frac94d$. Hence
\[
 K\ge sJ-s^2\bigl(J+\tfrac94d\bigr).
\]
Taking $s=J/(3J+\frac{27}4d)$ gives $J^2\le\frac92K(J+\frac94d)$. Insert the bound on $K$.
The entropy $K$ is finite because $f$ grows at most quadratically, and the boundary terms in the integration by parts
vanish because $\nabla f$ grows at most linearly and $p$ has Gaussian tails.
\end{proof}

The bound $J^2\le\frac92K(J+\frac94d)$ with $q=\gamma$ also shows that the bound $C/d$ on $\KL(p\|\gamma)$ in
the remark on a hidden score in Section~\ref{sec:results} cannot be $o(1/d)$. If $\KL(p\|\gamma)\le\kappa/d$ with $\kappa\le1$, then $-x$ has squared score error
$O(\sqrt\kappa)$. A law whose score is hidden at constant error must therefore be at relative entropy
at least of order $1/d$ from $\gamma$.

\begin{proof}[Proof of Theorem~\ref{thm:transport-lower}]
Let $\widehat P$ have expected squared error at most $h^2$ on
$\mathcal C$. The laws with finite second moment form a separable metric
space under $W_2$, so $\mathcal C$ has a countable $W_2$-dense subset.
Let $\widehat q$ be its first member whose distance to $\widehat P$ is
within $h$ of $\inf_{q\in\mathcal C}W_2(\widehat P,q)$. Outputs with
infinite second moment have probability zero and may be replaced
arbitrarily. This choice is measurable. For the true law $p$ it satisfies
$W:=W_2(\widehat q,p)\le2W_2(\widehat P,p)+h$, so $\E W^2\le10h^2$.

Use $\nabla\log\widehat q$ as a score estimate and let $J$ be its
squared error under $p$. Lemma~\ref{lem:interpolate} gives
$J\le C(dW)^{2/3}$ if $J\le d$ and $J\le CW^2$ otherwise.
By Jensen's inequality,
\[
 \E J\le C\bigl((dh)^{2/3}+h^2\bigr)\le C_1(dh)^{2/3}=C_1d/m=:v .
\]
The second inequality uses $h\le\sqrt d$, which is $m\ge1$.
Thus $N_W(\mathcal C,h)\ge N_{\rm sc}(\mathcal C,\sqrt v)$.
Since $m\le d$ we have $v\ge1$ after increasing $C_1$, and
$v\le c_*d$ once $m_0\ge C_1/c_*$. Apply Theorem~\ref{thm:clean-lower}
with degree $d/v=m/C_1$, and take $b$ to be its constant divided by $C_1$.
\end{proof}

\paragraph{The comparison has the right order.}
For the product laws of Section~\ref{sec:warm} with parameter $m$, $J$ has
order $d/m$ and $W_2^2$ has order $d/m^3$. Both sides of
Lemma~\ref{lem:interpolate} then have order $(d/m)^{3/2}$, so its
dependence on the three quantities cannot be improved beyond constants
in this range.

%% file: warm.tex
\section{A constructive estimate after a short heat flow}
\label{app:construct-warm}

\paragraph{An explicit sampler in $W_2$ on $\Pclass_d$.}
At the degree $m\asymp d^{1/3}$ that the $W_2$ rate allows, the integrated score error is only bounded by $d/m^2\asymp d^{1/3}$, and the
TV sampler of Section~\ref{sec:sampler} fails. An explicit sampler stops the reverse chain at time $T\asymp(\log d)/m$, where the score has
become accurately polynomial, and replaces the rest of the probability flow by one step built from a signed combination of score fits
above $T$.
\begin{theorem}\label{thm:filter-main}
For every fixed $h>0$ and $d\ge2$ there is a sampler with
$\sup_{p\in\Pclass_d}\E W_2^2(\widehat P,p)\le h^2$ that uses $d^{O_h(d^{1/3})}$
samples and as many arithmetic operations, for training and for each new draw.
\end{theorem}
The proof, in this appendix and Appendix~\ref{app:filter}, uses the curvature bounds of $\Pclass_d$ at short times, and we have not extended it to
$\Tclass_d(K)$. Its first step is the following estimate.

\begin{theorem}\label{thm:construct-warm}
Fix $a,A>0$. For sufficiently large $d$, $p\in\Pclass_d$ and
$T\ge a d^{-1/3}\log d$, the following tasks each take at most
$d^{O_{a,A}(d^{1/3})}$ independent observations and real operations,
including evaluation or one fresh draw, in the model of
Theorem~\ref{thm:arithmetic-sampler}.
\begin{enumerate}
\item At any specified $t\ge T$, estimate $s_t$ with
$\E\|\widehat s_t-s_t\|_{2,p_t}^2\le d^{-A}$.
\item Return a sampler with conditional law $Q$ satisfying
$\E\KL(p_T\|Q)\le d^{-A}$.
\end{enumerate}
\end{theorem}

The main issue is approximation. At degree $m$ proportional to
$d^{1/3}$ we need error smaller than any prescribed inverse power
of $d$ once $mt$ is a sufficiently large multiple of $\log d$.
We prove this by differentiating the pairing of a score and a
test field along the heat flow $k$ times, for $k$ a small
multiple of $\log d$. A bound on spatial derivatives as maps
between tensor spaces keeps these differentiations independent
of dimension except for a single factor $\sqrt d$.

\subsection{Short-time derivative bounds}

Start the heat flow from a density $\rho$ obtained by
positive Gaussian smoothing and rescaling of a law in
$\Pclass_d$. Assume its negative log Hessian lies between
$I/4$ and $4I$.
Use $\rho_u,\sigma_u$ for its heat evolution and score.
For any scalar or vector input $f$ write
\[
 P_u f(y)=\E[f(X)\mid X+B_u=y],\qquad X\sim\rho .
\]
We use smooth inputs with polynomial growth of their derivatives.
The estimates below use a sufficiently large absolute $C_0$.
At each use we may increase this constant. Write $D^j$ for
spatial derivatives, with all ordered indices included.

\begin{lemma}\label{lem:warm-derivatives}
If $K\ge1$ and $0<u\le C_0^{-K}$ then for $0\le j\le K$,
\begin{equation}\label{eq:warm-propagate}
 \|D^j P_u f(y)\|_F
 \le C^{j+1}\sqrt{j!}\,u^{-j/2}
     (P_u\|f\|^2(y))^{1/2}.
\end{equation}
For $1\le j\le K$, split the $j+1$ indices of
$D^j\sigma_u(y)$ into any two nonempty groups, treating the
tensor as a matrix with those row and column indices. Then
\begin{equation}\label{eq:warm-matrix}
 \|D^j\sigma_u(y)\|_{\op}
 \le C^j\sqrt{j!}\,u^{-(j-1)/2}.
\end{equation}
\end{lemma}

\begin{proof}
Put $\mathcal D=\partial_u-\Delta/2-\sigma_u\cdot\nabla$.
Then $\mathcal D P_u f=0$ and $\sigma_u=P_u\sigma_0$.
We use two elementary rules. First, if $\mathcal D E\le F$,
then for $v\le u$,
\begin{equation}\label{eq:warm-comparison}
 E_u(Y_u)\le\E\left[E_v(Y_v)+\int_v^u F_r(Y_r)\dd r
                   \,\middle|\,Y_u\right],\qquad Y_r=X+B_r .
\end{equation}
Indeed $(\partial_r-\Delta/2)(\rho_r E_r)=\rho_r\mathcal D E_r$,
so convolve with the heat kernel of variance $u-r$ and integrate.
Second, the commutator of $\mathcal D$ with $D^j$ contributes
one term for each nonempty subset of its $j$ indices. For a
subset of size $i$ this term contracts $D^i\sigma_u$ with
$D^{j-i+1}F$ in one index when differentiating $F$.
Write $N_j$ for the pointwise maximum operator norm over all
nontrivial matrix splits of $D^j\sigma_u$.
Thus with the Frobenius norm on both sides for the $F$ terms,
\begin{equation}\label{eq:warm-commute}
 \|\mathcal D D^j F-D^j\mathcal D F\|_F
 \le\sum_{i=1}^j\binom ji N_i\|D^{j-i+1}F\|_F .
\end{equation}
Here we used the split with the output index alone on
$D^i\sigma_u$.

The posterior moment bounds in the proof of
\eqref{eq:heat-frequency} justify these identities and comparison
for the inputs here. In particular derivatives of the score of
positive order are bounded on compact positive time intervals,
since from order one on they are expressed using centered
posterior moments. This applies down to zero for the already
smoothed starting density. To see the polynomial growth of
derivatives of $P_r f$ down to zero, differentiate
$(P_r f)\rho_r$ by moving the derivatives onto $f\rho$.
After division by $\rho_r$ the resulting conditional moments
grow at most polynomially with the observation, uniformly for
$r\le1$, by posterior Poincar\'e after linear tilts and the
conditional mean formula $y+r\sigma_r(y)$.
The product rule then gives the assertion by induction.

\paragraph{A commutator for arbitrary splits.}
In any nontrivial matrix split,
\begin{equation}\label{eq:warm-split}
 \|\mathcal D D^j\sigma_r\|_{\op}
 \le\sum_{i=1}^j\binom ji N_i N_{j-i+1}.
\end{equation}
Indeed $\mathcal D\sigma_r=0$. Each commutator term contracts
two tensors in one internal index. Each tensor has at least one
external index, since the new factor gets a nonempty subset of
the derivatives and the old one keeps its output.
Order the two tensors so the first has an external column
index and the second an external row index. This is possible
since both kinds occur. The first matrix maps its external
column indices to its row indices and the internal index.
The second matrix maps that index and its remaining column
indices to its external row indices. The resulting product
has the desired norm bound, as the identity on unused
indices has norm one.

\paragraph{Derivative energies.}
We prove simultaneously, for $1\le j\le K$,
\begin{equation}\label{eq:warm-bootstrap}
 r^{j-1} N_j^2\le 8^{2j} j!
 \qquad (0<r\le C_0^{-K}).
\end{equation}
Assume provisionally this holds through time $u\le C_0^{-K}$.
Then at each such time $r$ the right side of \eqref{eq:warm-split}
is bounded by
$2^j 8^{j+1}\sqrt{j!}\,r^{-(j-1)/2}$,
since $i!(j-i+1)!\le j!$ for $1\le i\le j$.

Fix $1\le q\le K$ and a unit tensor $A$ of order $q$.
Use brackets for contraction against $A$ in $q$ derivative
indices. Write $w_l(r)=r^l/(2^l l!)$, and for $v\le r\le u$
put
\[
 E(r)=\sum_{l=0}^{K-q}w_l(r-v)\|D^{q+l}\sigma_r[A]\|_F^2 .
\]
In $\mathcal D E$ the weight derivatives are absorbed by
the negative terms from
$\mathcal D\|H\|_F^2=2\langle H,\mathcal D H\rangle-\|DH\|_F^2$,
since $w_l'=w_{l-1}/2$ for $l\ge1$.
For $j=q+l$, \eqref{eq:warm-bootstrap} and \eqref{eq:warm-split}
bound the remaining summand by
$2^{j+1}8^{2j+1}w_l(r-v)j!\,r^{-(j-1)}$.
Using $j!/l!\le 2^j q!$ and summing yields
\[
 \mathcal D E\le C^K q!\,r^{-(q-1)}.
\]
Take $C_0$ large enough that $u C^K\le1$.

First take $q=1,v=0$. Then $E(0)\le16$ by curvature,
so \eqref{eq:warm-comparison} gives $E(r)\le17$.
By symmetry of all score indices this bounds the matrix
norm with the output index alone. Transposing that matrix
therefore gives, for arbitrary $q,A$,
\[
 \|D^q\sigma_r[A]\|_F^2\le
 17\cdot2^{q-1}(q-1)!\,r^{-(q-1)}.
\]
Next use the energy for this $q,A$ with $v=u/2$. The
last display bounds the initial energy. Comparison gives
$E(u)\le18\cdot4^{q-1}q!\,u^{-(q-1)}$.
Reading off the term $l=j-q$ yields
\[
 u^{j-1}\|D^j\sigma_u[A]\|_F^2
 \le18\cdot4^{j-1}q!(j-q)!\le18\cdot4^{j-1}j!.
\]
Every split is covered by taking as columns the group not
containing the output index. This strictly improves
\eqref{eq:warm-bootstrap}.

At zero the bound is strict for all $j$, using the already
smoothed starting density. For such a density each $\sup_yN_j$ is finite on the
whole interval, because derivatives of the score are expressed through centered
posterior moments, which are uniformly bounded. To justify continuation, apply
\eqref{eq:warm-comparison} from any earlier time to
$r^{j-1}\|D^j\sigma_r[A]\|_F^2$. Its $\mathcal D$ derivative
is uniformly bounded above on the interval by the finite
derivative bounds and \eqref{eq:warm-split}, independently
of the unit tensor. Hence the supremum over space and splits
can increase by at most a finite constant times elapsed time.
This proves \eqref{eq:warm-bootstrap} on the whole interval.

\paragraph{Propagation of a general field.}
For $F=P_r f$ take $E=\sum_{j=0}^K w_j(r)\|D^jF\|_F^2$.
The same weight cancellation and \eqref{eq:warm-commute}
give $\mathcal D E\le C^K E$. Indeed
$w_j N_i^2/w_{j-i+1}\le C^K$ by \eqref{eq:warm-bootstrap}
and $i!(j-i+1)!\le j!$.
Apply comparison to $e^{-C^K r}E$ and increase $C_0$ if
necessary to obtain $E\le 2P_r\|f\|^2$.
This proves \eqref{eq:warm-propagate}.
\end{proof}

\subsection{Polynomial approximation to inverse powers of dimension}

\begin{lemma}\label{lem:warm-approx}
Fix $a,B>0$. For sufficiently large $d$, $t\ge a d^{-1/3}\log d$
and $m=\lceil C_{a,B}d^{1/3}\rceil$,
\[
 E_m(t)\le (1+t)^{-1/2}d^{-B}.
\]
\end{lemma}
\begin{proof}
Rescale the heat observation at time $t$ by $(1+t)^{-1/2}$.
Its density $q$ has negative log Hessian in $[I/2,2I]$
by the posterior covariance bounds. Put
$U=(a/4)d^{-1/3}\log d$. In the rescaled coordinates $q$
is obtained by Gaussian smoothing of variance $U$ from
another already positively smoothed input with negative log
Hessian in $[I/4,4I]$. In fact $t/(1+t)>2U$ for large $d$,
and the rescaled curvature bounds after removing variance $U$
are $1/(2/(1+t)+t/(1+t)-U)$ and
$1/((1/2)/(1+t)+t/(1+t)-U)$.
These bounds continue to lie in $[1/4,4]$ after adding back
any variance through $2U$.

Let $q_r$ be the further heat evolution from $q$, with score
$S_r$. Choose a smooth compactly supported vector test field $g$
orthogonal to degree $m$ with $\|g\|_{2,q}=1$ and evolve to
its conditional means $g_r$. Write
\[
 F(r)=\E_{q_r}\langle S_r,g_r\rangle .
\]
We claim that for $1\le k\le K=\lfloor c\log d\rfloor$,
$0<r\le U$ and an absolute $c>0$ sufficiently small,
\begin{equation}\label{eq:warm-taylor}
 |F^{(k)}(r)|\le\sqrt{dU}\, C^k k!\,(rU)^{-k/2} e^{-c_1mr}.
\end{equation}
Indeed use \eqref{eq:warm-matrix} over the last interval of
length $U$ ending at $q_r$, and \eqref{eq:warm-propagate}
from $r/2$ to $r$. These estimates apply through order $K$
since $U\le C_0^{-K}$ for small enough $c$. By
\eqref{eq:heat-decay} at the base law $q$ they give
\[
 \|D^j S_r\|_{\op}\le C^j\sqrt{j!}\,U^{-(j-1)/2}
 \quad(1\le j\le K),\qquad
 \|D^l g_r\|_{2,q_r}\le C^{l+1}\sqrt{l!}\,r^{-l/2}e^{-c_1mr}.
\]
Use any nontrivial split in the first inequality and the
Frobenius norm inside the second.

\paragraph{Contractions in the derivative.}
Represent a contracted product by vertices for the differentiated
fields and an edge for each paired index. Initially there are
two vertices $S_r,g_r$ and one edge connecting their outputs.
Differentiating an expectation applies $\mathcal D$ to its
integrand by the heat equation. The product rule has two types
of terms.
\begin{enumerate}
\item Differentiate each of two distinct factors once and
join the two new indices by an edge, with coefficient $-1$.
\item Use a commutator from \eqref{eq:warm-commute}, splitting
a factor into two vertices. A nonempty subset of its derivative
indices goes to a new score vertex. The original vertex keeps
its output and the remaining indices, and one new edge connects
the old and new vertices.
\end{enumerate}
Both $S_r$ and $g_r$ are annihilated by $\mathcal D$. Thus
there are no other terms. The first differentiation can only
add an edge. Subsequently every vertex has at least two
incident edges. Moreover one can order the score vertices
followed by the test vertex so that every vertex except the
first has an earlier neighbor and every vertex except the last
has a later neighbor. This is true initially and adding edges
preserves it. On splitting an interior vertex, put the two
parts consecutively with the part having an earlier neighbor
first and the part having a later neighbor second. This is
possible since each part retains a nonempty set of old edges.
At an endpoint keep the old vertex at the endpoint.

Contract in this order. The first score vertex costs at most
$\sqrt d$ times its bound, by taking its full Frobenius norm
and separating one index. Each later score vertex acts on the
open indices attached to earlier vertices, outputting the
indices attached to later ones. Tensoring with an identity
on all other open indices preserves the operator norm.
The final vertex costs its Frobenius norm. Consequently a
term with $n$ score vertices of derivative orders
$j_1,\ldots,j_n$ and one test vertex of order $l$ costs, after
integration, at most
\[
 \sqrt d\,C^{2k+2}\sqrt{l!\prod_i j_i!}\,
 U^{-\sum_i(j_i-1)/2} r^{-l/2}e^{-c_1mr}.
\]
There are $k+1$ edges, so $\sum_i j_i+l=2k+1-n$,
and $l\le k$ since the test derivative order increases
by at most one at each step. The factorial factor is at most
$\sqrt{(2k)!}\le2^k k!$. The two time factors are bounded by
$\sqrt U\,(rU)^{-k/2}U^{n-1}$ since $r\le U$.

Counting all choices separately, there are at most $C^{kn}$
terms with $n$ score vertices. Indeed choose the $n-1$ split
times in at most $2^k$ ways, the pair at each other step in
at most $(n+1)^2$ ways, and at a split choose one of at most
$n+1$ vertices and one of at most $2^{k+1}$ subsets.
Thus $U^{n-1}$ pays for the extra factors beyond $C^k$ by
a geometric sum, reducing $c$ if necessary. This proves
\eqref{eq:warm-taylor}. All differentiations here are on
positive time intervals with polynomial growth as before.

\paragraph{Taylor expansion toward zero.}
Choose $\delta=\eta U$ with $0<\eta<1$ fixed below. Expand
at $\delta$ through order $K-1$ and take the endpoint to zero.
The integral remainder is absolutely bounded by
\[
 \int_0^\delta \frac{r^{K-1}}{(K-1)!}|F^{(K)}(r)|\dd r
 \le 2\sqrt{dU}(C\sqrt\eta)^K .
\]
Continuity at zero follows from \eqref{eq:heat-post}.
The zeroth term costs $C\sqrt d\,e^{-c_1m\delta}$
by the score moment bound and \eqref{eq:heat-decay}.
The other terms have sum at most
$\sqrt{dU}\, e^{-c_1 m\delta}
\sum_{k=1}^{K-1}(C\sqrt\eta)^k$ by \eqref{eq:warm-taylor}.
Choose $\eta$ sufficiently small depending on $B$, and then
$C_{a,B}$ sufficiently large, so $|F(0)|\le d^{-B}$.
Duality, using the moment correction for compactly supported
tests from the proof of \eqref{eq:heat-decay}, gives the stated
estimate after undoing the rescaling.
\end{proof}

\begin{proof}[Proof of Theorem~\ref{thm:construct-warm}]
First fit at any $t\ge T$ by Lemma~\ref{lem:clipped-score}
with the degree in Lemma~\ref{lem:warm-approx} for $B=A+2$.
With $\mathsf B=\binom{d+m}{m}=d^{O_{a,A}(d^{1/3})}$ and
$n=\lceil \mathsf B d^{\lceil A\rceil+5}\rceil$ the error is at most
\[
 (1+t)^{-1}d^{-2B}+ C(d+\log n)\mathsf B/(nt)\le d^{-A}.
\]
For the second task set $J=\lceil A\rceil+4$, $h=d^{-J}$,
$N=d^{2J}$. Start at $N(X_1,(T+Nh)I)$ with $X_1$ a single
training observation and run
\eqref{eq:reverse-step} from time $T+Nh$ to $T$, fitting
at every grid point above $T$ by the first task with
exponent $3J$. The proof of Lemma~\ref{lem:reverse-kl}
applies on this shifted interval, using $I(T)\le2d$
and comparing the initial law to the mixture with covariance
$(T+Nh)I$ given the clean draw. Thus
\[
 \E\KL(p_T\|Q)\le 2d/(T+Nh)+dh+Nh\,d^{-3J}/2\le d^{-A}.
\]
One may reuse the clean observations for every fit. The
polynomial grid size and the regression cost give the claimed
arithmetic bound. The degree multiplier may be chosen to
be an integer and the degree obtained by comparing integer cubes.
\end{proof}

%% file: extrapolation.tex
\subsection{Extrapolation over the last short interval}
\label{app:filter}

This subsection completes the proof of Theorem~\ref{thm:filter-main}.

The lesson of the proof is that we need high precision at a
small positive time but only controlled \emph{integrated} precision
closer to zero. We implement the latter by a signed combination of
score fits made above a cutoff. During extrapolation we never evaluate a regression
estimate on the output of a previous regression estimate. Even
a small change of input law could make the regression guarantee
inapplicable.

\begin{proof}[Proof of Theorem~\ref{thm:filter-main}]
Choose $m=\lceil H d^{1/3}\rceil$, $K=\lfloor(\log_2 d)/1000\rfloor$
and $T=K/m$, with $H\ge1$ fixed later. Consider sufficiently
large $d$, in particular $K\ge1$ and $3T\le1$. All integer
parameters can be obtained by comparisons. Theorem~\ref{thm:construct-warm}
gives a law $\widehat P_T$ with expected forward KL error
at most $d^{-10}$ and, from independent data, fitted scores
$\widehat s_{T+a_j}$ with expected squared error at most
$d^{-10}$ under $p_{T+a_j}$ for
\[
 a_j=j/(2m),\qquad j=0,\ldots,4K .
\]
Independent training for the law and the fields suffices.

\paragraph{Freezing the argument.}
First take $Y_T\sim p_T$. By the heat equation the laws $p_u$ satisfy
the continuity equation $\partial_up_u+\operatorname{div}(p_uw_u)=0$ with
velocity $w_u=-s_u/2$. The fields $w_u$ are $1$-Lipschitz in space,
grow at most linearly and are continuous in $u$ down to zero. Hence the
ordinary differential equation $\dot Y_u=w_u(Y_u)$ has a unique solution
through each $Y_T$, and solving it backwards from $Y_T\sim p_T$ gives
$Y_u\sim p_u$ for every $u\in[0,T]$. In particular $Y_0\sim p$. Integration by parts and the
curvature bound give
$\E\|s_u(Y_u)\|^2=-\E\operatorname{div}s_u(Y_u)\le2d$.
Thus $\|Y_u-Y_T\|_{L^2}\le C\sqrt d\,T$ on $[0,T]$.
Every true score is $2$-Lipschitz, so
\begin{equation}\label{eq:freeze}
 \left\|Y_0-Y_T-\tfrac12\int_0^T s_u(Y_T)\dd u\right\|_{L^2}
 \le C\sqrt d\,T^2 .
\end{equation}

\paragraph{A common reference measure for different fits.}
Work in $L^2(p_T)$, with norm $\|\cdot\|_T$. Denote by $U_b$
the contraction semigroup with generator
$(\Delta+s_T\cdot\nabla)/2$ and by $G_b$ Gaussian convolution
of variance $b$. The first operator is self-adjoint. Indeed its
negative generator is associated to the closed quadratic form
$\frac12\int\|\nabla f\|^2\dd p_T$ obtained by closing the form
on smooth compactly supported functions. For $0\le u\le3T$,
$\|s_u\|_T\le C\sqrt d$ by coupling $p_u,p_T$ using Brownian
increments. We claim
\begin{align}
 \|s_u-U_u s_0\|_T &\le C\sqrt d\,u,\qquad 0\le u\le3T,
 \label{eq:flow-u}\\
 \|G_a s_{T+a}-U_a s_{T+a}\|_T
 &\le C\sqrt d\,a,\qquad 0\le a\le2T.
 \label{eq:flow-a}
\end{align}
For the first estimate differentiate $U_{u-b}s_b$ in $b$.
By the heat equation
$\partial_b s_b=\Delta s_b/2+(D s_b)s_b$,
so the derivative is
$U_{u-b}(D s_b)(s_b-s_T/2)$, with the semigroup applied to the
whole product. For the second differentiate
$U_{a-b}G_b s_{T+a}$. Only the drift term
$-U_{a-b}[(D G_b s_{T+a})s_T]/2$ remains.
The derivative bounds follow since $\|D s_b\|_{\rm op}\le2$
and ordinary Gaussian convolution preserves the Lipschitz bound.
These calculations are valid first at positive times bounded away
from zero by smoothness and Gaussian tails. Spatial derivatives
of any fixed positive order at strictly positive time have at most
polynomial growth by differentiating the convolution and using
posterior moments. Spatial cutoffs therefore justify the generator
identities in $L^2(p_T)$. Smooth compactly supported functions are a core for the generator with the
smooth Lipschitz drift $s_T$. The limit at zero follows by dominated
convergence and continuity of the scores.

For one query argument $y$ form
\[
 J_j(y)=\frac1{d^{12}}\sum_{i=1}^{d^{12}}
   \widehat s_{T+a_j}(y+\sqrt{a_j}Z_{ij})
\]
with fresh independent standard Gaussians. Under $Y_T$ each
argument of the fitted field has exactly its training input law.
Jensen's inequality for the regression error, and conditional
variance at most $2d/d^{12}$ in expectation for the average
using the true field, give
\[
 \big(\E\|J_j(Y_T)-U_{T+j/m}s_0(Y_T)\|^2\big)^{1/2}
 \le C(d^{-5}+\sqrt d\,T)
\]
by \eqref{eq:flow-u}--\eqref{eq:flow-a} and the semigroup
identity. This is the reason for the factor two in $a_j$.

\paragraph{A stable integrated extrapolation.}
Write $U_u=\exp(-u\mathcal L/2)$ and let $\lambda\ge0$
be a spectral parameter of $\mathcal L$. Set
$x=e^{-\lambda/(2m)}$. We approximate $x^{mu}$ on
$0\le u\le T$ by
\[
 P_u(x)=x^K\sum_{j=0}^{4K}
 \frac{(K-mu)^{\overline j}}{j!}(1-x)^j,\qquad
 z^{\overline j}=\prod_{i=0}^{j-1}(z+i).
\]
The empty product equals one. This is the positive series for
$x^{mu}$ after factoring out $x^K$, truncated at $j=4K$.
Hence $0\le P_u(x)\le x^{mu}$. There are computable real
coefficients $b_j$ such that
\[
 \int_0^T P_u(x)\dd u=\sum_{j=0}^{4K}b_j x^{K+j},
 \qquad \sum_j |b_j|\le T(4K+1)2^{9K}.
\]
Indeed each coefficient of $(1-x)^j$ before expansion is
at most $\binom{K+j-1}j\le2^{K+j}$, and the expansion costs
at most another factor $2^j$. Integrate the polynomials in
$u$ term by term using real arithmetic.

The integrated residual is at most $C\sqrt{\lambda}/m^{3/2}$.
For $\lambda\ge m/4$ use the bound $2/\lambda$ on the integral
of $x^{mu}$. Otherwise $z=1-x\le\lambda/(2m)\le1/8$,
so the series tail is at most
$2^K(2z)^{4K+1}/(1-2z)\le C2^{-K}\sqrt{\lambda/m}$.
Integrating gives the claim since $K2^{-K}\le1$.
By the spectral theorem and the form identity
$\|\mathcal L^{1/2}s_0\|_T^2=\E_{p_T}\|D s_0\|_F^2\le4d$,
\[
 \left\|\int_0^T U_u s_0\dd u-
       \sum_{j=0}^{4K} b_j U_{T+j/m}s_0\right\|_T
 \le C\sqrt d\,m^{-3/2}.
\]
The operator is only used for analysis. No spectral information
or score of the unknown law enters the coefficients.

\paragraph{Sampler and risk.}
Given a draw $y$ from the fitted law at time $T$, form
\[
 Y'(y)=y+\tfrac12\sum_j b_j J_j(y).
\]
First consider the ideal argument $Y_T$. By \eqref{eq:freeze},
\eqref{eq:flow-u} and the bounds above,
\begin{align*}
 \|Y'(Y_T)-Y_0\|_{L^2}
 &\le C\sqrt d\,(T^2+m^{-3/2})+
 C T(4K+1)2^{9K}(d^{-5}+\sqrt d\,T)\\
 &\le C H^{-3/2}+o(1).
\end{align*}
Here $2^{9K}\le d^{9/1000}$ and $\sqrt d\,T^2=O(d^{-1/6}\log^2d)$.

To use the fitted input, project the output $Y'(y)$ onto the ball
of radius $d$ about a separate training observation $X_*$. This
changes the bound for the ideal argument by at most
$\|(\|Y_0-X_*\|-d)_+\|_{L^2}=O(d^{-1/2})$, by nonexpansiveness
and $\E\|Y_0-X_*\|^6\le C d^3$ from strong log-concavity.
Conditionally on the training information couple $y$ maximally
to $Y_T$, using identical Monte Carlo seeds for both evaluations.
The projected outputs differ by at most $2d$ on a mismatch,
whose probability averaged over training is at most $d^{-5}$
by Pinsker's inequality and Jensen. This adds at most $2d^{-3/2}$
in root mean square. The coupling has the required conditional
marginals. Taking $H$ large proves the risk claim. All evaluation
and fitting overheads are polynomial in $d$ beyond
Theorem~\ref{thm:construct-warm}. Finitely many smaller dimensions
can be covered by the clean KL sampler followed by projection on
a sufficiently large ball about $X_*$, using the same coupling
argument with $t=0$.
\end{proof}

\subsection{Transport at every accuracy}
\label{app:filter-accuracy}

The same construction, with its precision parameters tied to the degree instead of to $d$, gives the $W_2$ rate of
Theorem~\ref{thm:accuracy} at every accuracy $h\le1$, that is, for $m\ge d^{1/3}$.

\begin{theorem}\label{thm:filter-accuracy}
There is an absolute $C$ such that the following holds. Put $m=(d/h^2)^{1/3}$. For all large $d$ and all $0<h\le1$, a sampler achieves
$\sup_{p\in\Pclass_d}\E W_2^2(\widehat P,p)\le h^2$. The number of samples, the arithmetic cost of fitting and the cost of each draw are each
at most $\exp(Cm\log(1+d/m))$ if $m\le d$, and $\exp(Cd\log(1+m/d))$ if $m\ge d$.
\end{theorem}
For fixed $h>1$, Theorem~\ref{thm:filter-main} gives the same order. For $m\le d$ this matches the $W_2$ lower bound of Theorem~\ref{thm:accuracy} up to the constant
in the exponent; for $m>d$ we have no matching lower bound for $W_2$.

\begin{proof}
Take $M=\lceil Hm\rceil$ for a large fixed integer $H$, $K=\lfloor(\log_2M)/1000\rfloor$ and $T=K/M$. For each fixed $B>0$ and
$L=\lceil C_BM\rceil$ we first show
\begin{equation}\label{eq:filter-approx}
 E_L(t)\le(1+t)^{-1/2}\sqrt d\,M^{-B}\qquad(t\ge T).
\end{equation}
Since $h\le1$, $M\ge m\ge d^{1/3}$, so $M^3\ge d$. Apply Lemma~\ref{lem:warm-approx} in dimension $M^3$ to the product of $p$ with a standard Gaussian on $M^3-d$ added
coordinates, which lies in $\Pclass_{M^3}$; here $T\ge a\log(M^3)/M$ for a small absolute $a$. The first $d$ components of its score at
time $t$ are those of $s_t$. Averaging the first $d$ components of the approximating polynomial over the added coordinates keeps the degree,
and Jensen's inequality keeps the error bound. This gives \eqref{eq:filter-approx}.

Let $q=3$, $J=q+14$, $B=3J$, $\mathsf B=\binom{d+L}{d}$ and $n=\mathsf BM^{4J}$. Since $d\le m^3\le M^q$, we
have $d+\log n\le CM^q$. At every requested $t\ge T$, Lemma~\ref{lem:clipped-score} with \eqref{eq:filter-approx} gives expected
squared score error at most $M^{q-6J}+CM^{q+1-4J}\le M^{-3J}$. As in the proof of Theorem~\ref{thm:construct-warm}, run the
reverse chain down to $T$ with $M^{2J}$ steps of length $M^{-J}$; the expected forward divergence at $T$ is at most
$2d/(T+M^J)+dM^{-J}+\frac12M^{-2J}\le M^{-12}$.

Now run the construction in the proof of Theorem~\ref{thm:filter-main} with $M$ in place of $m$, with the above $K$ and $T$, with these
fits, and with $M^{q+12}$ Gaussian evaluations in each average $J_j$. The regression and Monte Carlo terms are then at most $CM^{-6}$ in
root mean square for each average at the ideal input. Project the output onto the ball of radius $R=\sqrt d\,M$ about a separate
observation. The sixth moment bound costs at most $Cd^{3/2}/R^2$, and the mismatch, of probability at most $M^{-6}$, costs at most
$2RM^{-3}$ in root mean square; both are $O(\sqrt d\,M^{-2})$. With \eqref{eq:freeze} and the extrapolation bound, the root expected squared
transport error is at most
\[
 C\sqrt d\,(T^2+M^{-3/2}+M^{-2})+CT(4K+1)2^{9K}(M^{-6}+\sqrt d\,T)\le(C+o(1))\sqrt d\,M^{-3/2},
\]
since $2^{9K}\le M^{9/1000}$ and $T=O(\log M/M)$. As $\sqrt d\,M^{-3/2}\le H^{-3/2}h$, taking $H$ large gives error at most $h$. Samples and
operations are polynomial in $M$ and $\mathsf B$ ($M$ is found by comparing cubes with $H^3d/h^2$), and $\log M$ and $\log\mathsf B$ are
at most $Cm\log(1+d/m)$ for $m\le d$ and $Cd\log(1+m/d)$ for $m\ge d$, by $\binom{d+L}L\le(e(1+d/L))^L$ and $\binom{d+L}d\le(e(1+L/d))^d$.
\end{proof}